\pdfoutput=1
\documentclass[10pt,twocolumn,letterpaper]{article}

\usepackage[pagenumbers]{cvpr}

\usepackage{cuted} %

\usepackage{currfile} %

\usepackage{caption} %
\usepackage{subcaption} %

\usepackage{xspace}
\usepackage{placeins}
\newcommand{\paper}{Anchor4D\xspace}
\newcommand{\synname}{Anchor4D-Syn\xspace}

\usepackage{amsmath,amssymb}
\usepackage{booktabs}
\usepackage{multirow}
\usepackage{graphicx}
\usepackage{tikz}
\usepackage{twemojis}   %
\usetikzlibrary{arrows.meta,calc}

\usepackage{colortbl}
\usepackage{afterpage}%
\definecolor{best_color}{RGB}{253,155,154}
\definecolor{second_color}{RGB}{254,205,158}
\definecolor{third_color}{RGB}{255,255,163}
\newcommand{\best}{\cellcolor{best_color}}
\newcommand{\second}{\cellcolor{second_color}}
\newcommand{\third}{\cellcolor{third_color}}

\definecolor{cvprblue}{rgb}{0.21,0.49,0.74}
\usepackage[pagebackref,breaklinks,colorlinks,allcolors=cvprblue]{hyperref}
\hypersetup{pdftitle={Anchor4D: Geodesic-Aware Attention for Video-Driven Mesh Animation},pdfauthor={Tianhang Cheng, Shenlong Wang}}

\def\confName{arXiv}
\def\confYear{2026}

\title{\paper{}: Geodesic-Aware Attention for Video-Driven Mesh Animation}

\author{Tianhang Cheng \qquad Shenlong Wang\\
{\normalsize University of Illinois Urbana-Champaign}
}

\begin{document}
\maketitle
\begin{strip}
\centering
\includegraphics[width=\linewidth]{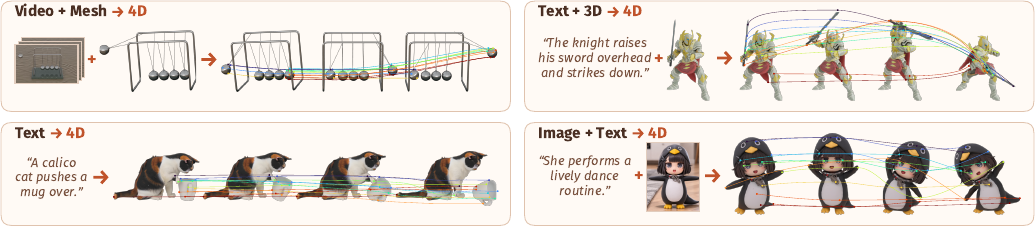}
\captionsetup{hypcap=false}
\captionof{figure}{\textbf{\paper} animates a given 3D mesh from a monocular video (top left) or, with an off-the-shelf video generator, from text, optionally paired with a 3D mesh or image (top right and bottom).
Parts that merely touch move independently.
The output keeps the input topology and per-vertex correspondence, with no skeleton or template.}
\captionsetup{hypcap=true}
\label{fig:teaser}%
\end{strip}

\begin{abstract}
We aim to turn a static 3D mesh into a production-ready animated asset.
To this end, we present \paper, which animates a given mesh from a monocular video.
It keeps the mesh's topology and per-vertex correspondence, and needs no skeleton or template.
Existing motion latents can couple parts that merely touch, such as a hand resting on a hip, even with topology-aware vertex features.
Yet a surface point moves with its neighbors along the surface.
We therefore propose geodesic-aware attention, which uses component-aware surface anchors and biases attention scores by geodesic distance.
A motion VAE built on this module compresses an animation into surface-anchored tokens and decodes them into mesh motion, and a flow-matching generator predicts these tokens from video.
\paper reduces VAE maximum per-vertex and L1 Chamfer errors by 53\% and 17\%, and generation trajectory error by 40\% against the strongest baselines, taking about 4\,s per clip.
It also enables text-, image- and 3D-to-4D generation.
Project page: \url{https://tianhang-cheng.github.io/Anchor4D/}.
\end{abstract}

\section{Introduction}
\label{sec:intro}

Recent 3D generative models make static assets increasingly accessible~\cite{xiang2025trellis,hunyuan3d2,li2025triposg}. 
A textured 3D mesh can now be generated in seconds~\cite{trellis2}. 
Animating these meshes, however, remains slow, manual work.
A usable animation must follow the intended motion and keep the mesh's topology and per-vertex correspondence.
We aim to produce such animations automatically from a monocular video, for articulated objects, skinned characters, deformable bodies and multi-object scenes.

Existing methods fall short.
Free-form 4D Gaussian generators~\cite{ren2024l4gm,li2025ss4d} generate Gaussians without fixed vertex correspondence on a supplied mesh.
Rig-based pipelines~\cite{song2025puppeteer,huang2026anigen} require a skeleton and skinning weights.
Mesh deformation models~\cite{sabathier2026actionmesh,jiang2026mesh4d,chen2026motion3to4,wu2025animateanymesh,wu2026rdmesh} move the vertices directly, so they keep the surface and need no rig.
Yet topology-aware vertex features alone do not directly constrain token--vertex associations by geodesic distance.
Parts that merely touch, such as a hand resting on a hip, can still drag each other and stretch the surface.

\begin{figure*}[t]
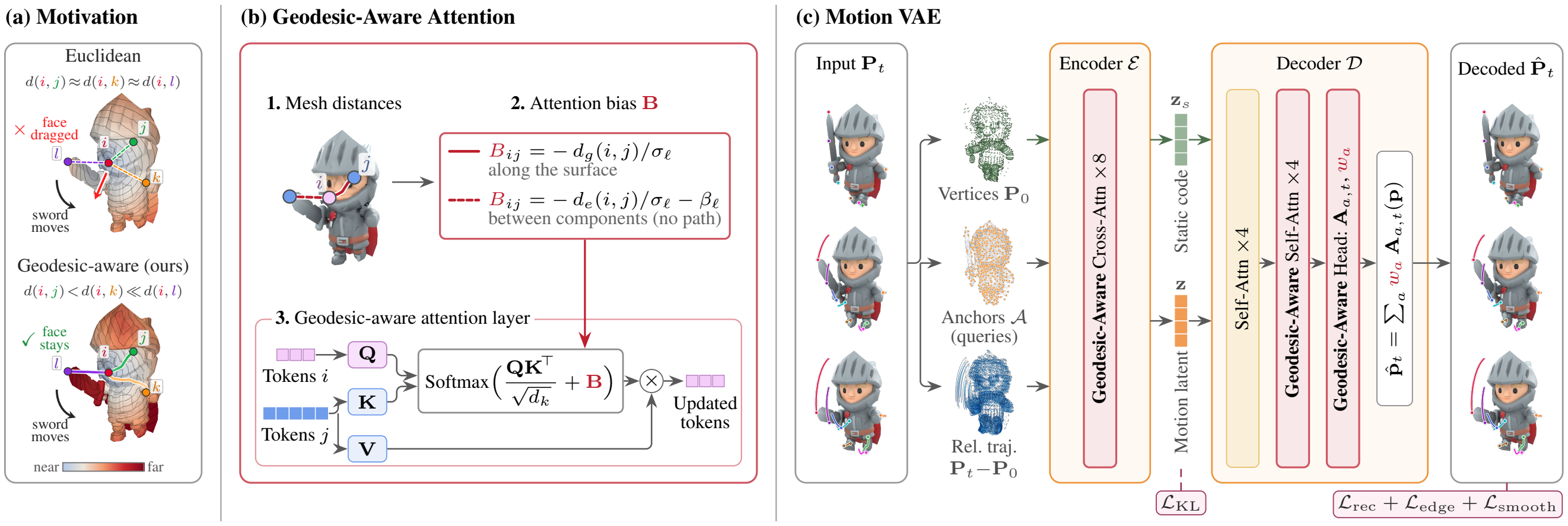

\centering
\input{fig/teaser_idea_panels}%
\resizebox{\linewidth}{!}{\input{fig/geo_transformer_tikz}}
\caption{\textbf{Geodesic-Aware Attention and Motion VAE.}
(a) Motivation. In space, the eyebrow $j$, the hand $k$ and the separate sword $l$ are about equally close to the cheek $i$, so the moving sword drags the face; on the surface, they are not.
(b) Our attention in three steps. 1.~We prioritize component coverage within the anchor budget and measure geodesic distances between tokens $i$ and $j$ on the reference mesh; a token is an anchor or a vertex. 2.~The distance gives the bias $\textcolor[RGB]{190,30,45}{\mathbf{B}}$ (\cref{eq:geobias}); between components, where no surface path exists, we use the Euclidean distance with a learned offset. 3.~$\textcolor[RGB]{190,30,45}{\mathbf{B}}$ is added to the attention logits (\cref{eq:geo_attention}).
(c) Our motion VAE uses this attention (red). The encoder maps the reference vertices $\mathbf{P}_0$ to a static code $\mathbf{z}_s$ and the relative trajectories to a motion latent $\mathbf{z}$ on $K$ anchors. The decoder predicts a per-frame affine motion $\mathbf{A}_{a,t}$ for each anchor, and each vertex $\mathbf{p}$ blends the positions proposed by its anchors with geodesic-aware attention weights $w_a$.
Pink: training losses.}
\label{fig:tokenizer}
\end{figure*}

Our key observation is that a surface point moves with its neighbors along the surface.
The hand and the hip are close in space but far apart on the surface, and can move independently.
Euclidean position alone does not distinguish such parts.
We propose \emph{geodesic-aware attention}, which builds geodesic distance into attention.
Its tokens are component-aware anchors sampled on the mesh.
Each attention logit is biased by the geodesic distance between its two elements; across components, where no surface path exists, we fall back to Euclidean distance with a large learned penalty.
Information thus flows easily between surface neighbors, and weakly along long geodesic paths or between disconnected parts (\cref{fig:tokenizer}a).

\paper applies this attention to video-driven mesh animation.
A motion variational autoencoder (VAE) built on it compresses an animation into a compact set of anchor tokens and decodes them into per-vertex trajectories.
Both encoder and decoder see the first-frame mesh, so the latent carries motion only.
A flow-matching generator predicts these tokens from a monocular video, and a \emph{tracker adapter} corrects its intermediate predictions against the video with a frozen point tracker.
With an off-the-shelf video generator, it also performs text-, image- and 3D-to-4D generation.

Our VAE reduces L1 surface Chamfer distance and maximum per-vertex reconstruction error by 17\% and 53\%, respectively, compared with the strongest mesh motion autoencoder.
Removing the geodesic bias doubles the reconstruction EPE.
On 500 clips from eight sources, \paper lowers trajectory error by 40\% against the strongest feed-forward video-to-4D baseline.
On a randomly selected 92-clip subset, it is also more accurate than the per-instance optimization methods, at about 4\,s per 64-frame clip instead of several minutes (\cref{sec:supp_runtime}).
Our contributions are threefold:
\begin{itemize}
\item A novel geodesic-aware attention mechanism that biases attention by geodesic distance on the mesh, suited to deformable mesh modeling.
\item \paper, a mesh animation framework: a motion VAE built on this attention and a video-conditioned flow-matching generator with a tracker adapter.
\item State-of-the-art video-driven mesh animation, which further enables text-, image- and 3D-to-4D generation.
\end{itemize}

\section{Related Work}
\label{sec:related}

\paragraph{Dynamic mesh compression and motion latents.}
Classic mesh and animation compression uses PCA over frames~\cite{alexa2000representing}, Laplacian spectral bases~\cite{karni2000spectral} or skinning decompositions~\cite{james2005skinning,le2012ssdr}, and embedded deformation~\cite{sumner2007embedded,newcombe2015dynamicfusion,bozic2021neural} drives a dense mesh with a sparse graph of affine nodes.
Our anchors play this role~\cite{tang2022nsdp,yifan2020neuralcages} with a learned motion latent~\cite{jiang2020shapeflow}, so one model covers rigid, articulated and soft motion without per-clip optimization.
Mesh autoencoders~\cite{tan2018variational,ranjan2018coma} use template connectivity, while implicit 4D models~\cite{niemeyer2019occupancy,palafox2021npms,lei2022cadex} learn continuous shape and deformation fields.
Motion2VecSets~\cite{cao2024motion2vecsets}, AnimateAnyMesh~\cite{wu2025animateanymesh,wu2026animateanymeshpp}, BiMotion~\cite{wang2026bimotion} and R-DMesh~\cite{wu2026rdmesh} extend VecSet latents~\cite{zhang20233dshape2vecset} to mesh motion.
AnimateAnyMesh++ and the released R-DMesh implementation use multi-hop topology-aware attention~\cite{wu2026animateanymeshpp,wu2026rdmesh}; \paper directly biases anchor--vertex attention by geodesic distance during encoding and decoding.

\paragraph{Geodesics and intrinsic structure.}
Skinning uses intrinsic geometry to localize bone influence~\cite{baran2007pinocchio,jacobson2011bounded,dionne2013geodesic}, geometric deep learning uses intrinsic operators~\cite{masci2015geodesic,monti2017monet,sharp2022diffusionnet,aigerman2022neuraljacobian}, and transformers incorporate relative positions or shortest-path distances into attention~\cite{shaw2018self,press2022alibi,ying2021graphormer}.
Graphormer~\cite{ying2021graphormer} learns one bias per shortest-path hop count, while NGD-Transformer~\cite{zhuang2022ngd} encodes navigation geodesics in token embeddings and graph-attention edge features.
Hop counts change with mesh resolution.
We instead bias anchor--vertex attention by edge-length geodesic distance with one learned bandwidth per layer; disconnected parts, which no path connects, receive the Euclidean distance plus a learned penalty.

\paragraph{4D generation from video.}
Optimization-based methods distill image or video diffusion priors into 4D~\cite{singer2023mav3d,jiang2024consistent4d,ren2023dreamgaussian4d,zeng2024stag4d,li2024dreammesh4d}; later works train multi-view video models~\cite{liang2024diffusion4d,xie2025sv4d,yao2025sv4d2,wu2025cat4d}, feed-forward 4D Gaussian reconstructors~\cite{ren2024l4gm,xu20254dgt}, or native 4D generators that extend 3D latents~\cite{xiang2025trellis,trellis2} along time~\cite{li2025ss4d,yenphraphai2025shapegen4d,yenphraphai2026helix4d,kwon2026morphos}.
Uni4D~\cite{yao2025uni4d} reconstructs dynamic point clouds; GVFDiffusion~\cite{zhang2025gvfdiffusion} models motion over canonical Gaussians.
Animate3D~\cite{jiang2024animate3d}, MotionDreamer~\cite{uzolas2024motiondreamer} and Millán~\etal~\cite{millan2025animating} distill the same priors into a given mesh, but optimize each asset separately.
V2M4~\cite{chen2025v2m4}, ActionMesh~\cite{sabathier2026actionmesh}, Mesh4D~\cite{jiang2026mesh4d}, Drive Any Mesh~\cite{shi2025driveanymesh} and Motion 3-to-4~\cite{chen2026motion3to4} produce topology-consistent mesh animations by registering per-frame reconstructions or deforming one reference mesh~\cite{samuel2026attentionchains,sabathier2025lim}.
Spatio-temporal attention chains~\cite{samuel2026attentionchains} recover correspondences from frozen 4D generators and apply geodesic rigid skinning, while we incorporate surface distance into the motion encoder and decoder.

\paragraph{Rigging and animation from video.}
Parametric capture fits SMPL~\cite{loper2015smpl}, SMAL~\cite{zuffi2017smal} or plants~\cite{cheng2025demeter}; template-free methods recover shape from image collections or single images~\cite{kanazawa2018cmr,yao2022lassie,wu2023magicpony,cheng2023sfd} or optimize shape and motion from videos~\cite{yang2021lasr,yang2022banmo,wang2025shape,lei2025mosca}.
Learned riggers~\cite{xu2020rignet,song2025magicarticulate,zhang2025unirig,guo2025makeitanimatable,liu2025riganything} and rigged-asset generators~\cite{huang2026anigen} produce skeletons and skinning, while animation systems~\cite{song2025puppeteer,huang2025animax,gong2026mocapanythingv2,gat2025anytop} model motion through skeletal structure~\cite{wu2022casa}.
Puppet-Master~\cite{li2025puppetmaster} instead learns part-level video motion from sparse drags.
SMF~\cite{muralikrishnan2025smf} transfers sparse motion through learned kinetic codes without a rig.
\paper needs no skeleton: geodesic attention learns part rigidity from data yet models non-rigid deformation.

\section{Method}
\label{sec:method}

\subsection{Geodesic-Aware Attention}
\label{sec:geo_transformer}

\paragraph{Mesh distances.}
We use the first frame of each motion window as the reference mesh, with vertices $\mathbf{P}_0\in\mathbb{R}^{V\times3}$ and triangular faces $\mathbf{F}$.
Its edges form an undirected graph, each weighted by its length in the reference frame.
The geodesic distance between vertices $i$ and $j$ is the shortest path on this graph:
\begin{equation}
d_g(i,j)=\min_{\pi:i\rightarrow j}\sum_{(u,v)\in\pi}\|\mathbf{p}_u-\mathbf{p}_v\|_2,
\label{eq:graph_geodesic}
\end{equation}
where $\pi$ is a path along mesh edges and $\mathbf{p}_u$ is the reference position of vertex $u$.
Between connected components no path exists, and $d_g=\infty$.

\begin{figure*}[t]
\centering
\includegraphics[width=\linewidth]{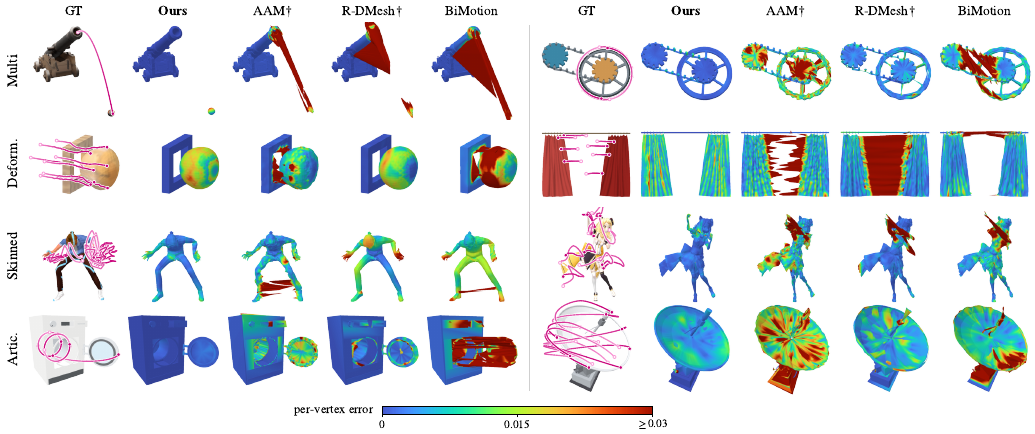}
\caption{\textbf{VAE reconstruction results.}
We show one frame per clip.
In the ground truth (GT), lines trace the motion of a few fast-moving points from frame 0 (circle) to the shown frame (dot).
Each method is colored by per-vertex error.
The baselines often glue separate parts or nearby regions together, \eg, the ball and the cannon, the sprocket and the wheel, or the two curtains, and stretch triangles between them.
Ours keeps these parts apart.}
\label{fig:recon_qual}
\end{figure*}
\paragraph{Attention bias.}
\label{sec:anchors}
Every token sits on a reference vertex: a mesh vertex, or one of $K$ \emph{anchors} selected by component-aware farthest point sampling~\cite{eldar1997farthest} (\cref{sec:supp_anchors}).
For tokens $i$ and $j$, the bias is
\begin{equation}
B_{ij}=-\,d_g(i,j)/\sigma_\ell,
\label{eq:geobias}
\end{equation}
where the bandwidth $\sigma_\ell>0$ is learned per layer.
Between components, we use $-d_e(i,j)/\sigma_\ell-\beta_\ell$ instead, with the Euclidean distance $d_e$ and an offset $\beta_\ell$ learned per layer, so separate parts stay weakly connected; this is a soft version of $d_g=\infty$.
Every pair includes an anchor, so one Dijkstra run per anchor suffices, and the distances are reused across the frames of the window.
Graph geodesics are close to exact ones: using exact geodesics or re-tessellating the mesh changes EPE by less than 3\%, and Dijkstra also runs on non-manifold meshes (\cref{fig:supp_geo_exact,tab:supp_robust}).

\paragraph{Attention layer.}
We add $\mathbf{B}$ to the attention logits (\cref{fig:tokenizer}b).
For query, key and value matrices $\mathbf{Q}$, $\mathbf{K}$ and $\mathbf{V}$ with key dimension $d_k$,
\begin{equation}
\operatorname{Attn}_g(\mathbf{Q},\mathbf{K},\mathbf{V})=
\operatorname{softmax}\!\left(\frac{\mathbf{Q}\mathbf{K}^{\top}}{\sqrt{d_k}}+\mathbf{B}\right)\mathbf{V}.
\label{eq:geo_attention}
\end{equation}
After the softmax, the weight of token $j$ is scaled by $\exp(-d_g(i,j)/\sigma_\ell)$: it decays along the surface, and $\sigma_\ell$ sets how far a token reaches.
Thus the cheek $i$ attends strongly to the eyebrow $j$, weakly to the hand $k$, reached only via the shoulder, and least to the sword $l$ (\cref{fig:tokenizer}a).

\subsection{Motion VAE}
\label{sec:tokenizer}
We build a motion VAE with this attention, encoding vertex trajectories into anchor latents and decoding them into mesh motion (\cref{fig:tokenizer}c).
For a trajectory $\mathbf{X}=\{\mathbf{P}_t\}_{t=0}^{T-1}$ ($T\leq17$, reference included), we learn an encoder $\mathcal{E}$ and decoder $\mathcal{D}$ conditioned on the reference mesh:
\begin{equation}
\mathbf{z}=\mathcal{E}(\mathbf{X};\mathbf{P}_0,\mathbf{F})\in\mathbb{R}^{K\times C},\qquad \hat{\mathbf{X}}=\mathcal{D}(\mathbf{z};\mathbf{P}_0,\mathbf{F}).
\end{equation}
Here $K=512$ and $C=32$.
Both sides receive the reference geometry, so $\mathbf{z}$ carries motion only.
We normalize all frames by centering the reference bounding box and scaling its longest side to one.

\paragraph{Encoder.}
\label{sec:encoder}
Following DyMeshVAE~\cite{wu2025animateanymesh}, our two-stream encoder pools static and motion vertex features into $K$ anchors through eight cross-attention layers.
Static queries and keys with $\mathbf{B}$ determine shared attention weights for both streams.
Output heads produce a reference-only static code $\mathbf{z}_s\in\mathbb{R}^{K\times C}$ and the motion posterior of $\mathbf{z}$ (\cref{sec:supp_vae_architecture}).

\paragraph{Decoder.}
\label{sec:decoder}
The decoder combines $\mathbf{z}_s$ and $\mathbf{z}$ at each anchor and updates the tokens through self-attention, using geodesic bias in the last four layers.
Each anchor predicts a translation $\mathbf{t}_{a,t}$ and linear deformation $\mathbf{M}_{a,t}$, proposing a position for each reference vertex $\mathbf{p}$:
$\mathbf{A}_{a,t}(\mathbf{p})=\mathbf{p}+\mathbf{t}_{a,t}+\mathbf{M}_{a,t}(\mathbf{p}-\mathbf{p}_a)$,
where $\mathbf{p}_a$ is the anchor's reference position.
Each vertex queries the anchors using \cref{eq:geo_attention,eq:geobias}, giving weights $w_a(\mathbf{p})$ that sum to one and blend the proposals as in linear blend skinning~\cite{magnenat1988joint}:
\begin{equation}
\hat{\mathbf{p}}_t = \sum_{a} w_a(\mathbf{p})\,\mathbf{A}_{a,t}(\mathbf{p}).
\label{eq:affine}
\end{equation}

\paragraph{Training.}
\label{sec:tok_training}
We train on 16-frame target blocks from the 204K training clips (\cref{sec:exp_data}), conditioned on the preceding reference mesh, with objective
\begin{equation}
\mathcal{L}=\mathcal{L}_{\mathrm{rec}}+\lambda_{\mathrm{KL}}\,\mathcal{L}_{\mathrm{KL}}+\lambda_{\mathrm{edge}}\,\mathcal{L}_{\mathrm{edge}}+\lambda_{\mathrm{smooth}}\,\mathcal{L}_{\mathrm{smooth}}.
\label{eq:tok_loss}
\end{equation}
\suppressfloats[t]%
\begin{figure}[t]
\centering
\includegraphics[width=\linewidth]{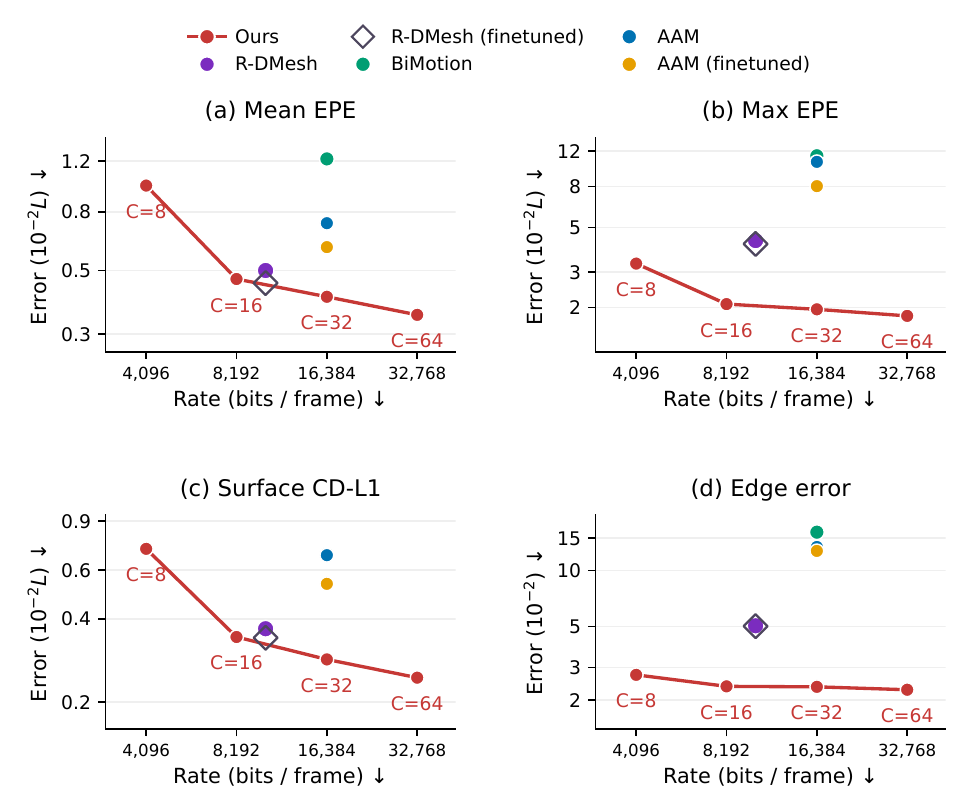}
\caption{\textbf{Rate--distortion of VAE motion reconstruction on 64 frames.} (a) Mean EPE; (b) maximum time-averaged per-vertex error; (c) surface CD-L1; (d) Edge. All panels use equal clip weights and the 464-clip protocol and units of \cref{tab:recon}. Our default model has 53\% lower maximum per-vertex error and 17\% lower CD-L1 than fine-tuned R-DMesh. Marker area $\propto$ parameters.}
\label{fig:rd}
\end{figure}
Fixed barycentric coordinates track surface samples $j$ across frames, interpolating ground-truth and decoded positions $\mathbf{q}_{j,t}$ and $\hat{\mathbf{q}}_{j,t}$ from mesh vertices.
We minimize their mean end-point error (EPE), $\mathcal{L}_{\mathrm{rec}}=\mathbb{E}_{j,t}\|\hat{\mathbf{q}}_{j,t}-\mathbf{q}_{j,t}\|_2$.
The standard VAE KL loss $\mathcal{L}_{\mathrm{KL}}$~\cite{kingma2014vae} regularizes the motion latent.
The edge loss $\mathcal{L}_{\mathrm{edge}}$ matches decoded edge lengths to the ground truth to reduce unwanted stretching.
For the latent smoothness loss $\mathcal{L}_{\mathrm{smooth}}$~\cite{pae2026}, we add noise to $\mathbf{z}$ and penalize changes in the decoded motion, making the decoder less sensitive to latent errors.
Loss definitions, weights and window sampling details are in \cref{sec:supp_vae_training}.

\subsection{Video-to-Motion Generation}
\label{sec:generator}

\begin{figure}[t]
\centering
\resizebox{\linewidth}{!}{\input{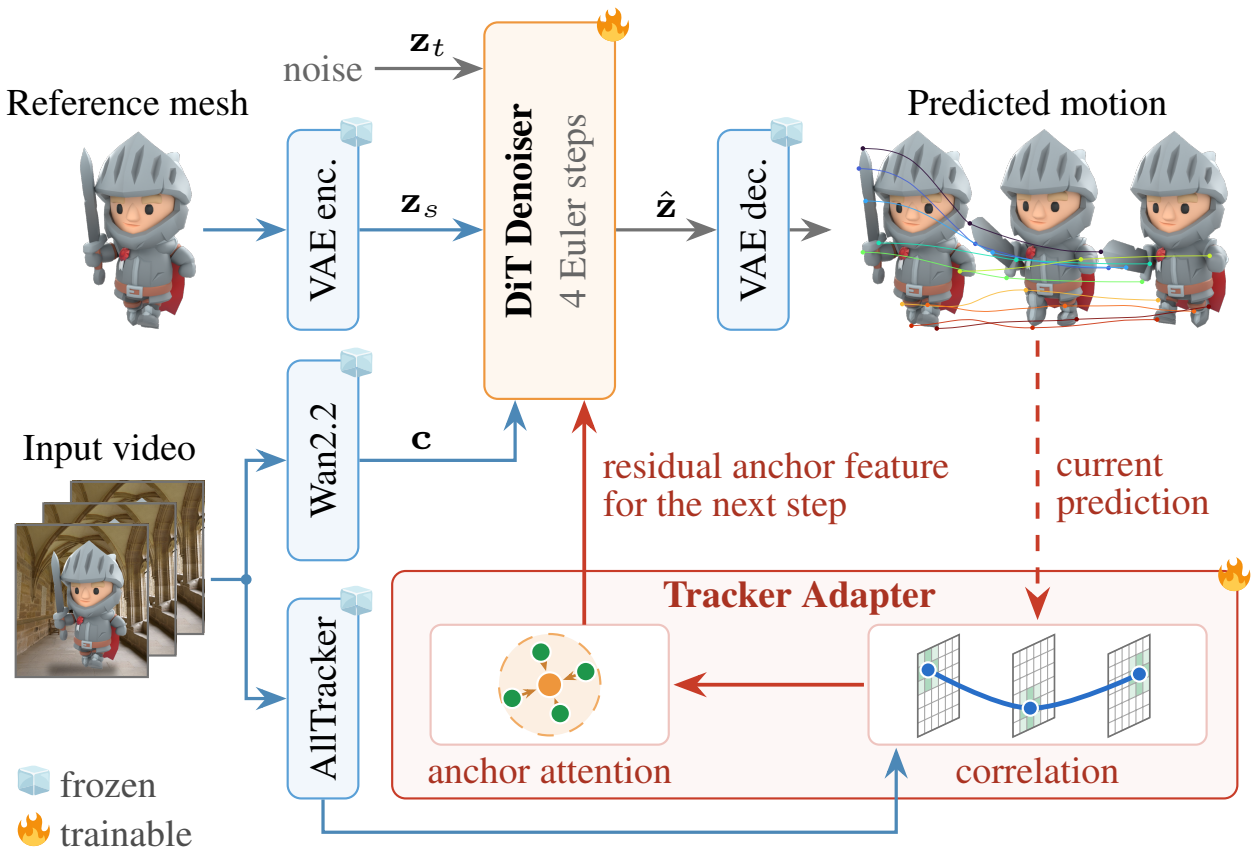}}
\caption{\textbf{Video-to-motion generator.}
A DiT denoises the motion latent $\mathbf{z}_t$ given the static code $\mathbf{z}_s$ and Wan2.2 video features $\mathbf{c}$.
After every denoising step, the tracker adapter (bottom, read right to left) checks the current prediction against the video: it projects the predicted trajectories into the frames and correlates AllTracker~\cite{harley2025alltracker} features along them.
Each anchor gathers this feedback from nearby vertices into a residual anchor feature, which is added to its token in the next step.}
\label{fig:generator}
\end{figure}
\begin{figure*}[t]
\centering
\includegraphics[width=\linewidth]{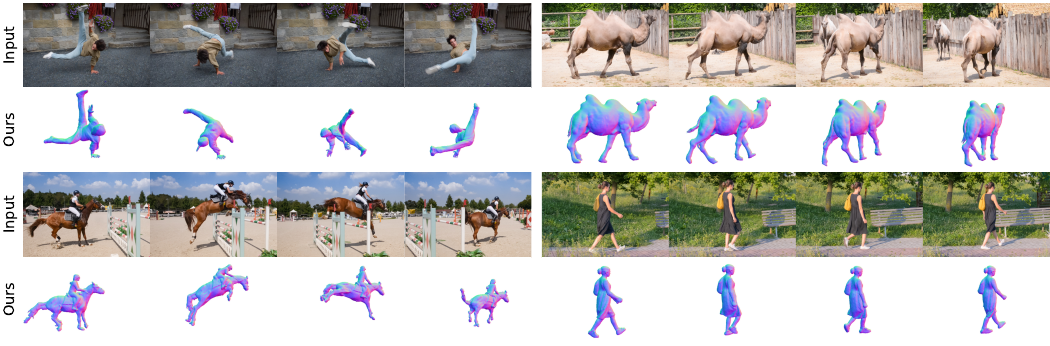}
\caption{\textbf{Real-world videos.} The pipeline is original DAVIS video $\rightarrow$ Wan2.1-VACE completion (the actual video input to \paper) $\rightarrow$ mesh animation.
For each clip, the top row (labeled ``Input'') shows the original video; the intermediate completed video is not shown.
\paper\ animates a first-frame mesh reconstructed from the completed first frame with an image-to-3D model.
The bottom row shows our animated mesh at the same frames in the input camera, shaded by its normals. Preprocessing details are in \cref{sec:supp_realworld}.}
\label{fig:realworld}
\end{figure*}
\paragraph{Overview.}
Given a video $\{\mathbf{I}_t\}$, its first-frame mesh $(\mathbf{P}_0,\mathbf{F})$ and the camera, we predict motion tokens $\mathbf{z}$ and decode them into mesh trajectories using the frozen VAE.
Video features guide the motion prediction, while a tracker adapter checks intermediate predictions against the video (\cref{fig:generator}).

\paragraph{Video conditioning.}
A diffusion transformer (DiT)~\cite{peebles2023dit} iteratively updates the $K$ anchor tokens.
Each token combines its noisy motion code, the VAE's static code, and Fourier features~\cite{tancik2020fourier} of the anchor position.
Each transformer block reads motion information through cross-attention to video features from a frozen Wan2.2 model~\cite{wan2025}.
To connect each anchor to its image location, we project it with the known camera and add the local video features, image coordinates and depth to its token.

\paragraph{Tracker adapter.}
Video features tell the network roughly how the object moves, but not exactly where each surface point lands~\cite{jeong2025track4gen}.
We therefore decode the current motion estimate $\hat{\mathbf{z}}$ at $N{=}512$ vertices visible in the first frame and project their trajectories into the video.
For each vertex, a frozen point tracker~\cite{harley2025alltracker} compares its first-frame appearance with the image around its predicted pixel, producing a correlation map as in optical flow~\cite{teed2020raft}.
This map indicates where the matching image point may lie.
Each anchor gathers this feedback from nearby vertices through attention and uses it to guide the next motion-token update (\cref{fig:generator}).

\paragraph{Training and inference.}
We initialize the DiT from the 12-layer R-DMesh generator~\cite{wu2026rdmesh}, inserting a zero-gated copy after each block, and train it on 16-frame windows (reference and 15 target frames) with a flow-matching objective~\cite{lipman2023flow,liu2023rectified}.
Given a noisy latent $\mathbf{z}_t=t\,\mathbf{z}+(1-t)\,\boldsymbol{\epsilon}$, where $\boldsymbol{\epsilon}$ is Gaussian noise and $t\in[0,1]$ is the flow time, the network predicts the clean latent $\mathbf{z}$ with a mean squared error loss ($x_0$ prediction).
We add the tracker adapter in the final training stage: the generator makes an initial prediction, receives tracker feedback at that prediction, and learns to improve its next estimate.
At test time, we start from noise and use four Euler steps without guidance.
The first step uses video conditioning alone; each remaining step also uses tracker feedback from the previous prediction.
For longer sequences, the last predicted mesh becomes the reference for the next window.
We recompute its static code and anchors, then generate the next 15 frames.
Architecture and training details are in \cref{sec:supp_generator}.

\section{Experiments}
\label{sec:experiments}

\subsection{Setup}
\begin{figure*}[t]
\centering
\includegraphics[width=.245\linewidth]{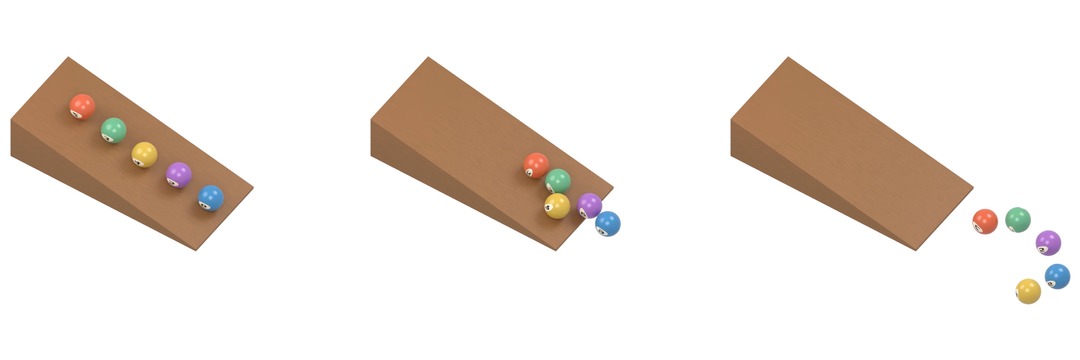}\hfill
\includegraphics[width=.245\linewidth]{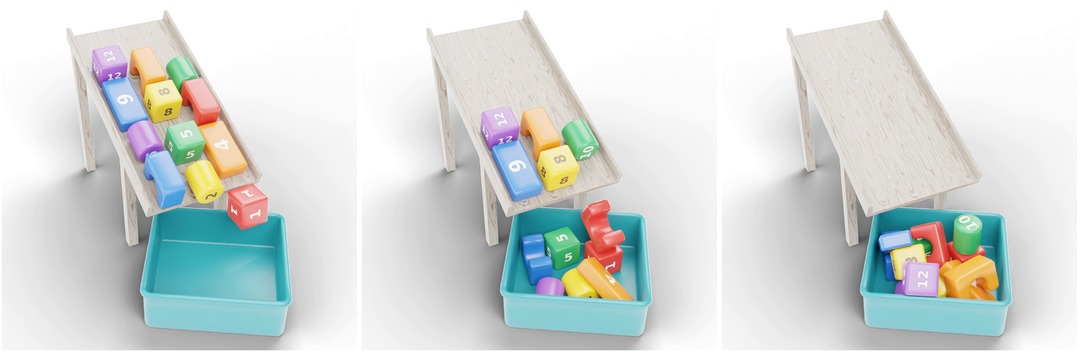}\hfill
\includegraphics[width=.245\linewidth]{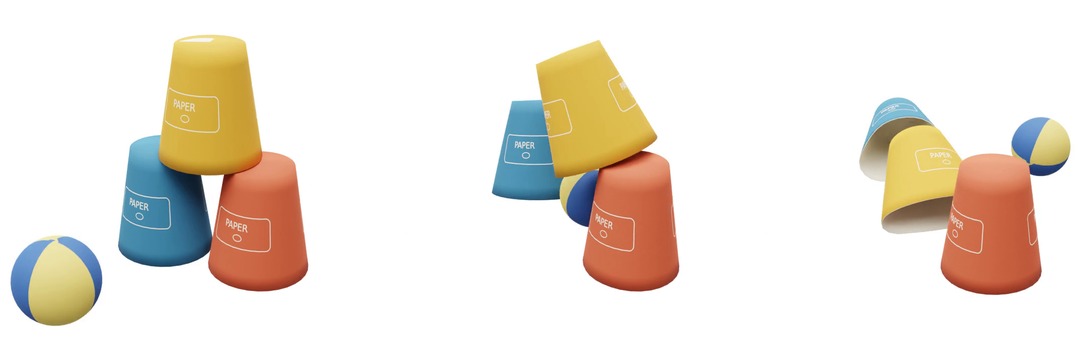}\hfill
\includegraphics[width=.245\linewidth]{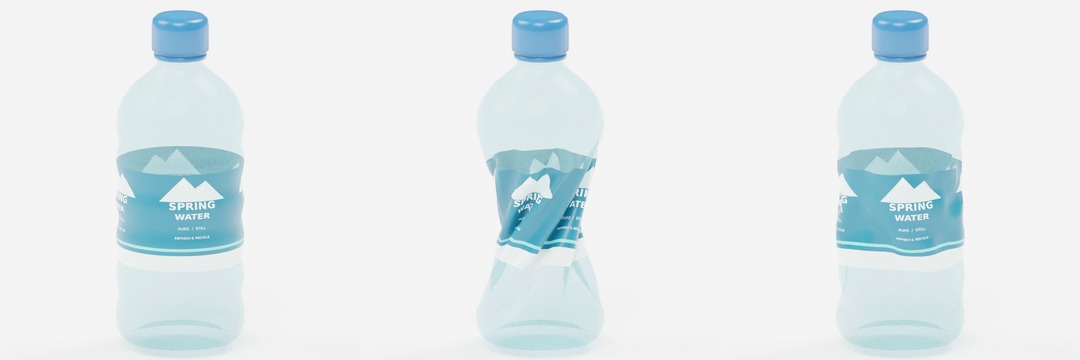}
\caption{\textbf{Examples from \synname,} our simulated multi-object data; three frames per sequence.}
\label{fig:syn_examples}
\end{figure*}

\paragraph{Data.}
\label{sec:exp_data}
Our 204K training clips come from TexVerse-Animation~\cite{zhang2025texverse}, Objaverse and Objaverse-XL~\cite{deitke2023objaverse,deitke2023objaversexl}, Articraft10K~\cite{zhou2026articraft}, DeformingThings4D~\cite{li20214dcomplete}, ClothTransformer~\cite{zhang2026clothtransformer} (VAE only), and our simulated multi-object dataset \synname (also VAE only; \cref{fig:syn_examples}, \cref{sec:supp_simulated}).
Reconstruction uses 464 clips in four categories: multi-object scenes (Multi), deformable objects (Deform.), skinned characters (Skinned) and articulated objects (Artic.). Video-to-4D uses 500 clips from eight sources (\cref{tab:supp_gen_detail}).
Our training split excludes all evaluation assets and their identified duplicates.
Data processing details are in \cref{sec:supp_data}.
\paragraph{Protocol.}
Unless stated otherwise, every method receives the dataset-preprocessed ground-truth mesh (\cref{sec:supp_data_cleanup}) at frame 0 of a 64-frame clip (48 frames for ARCTIC) and nothing else of the ground-truth geometry; the appendix also reports four 16-frame windows, where the ground truth at frames 0/16/32/48 is given to every method.
VAE reconstruction uses four chained blocks per 64 frames (\cref{sec:supp_vae_training}), as for AnimateAnyMesh and BiMotion; R-DMesh and Motion2VecSets encode all 64 frames jointly.
\paragraph{Metrics.}
For the VAEs we report end-point error (EPE), last-frame EPE (Last), maximum time-averaged per-vertex error (EPE-Max), face-normal error (Normal), log edge-length error (Edge), surface Chamfer-L1 distance (CD-L1), and novel-view silhouette IoU (IoU$_\text{nov}$), averaged equally over clips in the reconstruction comparison.
For video-to-4D we report surface-point EPE, image-plane error (EPE-2D), Normal, acceleration error (Accel), Chamfer-L1 (CD) and novel-view silhouette IoU (IoU$_\text{nov}$); ablations also report Edge.
EPE, Last, EPE-Max, CD-L1 and CD are in $10^{-2}$ of the ground-truth frame-0 bounding-box extent; Accel uses the same scale per frame$^2$. Edge is dimensionless ($10^{-2}$), Normal in degrees, EPE-2D in pixels and IoU in percent (\cref{sec:supp_protocol}).
Time is mean per-clip execution time in seconds, excluding model loading; agents report wall time for the reported run, including model queries and tool execution (\cref{sec:supp_timing}).
Cell colors mark the \colorbox{best_color}{best}, \colorbox{second_color}{second} and \colorbox{third_color}{third} result per column.
\begin{figure*}[t]
\centering
\includegraphics[width=\linewidth]{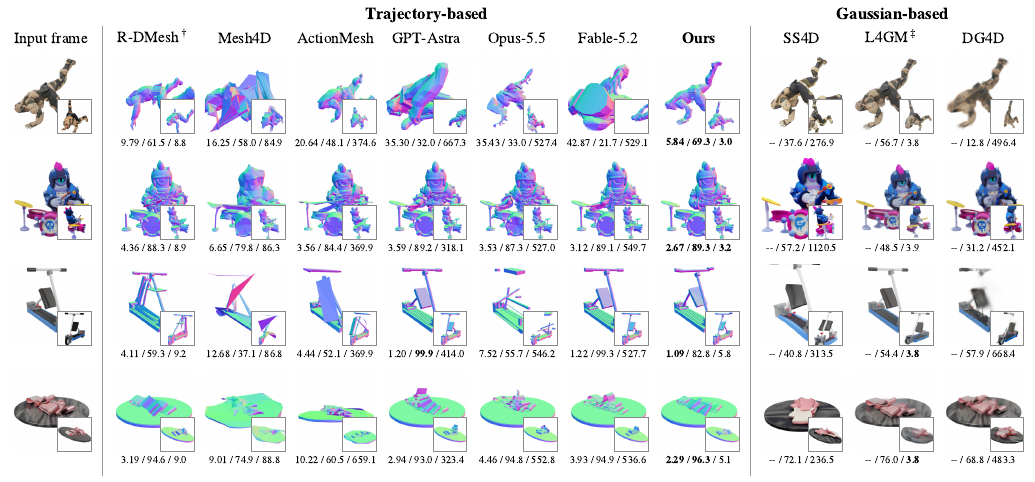} %
\caption{\textbf{Video-to-4D.} Input-view results with novel-view insets; the first column shows the selected input frame and GT geometry (inset). Numbers: EPE / IoU$_\text{nov}$ / runtime (s), with the best value per metric in each row in bold. Mesh methods share the frame-0 mesh and are shown with surface-normal colors; Gaussian methods have no EPE. R-DMesh$^\dagger$: fine-tuned VAE and generator.}
\label{fig:video_qual}
\end{figure*}
\paragraph{Baselines.}
We compare released motion VAEs AnimateAnyMesh~\cite{wu2025animateanymesh}, R-DMesh~\cite{wu2026rdmesh}, BiMotion~\cite{wang2026bimotion} and Motion2VecSets~\cite{cao2024motion2vecsets}.
We fine-tune AnimateAnyMesh and R-DMesh on our data ($^\dagger$); AnimateAnyMesh$^\dagger$ (AAM$^\dagger$) matches our latent layout ($512\times32$ per 16 frames).
Per-frame shape VAEs are compared in \cref{fig:supp_rd_surface}.

For video-to-4D, the feed-forward mesh baselines are Motion 3-to-4 (Motion324)~\cite{chen2026motion3to4}, R-DMesh~\cite{wu2026rdmesh}, Mesh4D~\cite{jiang2026mesh4d} and ActionMesh~\cite{sabathier2026actionmesh}, all conditioned on the ground-truth frame-0 mesh.
R-DMesh$^\dagger$ fine-tunes R-DMesh's VAE and generator on our data with its official recipe until convergence (\cref{sec:supp_rdmesh_adaptation_protocol}).
L4GM~\cite{ren2024l4gm} and SS4D~\cite{li2025ss4d} generate Gaussians from video alone, without temporal correspondence; their Chamfer distance uses a favorable frame-0 similarity alignment to ground truth.

The per-instance optimization baselines are DreamGaussian4D (DG4D)~\cite{ren2023dreamgaussian4d}, Puppeteer~\cite{song2025puppeteer} and three inverse-rendering agents on GPT-6 Astra~\cite{openai2026astrapricing}, Claude Opus 5.5 and Fable 5.2~\cite{anthropic2026models} (GPT-Astra, Opus-5.5, Fable-5.2), with exact cameras and masks; agents have a 600\,s budget per attempt, with failed cases continued or retried (\cref{sec:supp_baselines}).
Because these methods are costly, we compare them with \paper\ and the feed-forward baselines on a random subset of 92 clips with ground truth (\cref{tab:agentic,sec:supp_agentic}).

\subsection{Motion Reconstruction}
\label{sec:exp_recon}
Fine-tuned R-DMesh is the strongest baseline in average EPE (\cref{fig:rd}). Compared with it, our default model reduces EPE by 10\% (0.405 vs.\ 0.452), maximum per-vertex error by 53\%, face-normal error by 13\%, edge-length error by 53\%, and surface CD-L1 by 17\% (0.285 vs.\ 0.342); its last-frame EPE is higher (0.659 vs.\ 0.594; \cref{tab:recon}).
At the bit rate of R-DMesh$^\dagger$ ($C{=}20$), our VAE still has 9\% lower EPE (0.411 vs.\ 0.452) and 53\% lower EPE-Max (1.94 vs.\ 4.14; \cref{sec:supp_channel_rate}).
Our $C{=}32$ model achieves the lowest average EPE and outperforms all baselines on Multi, Skinned and Artic., with the largest EPE gain over fine-tuned R-DMesh on multi-object scenes. In Deform., AnimateAnyMesh$^\dagger$ and R-DMesh$^\dagger$ have lower EPE (0.472 and 0.516 vs.\ 0.519).
\Cref{fig:recon_qual} shows the baselines gluing nearby parts together.

\subsection{Video-to-4D}
\label{sec:exp_video}
\suppressfloats[t]
\begin{table}[t]
\begingroup
\centering
\small
\setlength{\tabcolsep}{2.6pt}
\resizebox{0.92\linewidth}{!}{%
\begin{tabular}{lccccccc}
\toprule
Method & EPE$\downarrow$ & EPE-2D$\downarrow$ & Normal$\downarrow$ & Accel$\downarrow$ & CD$\downarrow$ & IoU$_\text{nov}$ (\%)$\uparrow$ & Time (s)$\downarrow$ \\
\midrule
Motion324 & 16.17 & 35.8 & 26.8 & 0.629 & 8.63 & 59.2 & \best 1.1 \\
R-DMesh & \third 11.37 & \third 23.1 & \third 19.4 & \third 0.438 & \third 5.23 & \third 63.5 & \third 9.0 \\
R-DMesh$^\dagger$ & \second 8.39 & \second 16.4 & \second 15.7 & \second 0.401 & \second 3.92 & \second 70.0 & 9.1 \\
Mesh4D & 13.04 & 29.2 & 33.5 & 1.506 & 5.75 & 55.3 & 86 \\
ActionMesh & 17.31 & 38.2 & 25.2 & 0.509 & 9.13 & 55.5 & 373 \\
\textbf{Ours} & \best 5.00 & \best 9.3 & \best 12.1 & \best 0.334 & \best 2.19 & \best 76.4 & \second 4.4 \\
\bottomrule
\end{tabular}}
\caption{\textbf{Video-to-4D, trajectory-based methods on 500 clips.} $^\dagger$Fine-tuned; the original 4096-token inference configuration is retained. Gaussian-based and per-instance methods are in \cref{tab:agentic}.}
\label{tab:video}
\endgroup

\end{table}
\paragraph{Feed-forward methods.}
\paper performs best on every accuracy metric in \cref{tab:video}, including novel-view IoU, with 40\% lower EPE than the strongest baseline, fine-tuned R-DMesh.
On 4DCodeBench and ARCTIC, which no model is trained on, \paper\ lowers EPE by 23\% and 33\% relative to R-DMesh$^\dagger$ (\cref{tab:supp_gen_detail}).
Per-source results, the effect of fine-tuning R-DMesh and raw-mesh inputs are in \cref{tab:supp_gen_detail,tab:supp_rdmesh_finetune,sec:supp_raw_mesh}.
On the 92-clip subset, our Chamfer distance is over $4\times$ lower than that of the Gaussian-based L4GM and SS4D (\cref{tab:agentic}), after aligning their predictions to the ground-truth frame 0.
In \cref{fig:video_qual}, L4GM and SS4D match only the input view, while mesh baselines tear thin parts and distort articulated ones; \paper\ stays consistent in both views (see \cref{sec:supp_video_qual}).
It also scales to meshes of 1M vertices (35\,s and 24\,GB for generation), whereas R-DMesh runs out of memory from 64K vertices on (\cref{fig:supp_scaling}).

\paragraph{Official benchmarks.}
On the official clips, cameras and frames of the Mesh4D benchmark~\cite{jiang2026mesh4d} and ActionBench~\cite{sabathier2026actionmesh}, without tuning, \paper\ is the most accurate method (\cref{tab:official_bench}).
Its EPE is 3.09 vs.\ 4.24 for Mesh4D on the Mesh4D benchmark, and 2.05 vs.\ 3.47 for Mesh4D and 4.65 for ActionMesh on ActionBench.
The gain holds on objects outside our training data (3.79 vs.\ 4.71 and 2.59 vs.\ 3.97).

\paragraph{Imperfect first-frame meshes.}
All other results use the true first-frame mesh; in practice it often comes from an image-to-3D model.
\Cref{tab:mesh_perturb_main} changes only the input mesh and scores the motion of each input vertex against the true motion of the same point.
\paper\ stays more accurate than R-DMesh$^\dagger$ under every change: with a 20\% scale error its EPE (6.05) is still below that of R-DMesh$^\dagger$ with the exact mesh (8.39), fusing touching parts raises it by only 4\%, and with image-to-3D meshes it is 6.75 vs.\ 9.39.

\begin{figure}[t]
\centering
\includegraphics[width=\linewidth]{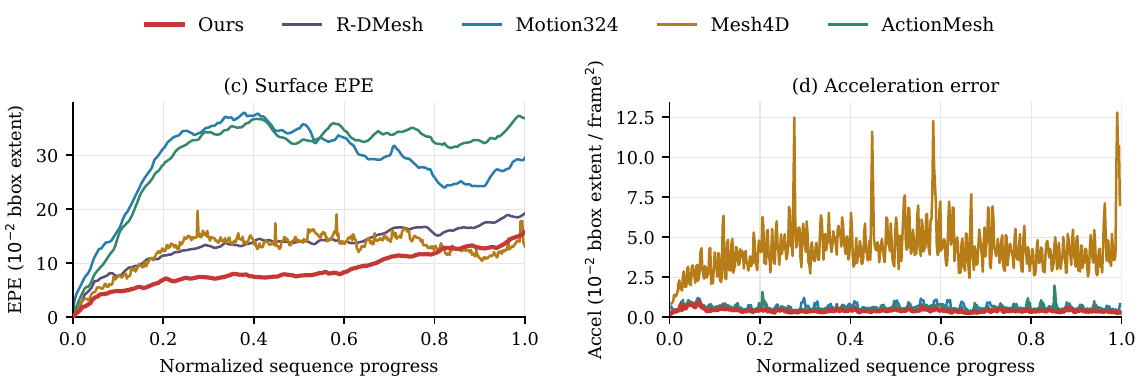}
\caption{\textbf{Long sequences} (15 clips of 301--512 frames). \paper\ stays most accurate and smoothest throughout.}
\label{fig:longseq}
\end{figure}

\paragraph{Long sequences.}
Chaining windows (\cref{sec:generator}) on 15 test sequences of 301--512 frames, given only the frame-0 mesh, gives an EPE of 8.67 vs.\ 12.47 for Mesh4D and much smoother motion (Accel 0.41 vs.\ 4.27; \cref{fig:longseq,fig:supp_longseq}).

\paragraph{Per-instance optimization.}
On the same 92-clip subset, \paper\ achieves the lowest CD and highest novel-view IoU among the evaluated per-instance optimization methods (\cref{tab:agentic}).
Compared with the best baseline for each metric, our CD is 51\% lower (1.69 vs.\ 3.47 for Fable-5.2), and our IoU is 2.4 percentage points higher (80.1\% vs.\ 77.7\% for GPT-Astra).
Puppeteer and DreamGaussian4D perform worse on both metrics.
Our pipeline takes 3.9\,s per clip, compared with 327--535\,s for these optimization methods, and the agents also cost US\$1.14--2.34 per clip in model queries (\cref{sec:supp_runtime,sec:supp_timing,sec:supp_cost}).
For methods with vertex correspondences, per-source EPE further shows that GPT-Astra and Fable-5.2 outperform \paper\ on synthetic articulated objects, while \paper\ has lower error on deformable and Objaverse assets (\cref{tab:supp_agentic}).

\begin{table}[t]
\begingroup
\centering
\scriptsize
\setlength{\tabcolsep}{2.5pt}
\renewcommand{\arraystretch}{0.9}
\begin{tabular}{@{}llcccccc@{}}
\toprule
& Method & EPE$\downarrow$ & Normal$\downarrow$ & Accel$\downarrow$ & CD$\downarrow$ & IoU$_\text{nov}$ (\%)$\uparrow$ & Time (s)$\downarrow$ \\
\midrule
\multirow{7}{*}{\shortstack[l]{\textit{Feed-}\\\textit{forward}}}
 & R-DMesh & 11.95 & 16.2 & \third 0.341 & 5.87 & 65.9 & 9.0 \\
 & R-DMesh$^\dagger$ & \second 8.48 & \second 12.1 & \second 0.312 & \third 4.13 & 72.5 & 9.0 \\
 & Mesh4D & 13.10 & 30.2 & 1.445 & 5.62 & 56.3 & 87 \\
 & Motion324 & 17.18 & 24.1 & 0.555 & 9.36 & 62.0 & \best 1.0 \\
 & ActionMesh & 19.05 & 22.8 & 0.428 & 10.11 & 57.4 & 378 \\
 & SS4D$^\ddagger$ & -- & -- & -- & 6.98 & 51.3 & 492 \\
 & L4GM$^\ddagger$ & -- & -- & -- & 9.75 & 46.0 & \third 4.1 \\
\cmidrule(lr){1-8}
\multirow{5}{*}{\shortstack[l]{\textit{Per-inst.}\\\textit{optim.}}}
 & Puppeteer & 19.00 & 21.7 & 0.786 & 9.81 & 52.8 & 339 \\
 & DG4D$^\ddagger$ & -- & -- & -- & 10.02 & 39.1 & 532 \\
 & GPT-Astra & 9.03 & \third 12.2 & 0.588 & 4.22 & \second 77.7 & 327 \\
 & Opus-5.5 & 13.95 & 17.6 & 1.879 & 6.39 & 67.9 & 527 \\
 & Fable-5.2 & \third 8.69 & 14.7 & 0.571 & \second 3.47 & \third 77.5 & 535 \\
\midrule
 & \textbf{Ours} & \best 3.60 & \best 8.6 & \best 0.249 & \best 1.69 & \best 80.1 & \second 3.9 \\
\bottomrule
\end{tabular}
\caption{\textbf{Video-to-4D, all method families on 92 clips.} $^\dagger$Fine-tuned on our training data. Feed-forward and per-instance optimization methods are detailed in \cref{sec:supp_agentic}. $^\ddagger$Gaussians lack surface correspondence, so EPE, Normal and Accel are undefined. DG4D: DreamGaussian4D. Per-source results: \cref{tab:supp_agentic}.}
\label{tab:agentic}
\endgroup

\end{table}
\begin{table}[t]
\centering
\footnotesize
\setlength{\tabcolsep}{3pt}
\begin{tabular}{l|ccc|ccc}
\toprule
& \multicolumn{3}{c|}{Mesh4D benchmark} & \multicolumn{3}{c}{ActionBench} \\
Method & EPE$\downarrow$ & IoU$_\text{nov}\uparrow$ & EPE$_\text{new}\downarrow$ & EPE$\downarrow$ & IoU$_\text{nov}\uparrow$ & EPE$_\text{new}\downarrow$ \\
\midrule
Motion324 & 7.16 & 67.8 & 8.90 & 6.07 & 70.7 & 7.68 \\
R-DMesh$^\dagger$ & \third 5.77 & \third 70.4 & \third 5.93 & \third 4.45 & 74.3 & \third 5.64 \\
Mesh4D & \second 4.24 & \second 72.3 & \second 4.71 & \second 3.47 & \second 75.5 & \second 3.97 \\
ActionMesh & 6.74 & 70.1 & 8.14 & 4.65 & \third 74.7 & 5.79 \\
\midrule
\textbf{Ours} & \best 3.09 & \best 78.0 & \best 3.79 & \best 2.05 & \best 83.7 & \best 2.59 \\
\bottomrule
\end{tabular}
\caption{\textbf{Video-to-4D on the official Mesh4D~\cite{jiang2026mesh4d} and ActionMesh~\cite{sabathier2026actionmesh} benchmarks} (48 and 128 clips). EPE$_\text{new}$: clips whose object is not in our training data (17 and 28). $^\dagger$Fine-tuned on our training data. CD and other metrics: \cref{tab:supp_mesh4dbench,tab:supp_actionbench}.}
\label{tab:official_bench}

\end{table}
\begin{table}[t]
\centering
\footnotesize
\setlength{\tabcolsep}{3pt}
\begin{tabular}{l|c|cc|cc}
\toprule
\multirow{2}{*}{Input mesh} & Mesh & \multicolumn{2}{c|}{EPE$\downarrow$} & \multicolumn{2}{c}{IoU$_\text{nov}\uparrow$} \\
 & IoU & Ours & R-DM$^\dagger$ & Ours & R-DM$^\dagger$ \\
\midrule
Exact & 100 & 5.00 & 8.39 & 76.4 & 70.0 \\
Scale $\pm$20\% & 56.9 & 6.05 & 8.99 & 52.8 & 50.4 \\
Fused contacts & 99.9 & 5.21 & 8.48 & 76.0 & 70.0 \\
Image-to-3D & 73.3 & 6.75 & 9.39 & 61.3 & 57.7 \\
\bottomrule
\end{tabular}
\caption{\textbf{Errors in the first-frame mesh} (500 clips). Mesh IoU: silhouette overlap of the input with the true mesh. R-DM$^\dagger$: R-DMesh$^\dagger$. More perturbations: \cref{tab:supp_mesh_perturb}.}
\label{tab:mesh_perturb_main}

\end{table}

\subsection{Ablations}
\label{sec:exp_ablation}
Each table lists our default first; training and comparison settings are in \cref{sec:supp_ablation}.
See \cref{sec:supp_results} for additional ablations.
\paragraph{Geodesic bias.}
Replacing the geodesic distance with Euclidean distance nearly doubles reconstruction EPE (0.405 to 0.803) and raises generation EPE by 12\% (5.00 to 5.61, \cref{tab:abl_geo}).
The Euclidean bias generates no better than no bias (5.61 vs.\ 5.59).
Most of the mean generation gain comes from separating connected components: adding only this connectivity to the Euclidean bias gives 5.18 (\cref{tab:abl_geo_full}).
The surface distance matters where points are close in space but far along the same surface, such as the hands and skirt in \cref{fig:geo_crosstalk}.
Over Euclidean distance plus connectivity, it lowers reconstruction EPE-Max by 44\% and, on the quarter of clips with the most such pairs, generation EPE-Max by 9\% (\cref{tab:supp_geo_where}), while mean generation EPE drops by 3\%.
We measure this with the cross-talk error (CTE), the error in the relative motion of vertex pairs that are close in space: for same-component pairs far apart along the surface, the geodesic distance lowers CTE by 56\% in reconstruction and 6\% in generation (\cref{tab:supp_crosstalk}).
\paragraph{Anchor sampling.}
Plain farthest point sampling leaves some connected components without an anchor in 174 of the 464 reconstruction clips, against 16 for our component-aware sampling, which lowers reconstruction EPE by 8\% (0.439 to 0.405; \cref{tab:abl_anchors}).
\providecommand{\ablhead}[1]{\toprule
& \multicolumn{4}{c|}{Reconstruction} & \multicolumn{6}{c}{Generation} \\
#1 & EPE$\downarrow$ & EPE-Max$\downarrow$ & Normal$\downarrow$ & Edge$\downarrow$ & EPE$\downarrow$ & EPE-Max$\downarrow$ & EPE-2D$\downarrow$ & Normal$\downarrow$ & Edge$\downarrow$ & CD$\downarrow$ \\
\midrule}
\begin{table}[t]
\centering
\small
\setlength{\tabcolsep}{3pt}
\resizebox{\linewidth}{!}{%
\begin{tabular}{lcccccccccc}
\toprule
 & \multicolumn{4}{c}{Reconstruction} & \multicolumn{6}{c}{Generation} \\
\cmidrule(lr){2-5}\cmidrule(lr){6-11}
Bias distance & EPE$\downarrow$ & EPE-Max$\downarrow$ & Normal$\downarrow$ & Edge$\downarrow$ & EPE$\downarrow$ & EPE-Max$\downarrow$ & EPE-2D$\downarrow$ & Normal$\downarrow$ & Edge$\downarrow$ & CD$\downarrow$ \\
\midrule
Geodesic-aware & \best 0.405 & \best 1.96 & \best 3.73 & \best 2.36 & \best 5.00 & \best 17.1 & \best 9.3 & \best 12.1 & \best 4.58 & \best 2.19 \\
Euclidean & \second 0.803 & \second 8.11 & \second 6.76 & \second 5.98 & \third 5.61 & \second 21.6 & \third 10.8 & \second 14.3 & \second 7.39 & \second 2.39 \\
No bias & \third 0.860 & \third 8.48 & \third 7.17 & \third 6.54 & \second 5.59 & \second 21.6 & \second 10.7 & \third 14.4 & \third 7.47 & \second 2.39 \\
\bottomrule
\end{tabular}}
\caption{\textbf{Ablation of the attention bias.} Rows differ in the distance of \cref{eq:geobias}; all keep component-aware anchors and both losses.}
\label{tab:abl_geo}
\end{table}
\begin{table}[t]
\centering
\small
\setlength{\tabcolsep}{3pt}
\resizebox{\linewidth}{!}{%
\begin{tabular}{cccccccccccc}
\toprule
\multicolumn{2}{c}{Loss} & \multicolumn{4}{c}{Reconstruction} & \multicolumn{6}{c}{Generation} \\
\cmidrule(lr){1-2}\cmidrule(lr){3-6}\cmidrule(lr){7-12}
$\mathcal{L}_{\mathrm{smooth}}$ & $\mathcal{L}_{\mathrm{edge}}$ & EPE$\downarrow$ & EPE-Max$\downarrow$ & Normal$\downarrow$ & Edge$\downarrow$ & EPE$\downarrow$ & EPE-Max$\downarrow$ & EPE-2D$\downarrow$ & Normal$\downarrow$ & Edge$\downarrow$ & CD$\downarrow$ \\
\midrule
\textcolor{green!50!black}{$\checkmark$} & \textcolor{green!50!black}{$\checkmark$} & 0.405 & \third 1.96 & 3.73 & \second 2.36 & \best 5.00 & \best 17.1 & \best 9.3 & \best 12.1 & \best 4.58 & \best 2.19 \\
-- & \textcolor{green!50!black}{$\checkmark$} & \second 0.365 & \second 1.86 & \best 3.45 & \best 2.28 & 5.23 & 17.6 & \third 9.5 & \third 12.6 & \second 5.01 & \third 2.30 \\
\textcolor{green!50!black}{$\checkmark$} & -- & \third 0.393 & \second 1.86 & \third 3.70 & \third 2.80 & \second 5.10 & \third 17.3 & \second 9.4 & \second 12.2 & \third 6.26 & \second 2.27 \\
-- & -- & \best 0.348 & \best 1.76 & \second 3.67 & 2.98 & \third 5.18 & \second 17.2 & \third 9.5 & 12.8 & 7.99 & \second 2.27 \\
\bottomrule
\end{tabular}}
\caption{\textbf{Ablation of training losses.} All rows use the geodesic bias. Checks indicate enabled losses.}
\label{tab:abl_loss}
\end{table}
\begin{table}[t]
\centering
\small
\setlength{\tabcolsep}{1pt}
\resizebox{\linewidth}{!}{%
\begin{tabular}{l@{\hspace{5pt}}cccccccccc}
\toprule
& \multicolumn{4}{c}{Reconstruction$^{*}$} & \multicolumn{6}{c}{Generation} \\
\cmidrule(lr){2-5}\cmidrule(lr){6-11}
Encoding & EPE$\downarrow$ & EPE-Max$\downarrow$ & Normal$\downarrow$ & Edge$\downarrow$ & EPE$\downarrow$ & EPE-Max$\downarrow$ & EPE-2D$\downarrow$ & Normal$\downarrow$ & Edge$\downarrow$ & CD$\downarrow$ \\
\midrule
Geodesic-aware VAE & \second 0.405 & \second 1.96 & \second 3.73 & \best 2.36 & \best 5.00 & \best 17.1 & \best 9.3 & \best 12.1 & \best 4.58 & \best 2.19 \\
AAM VAE latent$^\dagger$ & \third 0.603 & \third 8.03 & \third 12.18 & \third 12.77 & \third 6.20 & \third 23.3 & \third 12.3 & \third 20.4 & \third 17.66 & \third 2.61 \\
Raw vertex regression & \best 0.120 & \best 1.41 & \best 3.45 & \second 2.69 & \second 5.57 & \second 20.3 & \second 10.6 & \second 15.0 & \second 9.60 & \second 2.42 \\
\bottomrule
\end{tabular}}
\caption{\textbf{Ablation of latent space.} AAM denotes AnimateAnyMesh; $^\dagger$fine-tuned on our training data. $^*$Raw-vertex reconstruction interpolates ground-truth anchor trajectories to the mesh, so its error is nonzero.}
\label{tab:abl_latent}
\end{table}
\begin{table}[t]
\centering
\small
\setlength{\tabcolsep}{3pt}
\resizebox{\linewidth}{!}{%
\begin{tabular}{cccccccccccc}
\toprule
\multicolumn{2}{c}{Conditioning} & \multicolumn{4}{c}{Reconstruction} & \multicolumn{6}{c}{Generation} \\
\cmidrule(lr){1-2}\cmidrule(lr){3-6}\cmidrule(lr){7-12}
\shortstack{Tracker\\adapter} & \shortstack{Camera\\conditioning} & EPE$\downarrow$ & EPE-Max$\downarrow$ & Normal$\downarrow$ & Edge$\downarrow$ & EPE$\downarrow$ & EPE-Max$\downarrow$ & EPE-2D$\downarrow$ & Normal$\downarrow$ & Edge$\downarrow$ & CD$\downarrow$ \\
\midrule
\textcolor{green!50!black}{$\checkmark$} & \textcolor{green!50!black}{$\checkmark$} & 0.405 & 1.96 & 3.73 & 2.36 & \best 5.00 & \best 17.1 & \best 9.3 & \best 12.1 & \third 4.58 & \best 2.19 \\
-- & \textcolor{green!50!black}{$\checkmark$} & 0.405 & 1.96 & 3.73 & 2.36 & \third 5.45 & \third 18.5 & \third 10.7 & \third 13.5 & \second 4.30 & \third 2.34 \\
\textcolor{green!50!black}{$\checkmark$} & -- & 0.405 & 1.96 & 3.73 & 2.36 & \second 5.20 & \second 17.6 & \second 9.9 & \second 12.4 & 4.69 & \second 2.27 \\
-- & -- & 0.405 & 1.96 & 3.73 & 2.36 & 5.77 & 19.1 & 11.8 & 13.8 & \best 4.27 & 2.48 \\
\bottomrule
\end{tabular}}
\caption{\textbf{Ablation of generator design.} The tracker adapter improves image-plane alignment, and camera conditioning lowers generation EPE. All rows use four Euler steps.}
\label{tab:abl_gen}
\end{table}

\input{fig/geo_crosstalk_main}
\paragraph{Losses.}
The $\mathcal{L}_{\mathrm{smooth}}$ and $\mathcal{L}_{\mathrm{edge}}$ losses improve generation at the cost of some reconstruction accuracy (\cref{tab:abl_loss}).
Removing either or both lowers reconstruction EPE but raises generation EPE by 2--5\%; removing only $\mathcal{L}_{\mathrm{edge}}$ also increases generation Edge error from 4.58 to 6.26.
\paragraph{Latent space for generation.}
\label{sec:exp_generability}
We train the same generator on different latent spaces (\cref{tab:abl_latent}).
On AnimateAnyMesh$^\dagger$ latents its EPE rises by 24\% (6.20), yet it remains 26\% more accurate than R-DMesh$^\dagger$ (8.39): most of the gain over the baselines comes from the generator, and our latent lowers EPE by a further 19\%.
Generating raw anchor trajectories without a VAE reconstructs best but generates 11\% worse, so the VAE is needed for generability rather than for capacity.
\paragraph{Generator design.}
\label{sec:gen_ablation}
The tracker adapter improves trajectory and image-plane alignment: EPE drops from 5.45 to 5.00 and EPE-2D from 10.7 to 9.3 pixels, with a small increase in Edge error from 4.30 to 4.58 (\cref{tab:abl_gen}).
Removing camera conditioning raises EPE by 4\%.
Removing both raises EPE to 5.77 and EPE-2D to 11.8 pixels.
This variant receives the same inputs as the feed-forward baselines and is still 31\% more accurate than R-DMesh$^\dagger$ (8.39).
Other generator settings and experiments are in \cref{fig:euler_steps,tab:supp_gen_geo}.

\subsection{Applications}
\paragraph{Real-world videos.}
On DAVIS videos~\cite{pont2017davis}, we complete occluded objects with VACE~\cite{jiang2025vace}, reconstruct the first-frame mesh with an image-to-3D model~\cite{li2026pixal3d,sam3d2025,li2025triposg} and animate it from the completed video (\cref{fig:realworld}); details and more examples are in \cref{sec:supp_realworld}.
\Cref{tab:real} measures real-video errors: PhysTwin~\cite{jiang2025phystwin} and DyCheck~\cite{gao2022dycheck} give 3D tracks, ARCTIC gives meshes, and on DAVIS we use the 2D distance to dense video tracks.
\paper\ has the lowest 3D error on all three sets, agents included, and is on par with GPT-Astra in 2D.
A GPT-based judge also prefers \paper\ over every feed-forward baseline on all four sets (66--100\%; \cref{sec:supp_gpt_pairwise}).
\begin{table}[t]
\centering
\footnotesize%
\setlength{\tabcolsep}{3pt}
\begin{tabular}{lcccc}
\toprule
& DAVIS & DyCheck & PhysTwin & ARCTIC \\
& 2D (\%)$\downarrow$ & 3D (mm)$\downarrow$ & 3D (mm)$\downarrow$ & EPE$\downarrow$ \\
\midrule
R-DMesh & 11.0 & \second 59.4 & 39.4 & 8.77 \\
R-DMesh$^\dagger$ & -- & \third 59.7 & \second 34.3 & \second 6.40 \\
Motion324 & 18.8 & 79.4 & 42.4 & 13.04 \\
ActionMesh & 21.7 & 128.8 & 44.1 & 15.47 \\
GPT-Astra & \best 3.8 & 63.1 & \third 36.1 & \third 6.56 \\
Opus-5.5 & 5.7 & 64.5 & 40.8 & 25.51 \\
Fable-5.2 & \third 5.1 & 62.4 & \third 36.1 & 9.48 \\
\textbf{Ours} & \second 3.9 & \best 53.5 & \best 32.0 & \best 3.36 \\
\bottomrule
\end{tabular}
\caption{\textbf{Measured errors on real videos.} \paper\ has the lowest 3D error on every set with 3D ground truth. --: R-DMesh$^\dagger$ does not run on all DAVIS meshes.}
\label{tab:real}
\end{table}

\paragraph{Text-, image- and 3D-to-4D generation.}
Because \paper\ only needs a mesh and a video that starts from it, an off-the-shelf video generator~\cite{minimax2026h3} turns it into a 3D-, image- or text-to-4D generator (\cref{sec:supp_app}).
Different prompts animate the same asset in different ways, and every output keeps the input mesh, so it can be textured, rigged or edited once and reused across all motions (\cref{fig:supp_app_diversity}).

\section{Conclusion}
\label{sec:conclusion}
We presented \paper, a mesh-conditioned motion latent whose anchors attend along surface geodesics, and a generator that predicts it from video, so one model animates articulated, skinned, deformable and multi-object meshes with consistent topology.
Following the surface rather than space yields a latent that is accurate and easy to generate.

\paragraph{Limitations and future work.}
Fast motion within a window can reduce reconstruction accuracy. Our VAE deforms a fixed reference mesh and thus cannot represent topology changes. Errors also accumulate over chained windows.
Single-view ambiguity leaves depth motion and hidden parts weakly constrained, and on real videos, errors of the reconstructed mesh and the completed video propagate.
See the appendix for more details.

\paragraph{Acknowledgments.}
This project is supported by NSF Awards \#2331878, \#2340254, \#2312102, \#2414227, and \#2404385. We greatly appreciate the NCSA for providing computing resources.

{
    \small
    \bibliographystyle{ieeenat_fullname}
    \bibliography{main}

\begin{thebibliography}{132}
\providecommand{\natexlab}[1]{#1}
\providecommand{\url}[1]{\texttt{#1}}
\expandafter\ifx\csname urlstyle\endcsname\relax
  \providecommand{\doi}[1]{doi: #1}\else
  \providecommand{\doi}{doi: \begingroup \urlstyle{rm}\Url}\fi

\bibitem[Aigerman et~al.(2022)Aigerman, Gupta, Kim, Chaudhuri, Saito, and
  Groueix]{aigerman2022neuraljacobian}
Noam Aigerman, Kunal Gupta, Vladimir~G. Kim, Siddhartha Chaudhuri, Jun Saito,
  and Thibault Groueix.
\newblock Neural jacobian fields: Learning intrinsic mappings of arbitrary
  meshes.
\newblock \emph{ACM TOG}, 41\penalty0 (4), 2022.

\bibitem[Alexa and M{\"u}ller(2000)]{alexa2000representing}
Marc Alexa and Wolfgang M{\"u}ller.
\newblock Representing animations by principal components.
\newblock In \emph{Computer Graphics Forum (Eurographics)}, 2000.

\bibitem[{Anthropic}(2026{\natexlab{a}})]{anthropic2026models}
{Anthropic}.
\newblock Claude models overview.
\newblock
  \url{https://platform.claude.com/docs/en/about-claude/models/overview},
  2026{\natexlab{a}}.
\newblock Accessed November 16, 2026.

\bibitem[{Anthropic}(2026{\natexlab{b}})]{anthropic2026pricing}
{Anthropic}.
\newblock Claude {API} pricing.
\newblock \url{https://platform.claude.com/docs/en/about-claude/pricing},
  2026{\natexlab{b}}.
\newblock Accessed November 11, 2026.

\bibitem[Baran and Popovi{\'c}(2007)]{baran2007pinocchio}
Ilya Baran and Jovan Popovi{\'c}.
\newblock Automatic rigging and animation of {3D} characters.
\newblock \emph{ACM TOG (SIGGRAPH)}, 2007.

\bibitem[Bo{\v{z}}i{\v{c}} et~al.(2021)Bo{\v{z}}i{\v{c}}, Palafox,
  Zollh{\"o}fer, Thies, Dai, and Nie{\ss}ner]{bozic2021neural}
Alja{\v{z}} Bo{\v{z}}i{\v{c}}, Pablo Palafox, Michael Zollh{\"o}fer, Justus
  Thies, Angela Dai, and Matthias Nie{\ss}ner.
\newblock Neural deformation graphs for globally-consistent non-rigid
  reconstruction.
\newblock In \emph{CVPR}, pages 1450--1459, 2021.

\bibitem[Cao et~al.(2024)Cao, Luo, Zhang, Nie{\ss}ner, and
  Tang]{cao2024motion2vecsets}
Wei Cao, Chang Luo, Biao Zhang, Matthias Nie{\ss}ner, and Jiapeng Tang.
\newblock {Motion2VecSets}: {4D} latent vector set diffusion for non-rigid
  shape reconstruction and tracking.
\newblock In \emph{CVPR}, 2024.

\bibitem[Chang et~al.(2026)Chang, Zhao, Chan, and Tuzel]{chang2026lito}
Jen-Hao~Rick Chang, Xiaoming Zhao, Dorian Chan, and Oncel Tuzel.
\newblock {LiTo}: Surface light field tokenization.
\newblock In \emph{ICLR}, 2026.

\bibitem[Chen et~al.(2026)Chen, Chen, Zhang, Xu, and Chen]{chen2026motion3to4}
Hongyuan Chen, Xingyu Chen, Youjia Zhang, Zexiang Xu, and Anpei Chen.
\newblock Motion 3-to-4: {3D} motion reconstruction for {4D} synthesis.
\newblock In \emph{CVPR}, 2026.

\bibitem[Chen et~al.(2025{\natexlab{a}})Chen, Zhang, Tang, and
  Wonka]{chen2025v2m4}
Jianqi Chen, Biao Zhang, Xiangjun Tang, and Peter Wonka.
\newblock {V2M4}: {4D} mesh animation reconstruction from a single monocular
  video.
\newblock In \emph{ICCV}, 2025{\natexlab{a}}.

\bibitem[Chen et~al.(2025{\natexlab{b}})Chen, Zhang, Liang, Luo, Li, Liu, Li,
  Long, Feng, and Tan]{chen2025dora}
Rui Chen, Jianfeng Zhang, Yixun Liang, Guan Luo, Weiyu Li, Jiarui Liu, Xiu Li,
  Xiaoxiao Long, Jiashi Feng, and Ping Tan.
\newblock Dora: Sampling and benchmarking for {3D} shape variational
  auto-encoders.
\newblock In \emph{CVPR}, 2025{\natexlab{b}}.

\bibitem[Cheng et~al.(2023)Cheng, Ma, Guan, Torralba, and Wang]{cheng2023sfd}
Tianhang Cheng, Wei-Chiu Ma, Kaiyu Guan, Antonio Torralba, and Shenlong Wang.
\newblock Structure from duplicates: Neural inverse graphics from a pile of
  objects.
\newblock In \emph{NeurIPS}, 2023.

\bibitem[Cheng et~al.(2025)Cheng, Zhai, Chen, Zhou, Deng, Li, Zhao, Shiu, Zhao,
  Xu, Wang, Shen, Wang, Ainsworth, Guan, and Wang]{cheng2025demeter}
Tianhang Cheng, Albert~J. Zhai, Evan~Z. Chen, Rui Zhou, Yawen Deng, Zitong Li,
  Kejie Zhao, Janice Shiu, Qianyu Zhao, Yide Xu, Xinlei Wang, Yuan Shen, Sheng
  Wang, Lisa Ainsworth, Kaiyu Guan, and Shenlong Wang.
\newblock Demeter: A parametric model of crop plant morphology from the real
  world.
\newblock In \emph{ICCV}, 2025.

\bibitem[Deitke et~al.(2023{\natexlab{a}})Deitke, Liu, Wallingford, Ngo,
  Michel, Kusupati, Fan, Laforte, Voleti, Gadre, VanderBilt, Kembhavi,
  Vondrick, Gkioxari, Ehsani, Schmidt, and Farhadi]{deitke2023objaversexl}
Matt Deitke, Ruoshi Liu, Matthew Wallingford, Huong Ngo, Oscar Michel, Aditya
  Kusupati, Alan Fan, Christian Laforte, Vikram Voleti, Samir~Yitzhak Gadre,
  Eli VanderBilt, Aniruddha Kembhavi, Carl Vondrick, Georgia Gkioxari, Kiana
  Ehsani, Ludwig Schmidt, and Ali Farhadi.
\newblock {Objaverse-XL}: A universe of 10{M}+ {3D} objects.
\newblock In \emph{NeurIPS Datasets and Benchmarks Track}, 2023{\natexlab{a}}.

\bibitem[Deitke et~al.(2023{\natexlab{b}})Deitke, Schwenk, Salvador, Weihs,
  Michel, VanderBilt, Schmidt, Ehsani, Kembhavi, and
  Farhadi]{deitke2023objaverse}
Matt Deitke, Dustin Schwenk, Jordi Salvador, Luca Weihs, Oscar Michel, Eli
  VanderBilt, Ludwig Schmidt, Kiana Ehsani, Aniruddha Kembhavi, and Ali
  Farhadi.
\newblock Objaverse: A universe of annotated {3D} objects.
\newblock In \emph{CVPR}, 2023{\natexlab{b}}.

\bibitem[Dionne and de~Lasa(2013)]{dionne2013geodesic}
Olivier Dionne and Martin de Lasa.
\newblock Geodesic voxel binding for production character meshes.
\newblock In \emph{SCA}, 2013.

\bibitem[Eldar et~al.(1997)Eldar, Lindenbaum, Porat, and
  Zeevi]{eldar1997farthest}
Yuval Eldar, Michael Lindenbaum, Moshe Porat, and Yehoshua~Y. Zeevi.
\newblock The farthest point strategy for progressive image sampling.
\newblock \emph{IEEE TIP}, 1997.

\bibitem[Esser et~al.(2024)Esser, Kulal, Blattmann, Entezari, M{\"u}ller,
  Saini, Levi, Lorenz, Sauer, Boesel, Podell, Dockhorn, English, Lacey,
  Goodwin, Marek, and Rombach]{esser2024sd3}
Patrick Esser, Sumith Kulal, Andreas Blattmann, Rahim Entezari, Jonas
  M{\"u}ller, Harry Saini, Yam Levi, Dominik Lorenz, Axel Sauer, Frederic
  Boesel, Dustin Podell, Tim Dockhorn, Zion English, Kyle Lacey, Alex Goodwin,
  Yannik Marek, and Robin Rombach.
\newblock Scaling rectified flow transformers for high-resolution image
  synthesis.
\newblock In \emph{ICML}, 2024.

\bibitem[Fan et~al.(2023)Fan, Taheri, Tzionas, Kocabas, Kaufmann, Black, and
  Hilliges]{fan2023arctic}
Zicong Fan, Omid Taheri, Dimitrios Tzionas, Muhammed Kocabas, Manuel Kaufmann,
  Michael~J. Black, and Otmar Hilliges.
\newblock {ARCTIC}: A dataset for dexterous bimanual hand-object manipulation.
\newblock In \emph{CVPR}, 2023.

\bibitem[Gao et~al.(2022)Gao, Li, Tulsiani, Russell, and
  Kanazawa]{gao2022dycheck}
Hang Gao, Ruilong Li, Shubham Tulsiani, Bryan Russell, and Angjoo Kanazawa.
\newblock Monocular dynamic view synthesis: A reality check.
\newblock In \emph{Advances in Neural Information Processing Systems
  (NeurIPS)}, 2022.

\bibitem[Gat et~al.(2025)Gat, Raab, Tevet, Reshef, Bermano, and
  Cohen-Or]{gat2025anytop}
Inbar Gat, Sigal Raab, Guy Tevet, Yuval Reshef, Amit~H. Bermano, and Daniel
  Cohen-Or.
\newblock {AnyTop}: Character animation diffusion with any topology.
\newblock In \emph{SIGGRAPH}, 2025.

\bibitem[Gong et~al.(2026)Gong, Wen, {Dao Thien Phong}, Xu, He, Wang, Zhang,
  Li, Hou, Lian, He, Zhang, and Zhang]{gong2026mocapanythingv2}
Kehong Gong, Zhengyu Wen, {Dao Thien Phong}, Mingxi Xu, Weixia He, Qi Wang,
  Ning Zhang, Zhengyu Li, Guanli Hou, Dongze Lian, Xiaoyu He, Mingyuan Zhang,
  and Hanwang Zhang.
\newblock {MoCapAnything V2}: End-to-end motion capture for arbitrary
  skeletons.
\newblock \emph{arXiv preprint arXiv:2604.28130}, 2026.

\bibitem[Guo et~al.(2025)Guo, Xiang, Ma, Zhou, Li, and
  Zhang]{guo2025makeitanimatable}
Zhiyang Guo, Jinxu Xiang, Kai Ma, Wengang Zhou, Houqiang Li, and Ran Zhang.
\newblock Make-it-animatable: An efficient framework for authoring
  animation-ready {3D} characters.
\newblock In \emph{CVPR}, 2025.

\bibitem[Harley et~al.(2025)Harley, You, Sun, Zheng, Raghuraman, Gu, Liang,
  Chu, Dave, Tokmakov, You, Ambrus, Fragkiadaki, and
  Guibas]{harley2025alltracker}
Adam~W. Harley, Yang You, Xinglong Sun, Yang Zheng, Nikhil Raghuraman, Yunqi
  Gu, Sheldon Liang, Wen-Hsuan Chu, Achal Dave, Pavel Tokmakov, Suya You, Rares
  Ambrus, Katerina Fragkiadaki, and Leonidas~J. Guibas.
\newblock {AllTracker}: Efficient dense point tracking at high resolution.
\newblock In \emph{ICCV}, 2025.

\bibitem[Huang et~al.(2026)Huang, Zou, He, Chang, Pu, Yang, Guo, Cao, and
  Qi]{huang2026anigen}
Yi-Hua Huang, Zi-Xin Zou, Yuting He, Chirui Chang, Cheng-Feng Pu, Ziyi Yang,
  Yuan-Chen Guo, Yan-Pei Cao, and Xiaojuan Qi.
\newblock {AniGen}: Unified {S$^3$} fields for animatable {3D} asset
  generation.
\newblock In \emph{SIGGRAPH}, 2026.

\bibitem[Huang et~al.(2025)Huang, Feng, Sun, Guo, Cao, and
  Sheng]{huang2025animax}
Zehuan Huang, Haoran Feng, Yangtian Sun, Yuanchen Guo, Yanpei Cao, and Lu
  Sheng.
\newblock {AnimaX}: Animating the inanimate in {3D} with joint video-pose
  diffusion models.
\newblock \emph{arXiv preprint arXiv:2506.19851}, 2025.

\bibitem[Jacobson et~al.(2011)Jacobson, Baran, Popovi{\'c}, and
  Sorkine]{jacobson2011bounded}
Alec Jacobson, Ilya Baran, Jovan Popovi{\'c}, and Olga Sorkine.
\newblock Bounded biharmonic weights for real-time deformation.
\newblock \emph{ACM TOG (SIGGRAPH)}, 2011.

\bibitem[James and Twigg(2005)]{james2005skinning}
Doug~L. James and Christopher~D. Twigg.
\newblock Skinning mesh animations.
\newblock \emph{ACM TOG}, 24\penalty0 (3), 2005.

\bibitem[Jeong et~al.(2025)Jeong, Huang, Ye, Mitra, and
  Ceylan]{jeong2025track4gen}
Hyeonho Jeong, Chun-Hao~P. Huang, Jong~Chul Ye, Niloy~J. Mitra, and Duygu
  Ceylan.
\newblock {Track4Gen}: Teaching video diffusion models to track points improves
  video generation.
\newblock In \emph{CVPR}, pages 7276--7287, 2025.

\bibitem[Jiang et~al.(2020)Jiang, Huang, Tagliasacchi, and
  Guibas]{jiang2020shapeflow}
Chiyu Jiang, Jingwei Huang, Andrea Tagliasacchi, and Leonidas Guibas.
\newblock {ShapeFlow}: Learnable deformation flows among {3D} shapes.
\newblock In \emph{NeurIPS}, 2020.

\bibitem[Jiang et~al.(2025{\natexlab{a}})Jiang, Hsu, Zhang, Yu, Wang, and
  Li]{jiang2025phystwin}
Hanxiao Jiang, Hao-Yu Hsu, Kaifeng Zhang, Hsin-Ni Yu, Shenlong Wang, and Yunzhu
  Li.
\newblock Phystwin: Physics-informed reconstruction and simulation of
  deformable objects from videos.
\newblock In \emph{Proceedings of the IEEE/CVF International Conference on
  Computer Vision (ICCV)}, 2025{\natexlab{a}}.

\bibitem[Jiang et~al.(2024{\natexlab{a}})Jiang, Yu, Cao, Wang, Hu, and
  Gao]{jiang2024animate3d}
Yanqin Jiang, Chaohui Yu, Chenjie Cao, Fan Wang, Weiming Hu, and Jin Gao.
\newblock {Animate3D}: Animating any {3D} model with multi-view video
  diffusion.
\newblock In \emph{NeurIPS}, 2024{\natexlab{a}}.

\bibitem[Jiang et~al.(2024{\natexlab{b}})Jiang, Zhang, Gao, Hu, and
  Yao]{jiang2024consistent4d}
Yanqin Jiang, Li Zhang, Jin Gao, Weiming Hu, and Yao Yao.
\newblock {Consistent4D}: Consistent 360{\textdegree} dynamic object generation
  from monocular video.
\newblock In \emph{ICLR}, 2024{\natexlab{b}}.

\bibitem[Jiang et~al.(2025{\natexlab{b}})Jiang, Han, Mao, Zhang, Pan, and
  Liu]{jiang2025vace}
Zeyinzi Jiang, Zhen Han, Chaojie Mao, Jingfeng Zhang, Yulin Pan, and Yu Liu.
\newblock {VACE}: All-in-one video creation and editing.
\newblock In \emph{ICCV}, 2025{\natexlab{b}}.

\bibitem[Jiang et~al.(2026)Jiang, Zheng, Laina, Larlus, and
  Vedaldi]{jiang2026mesh4d}
Zeren Jiang, Chuanxia Zheng, Iro Laina, Diane Larlus, and Andrea Vedaldi.
\newblock {Mesh4D}: {4D} mesh reconstruction and tracking from monocular video.
\newblock In \emph{CVPR}, 2026.

\bibitem[Kabsch(1976)]{kabsch1976solution}
Wolfgang Kabsch.
\newblock A solution for the best rotation to relate two sets of vectors.
\newblock \emph{Acta Crystallographica Section A}, 32\penalty0 (5):\penalty0
  922--923, 1976.

\bibitem[Kanazawa et~al.(2018)Kanazawa, Tulsiani, Efros, and
  Malik]{kanazawa2018cmr}
Angjoo Kanazawa, Shubham Tulsiani, Alexei~A. Efros, and Jitendra Malik.
\newblock Learning category-specific mesh reconstruction from image
  collections.
\newblock In \emph{ECCV}, 2018.

\bibitem[Karni and Gotsman(2000)]{karni2000spectral}
Zachi Karni and Craig Gotsman.
\newblock Spectral compression of mesh geometry.
\newblock In \emph{SIGGRAPH}, 2000.

\bibitem[Kingma and Welling(2014)]{kingma2014vae}
Diederik~P. Kingma and Max Welling.
\newblock Auto-encoding variational {B}ayes.
\newblock In \emph{ICLR}, 2014.

\bibitem[Kwon et~al.(2026)Kwon, Choi, Shin, Kim, Lee, and Kim]{kwon2026morphos}
Minkyung Kwon, Jinhyeok Choi, Youngjin Shin, Jaeyeong Kim, JongMin Lee, and
  Seungryong Kim.
\newblock {MORPHOS}: Autoregressive {4D} generation with temporal structured
  latents.
\newblock \emph{arXiv preprint arXiv:2606.02491}, 2026.

\bibitem[Le and Deng(2012)]{le2012ssdr}
Binh~Huy Le and Zhigang Deng.
\newblock Smooth skinning decomposition with rigid bones.
\newblock \emph{ACM TOG (SIGGRAPH Asia)}, 2012.

\bibitem[Lei and Daniilidis(2022)]{lei2022cadex}
Jiahui Lei and Kostas Daniilidis.
\newblock {CaDeX}: Learning canonical deformation coordinate space for dynamic
  surface representation via neural homeomorphism.
\newblock In \emph{CVPR}, 2022.

\bibitem[Lei et~al.(2025)Lei, Weng, Harley, Guibas, and
  Daniilidis]{lei2025mosca}
Jiahui Lei, Yijia Weng, Adam~W. Harley, Leonidas Guibas, and Kostas Daniilidis.
\newblock {MoSca}: Dynamic {Gaussian} fusion from casual videos via {4D} motion
  scaffolds.
\newblock In \emph{CVPR}, 2025.

\bibitem[Li et~al.(2026)Li, Zhao, Chen, Hu, Guo, Zhang, Shan, and
  Hu]{li2026pixal3d}
Dong-Yang Li, Wang Zhao, Yuxin Chen, Wenbo Hu, Meng-Hao Guo, Fang-Lue Zhang,
  Ying Shan, and Shi-Min Hu.
\newblock {Pixal3D}: Pixel-aligned {3D} generation from images.
\newblock \emph{arXiv preprint arXiv:2605.10922}, 2026.

\bibitem[Li et~al.(2025{\natexlab{a}})Li, Zheng, Rupprecht, and
  Vedaldi]{li2025puppetmaster}
Ruining Li, Chuanxia Zheng, Christian Rupprecht, and Andrea Vedaldi.
\newblock {Puppet-Master}: Scaling interactive video generation as a motion
  prior for part-level dynamics.
\newblock In \emph{ICCV}, 2025{\natexlab{a}}.

\bibitem[Li et~al.(2021)Li, Takehara, Taketomi, Zheng, and
  Nie{\ss}ner]{li20214dcomplete}
Yang Li, Hikari Takehara, Takafumi Taketomi, Bo Zheng, and Matthias
  Nie{\ss}ner.
\newblock {4DComplete}: Non-rigid motion estimation beyond the observable
  surface.
\newblock In \emph{ICCV}, pages 12706--12716, 2021.

\bibitem[Li et~al.(2025{\natexlab{b}})Li, Zou, Liu, Wang, Liang, Yu, Liu, Guo,
  Liang, Ouyang, and Cao]{li2025triposg}
Yangguang Li, Zi-Xin Zou, Zexiang Liu, Dehu Wang, Yuan Liang, Zhipeng Yu,
  Xingchao Liu, Yuan-Chen Guo, Ding Liang, Wanli Ouyang, and Yan-Pei Cao.
\newblock {TripoSG}: High-fidelity {3D} shape synthesis using large-scale
  rectified flow models.
\newblock \emph{arXiv preprint arXiv:2502.06608}, 2025{\natexlab{b}}.

\bibitem[Li et~al.(2024)Li, Chen, and Liu]{li2024dreammesh4d}
Zhiqi Li, Yiming Chen, and Peidong Liu.
\newblock {DreamMesh4D}: Video-to-{4D} generation with sparse-controlled
  {Gaussian}-mesh hybrid representation.
\newblock In \emph{NeurIPS}, 2024.

\bibitem[Li et~al.(2025{\natexlab{c}})Li, Zhang, Wu, Tan, Wang, and
  Lin]{li2025ss4d}
Zhibing Li, Mengchen Zhang, Tong Wu, Jing Tan, Jiaqi Wang, and Dahua Lin.
\newblock {SS4D}: Native {4D} generative model via structured spacetime
  latents.
\newblock \emph{ACM TOG (SIGGRAPH Asia)}, 2025{\natexlab{c}}.

\bibitem[Liang et~al.(2024)Liang, Yin, Xu, Liang, Wang, Plataniotis, Zhao, and
  Wei]{liang2024diffusion4d}
Hanwen Liang, Yuyang Yin, Dejia Xu, Hanxue Liang, Zhangyang Wang,
  Konstantinos~N. Plataniotis, Yao Zhao, and Yunchao Wei.
\newblock {Diffusion4D}: Fast spatial-temporal consistent {4D} generation via
  video diffusion models.
\newblock In \emph{NeurIPS}, 2024.

\bibitem[Lipman et~al.(2023)Lipman, Chen, Ben-Hamu, Nickel, and
  Le]{lipman2023flow}
Yaron Lipman, Ricky T.~Q. Chen, Heli Ben-Hamu, Maximilian Nickel, and Matt Le.
\newblock Flow matching for generative modeling.
\newblock In \emph{ICLR}, 2023.

\bibitem[Liu et~al.(2025)Liu, Xu, Yifan, Tan, Xu, Wang, Su, and
  Shi]{liu2025riganything}
Isabella Liu, Zhan Xu, Wang Yifan, Hao Tan, Zexiang Xu, Xiaolong Wang, Hao Su,
  and Zifan Shi.
\newblock {RigAnything}: Template-free autoregressive rigging for diverse {3D}
  assets.
\newblock \emph{ACM TOG (SIGGRAPH)}, 2025.

\bibitem[Liu et~al.(2023)Liu, Gong, and Liu]{liu2023rectified}
Xingchao Liu, Chengyue Gong, and Qiang Liu.
\newblock Flow straight and fast: Learning to generate and transfer data with
  rectified flow.
\newblock In \emph{ICLR}, 2023.

\bibitem[Loper et~al.(2015)Loper, Mahmood, Romero, Pons-Moll, and
  Black]{loper2015smpl}
Matthew Loper, Naureen Mahmood, Javier Romero, Gerard Pons-Moll, and Michael~J.
  Black.
\newblock {SMPL}: A skinned multi-person linear model.
\newblock \emph{ACM TOG (SIGGRAPH Asia)}, 2015.

\bibitem[Lu et~al.(2026)Lu, Xu, Hu, Zhu, Zhao, Yeung, Shan, and
  Liu]{lu2026track4world}
Jiahao Lu, Jiayi Xu, Wenbo Hu, Ruijie Zhu, Chengfeng Zhao, Sai-Kit Yeung, Ying
  Shan, and Yuan Liu.
\newblock Track4world: Feedforward world-centric dense 3d tracking of all
  pixels.
\newblock In \emph{ECCV}, pages 184--204. Springer, 2026.

\bibitem[Macklin(2022)]{macklin2022warp}
Miles Macklin.
\newblock Warp: A high-performance {Python} framework for {GPU} simulation and
  graphics.
\newblock NVIDIA GPU Technology Conference (GTC), 2022.

\bibitem[Magnenat-Thalmann et~al.(1988)Magnenat-Thalmann, Laperri{\`e}re, and
  Thalmann]{magnenat1988joint}
Nadia Magnenat-Thalmann, Richard Laperri{\`e}re, and Daniel Thalmann.
\newblock Joint-dependent local deformations for hand animation and object
  grasping.
\newblock In \emph{Graphics Interface}, 1988.

\bibitem[Masci et~al.(2015)Masci, Boscaini, Bronstein, and
  Vandergheynst]{masci2015geodesic}
Jonathan Masci, Davide Boscaini, Michael~M. Bronstein, and Pierre
  Vandergheynst.
\newblock Geodesic convolutional neural networks on {Riemannian} manifolds.
\newblock In \emph{ICCV Workshops}, 2015.

\bibitem[Mill{\'a}n et~al.(2025)Mill{\'a}n, Dai, and
  Nie{\ss}ner]{millan2025animating}
Marc Bened{\'i}~San Mill{\'a}n, Angela Dai, and Matthias Nie{\ss}ner.
\newblock Animating the uncaptured: Humanoid mesh animation with video
  diffusion models.
\newblock \emph{arXiv preprint arXiv:2503.15996}, 2025.

\bibitem[{MiniMax}(2026)]{minimax2026h3}
{MiniMax}.
\newblock Minimax h3: An open model breaking the boundaries between tasks and
  modalities.
\newblock \url{https://www.minimax.io/blog/minimax-h3}, 2026.
\newblock Official technical blog.

\bibitem[Mitchell et~al.(1987)Mitchell, Mount, and
  Papadimitriou]{mitchell1987discrete}
Joseph S.~B. Mitchell, David~M. Mount, and Christos~H. Papadimitriou.
\newblock The discrete geodesic problem.
\newblock \emph{SIAM Journal on Computing}, 1987.

\bibitem[Monti et~al.(2017)Monti, Boscaini, Masci, Rodol{\`a}, Svoboda, and
  Bronstein]{monti2017monet}
Federico Monti, Davide Boscaini, Jonathan Masci, Emanuele Rodol{\`a}, Jan
  Svoboda, and Michael~M. Bronstein.
\newblock Geometric deep learning on graphs and manifolds using mixture model
  {CNNs}.
\newblock In \emph{CVPR}, 2017.

\bibitem[Muralikrishnan et~al.(2025)Muralikrishnan, Dutt, and
  Mitra]{muralikrishnan2025smf}
Sanjeev Muralikrishnan, Niladri~Shekhar Dutt, and Niloy~J. Mitra.
\newblock {SMF}: Template-free and rig-free animation transfer using kinetic
  codes.
\newblock \emph{ACM TOG (SIGGRAPH Asia)}, 2025.

\bibitem[Newcombe et~al.(2015)Newcombe, Fox, and
  Seitz]{newcombe2015dynamicfusion}
Richard~A. Newcombe, Dieter Fox, and Steven~M. Seitz.
\newblock {DynamicFusion}: Reconstruction and tracking of non-rigid scenes in
  real-time.
\newblock In \emph{CVPR}, 2015.

\bibitem[{Newton contributors}(2025)]{newton2025}
{Newton contributors}.
\newblock Newton: An open-source, {GPU}-accelerated physics engine.
\newblock \url{https://github.com/newton-physics/newton}, 2025.

\bibitem[Niemeyer et~al.(2019)Niemeyer, Mescheder, Oechsle, and
  Geiger]{niemeyer2019occupancy}
Michael Niemeyer, Lars Mescheder, Michael Oechsle, and Andreas Geiger.
\newblock Occupancy flow: {4D} reconstruction by learning particle dynamics.
\newblock In \emph{ICCV}, 2019.

\bibitem[{OpenAI}(2026)]{openai2026astrapricing}
{OpenAI}.
\newblock {GPT-6 Astra}: Model and api pricing.
\newblock \url{https://developers.openai.com/api/docs/models/gpt-6-astra},
  2026.
\newblock Accessed November 10, 2026.

\bibitem[Palafox et~al.(2021)Palafox, Bo{\v{z}}i{\v{c}}, Thies, Nie{\ss}ner,
  and Dai]{palafox2021npms}
Pablo Palafox, Alja{\v{z}} Bo{\v{z}}i{\v{c}}, Justus Thies, Matthias
  Nie{\ss}ner, and Angela Dai.
\newblock {NPMs}: Neural parametric models for {3D} deformable shapes.
\newblock In \emph{ICCV}, 2021.

\bibitem[Peebles and Xie(2023)]{peebles2023dit}
William Peebles and Saining Xie.
\newblock Scalable diffusion models with transformers.
\newblock In \emph{ICCV}, 2023.

\bibitem[Pont-Tuset et~al.(2017)Pont-Tuset, Perazzi, Caelles, Arbel{\'a}ez,
  Sorkine-Hornung, and Van~Gool]{pont2017davis}
Jordi Pont-Tuset, Federico Perazzi, Sergi Caelles, Pablo Arbel{\'a}ez,
  Alexander Sorkine-Hornung, and Luc Van~Gool.
\newblock The 2017 {DAVIS} challenge on video object segmentation.
\newblock \emph{arXiv preprint arXiv:1704.00675}, 2017.

\bibitem[Press et~al.(2022)Press, Smith, and Lewis]{press2022alibi}
Ofir Press, Noah~A. Smith, and Mike Lewis.
\newblock Train short, test long: Attention with linear biases enables input
  length extrapolation.
\newblock In \emph{ICLR}, 2022.

\bibitem[Ranjan et~al.(2018)Ranjan, Bolkart, Sanyal, and Black]{ranjan2018coma}
Anurag Ranjan, Timo Bolkart, Soubhik Sanyal, and Michael~J. Black.
\newblock Generating {3D} faces using convolutional mesh autoencoders.
\newblock In \emph{ECCV}, 2018.

\bibitem[Ren et~al.(2023)Ren, Pan, Tang, Zhang, Cao, Zeng, and
  Liu]{ren2023dreamgaussian4d}
Jiawei Ren, Liang Pan, Jiaxiang Tang, Chi Zhang, Ang Cao, Gang Zeng, and Ziwei
  Liu.
\newblock {DreamGaussian4D}: Generative {4D} {Gaussian} splatting.
\newblock \emph{arXiv preprint arXiv:2312.17142}, 2023.

\bibitem[Ren et~al.(2024)Ren, Xie, Mirzaei, Liang, Zeng, Kreis, Liu, Torralba,
  Fidler, Kim, and Ling]{ren2024l4gm}
Jiawei Ren, Kevin Xie, Ashkan Mirzaei, Hanxue Liang, Xiaohui Zeng, Karsten
  Kreis, Ziwei Liu, Antonio Torralba, Sanja Fidler, Seung~Wook Kim, and Huan
  Ling.
\newblock {L4GM}: Large {4D} {Gaussian} reconstruction model.
\newblock In \emph{NeurIPS}, 2024.

\bibitem[Sabathier et~al.(2025)Sabathier, Mitra, and Novotny]{sabathier2025lim}
Remy Sabathier, Niloy~J. Mitra, and David Novotny.
\newblock {LIM}: Large interpolator model for dynamic reconstruction.
\newblock In \emph{CVPR}, pages 6154--6164, 2025.

\bibitem[Sabathier et~al.(2026)Sabathier, Novotny, Mitra, and
  Monnier]{sabathier2026actionmesh}
Remy Sabathier, David Novotny, Niloy~J. Mitra, and Tom Monnier.
\newblock {ActionMesh}: Animated {3D} mesh generation with temporal {3D}
  diffusion.
\newblock In \emph{CVPR}, 2026.

\bibitem[{SAM 3D Team}(2025)]{sam3d2025}
{SAM 3D Team}.
\newblock {SAM 3D}: {3D}fy anything in images.
\newblock \emph{arXiv preprint arXiv:2511.16624}, 2025.

\bibitem[Samuel et~al.(2026)Samuel, Atzmon, Chechik, and
  Kasten]{samuel2026attentionchains}
Dvir Samuel, Yuval Atzmon, Gal Chechik, and Yoni Kasten.
\newblock Fast {4D} mesh generation by spatio-temporal attention chains, 2026.

\bibitem[Sharp et~al.(2022)Sharp, Attaiki, Crane, and
  Ovsjanikov]{sharp2022diffusionnet}
Nicholas Sharp, Souhaib Attaiki, Keenan Crane, and Maks Ovsjanikov.
\newblock {DiffusionNet}: Discretization agnostic learning on surfaces.
\newblock \emph{ACM TOG}, 2022.

\bibitem[Shaw et~al.(2018)Shaw, Uszkoreit, and Vaswani]{shaw2018self}
Peter Shaw, Jakob Uszkoreit, and Ashish Vaswani.
\newblock Self-attention with relative position representations.
\newblock In \emph{NAACL}, 2018.

\bibitem[Shen et~al.(2026)Shen, Kova{\v{c}}i{\v{c}}, Kulits, Wang, Li,
  Tenenbaum, Yuille, Chen, and Wu]{shen20264dcodebench}
Ruihong Shen, {\v{Z}}iga Kova{\v{c}}i{\v{c}}, Peter Kulits, Xingrui Wang,
  Zizhang Li, Joshua~B. Tenenbaum, Alan Yuille, Jieneng Chen, and Jiajun Wu.
\newblock {4DCodeBench}: Benchmarking agents on inverse graphics of dynamic
  scenes.
\newblock \emph{arXiv preprint arXiv:2610.03715}, 2026.

\bibitem[Shi et~al.(2025)Shi, Liu, Wu, Liu, Zhao, Luo, and
  Zhou]{shi2025driveanymesh}
Yahao Shi, Yang Liu, Yanmin Wu, Xing Liu, Chen Zhao, Jie Luo, and Bin Zhou.
\newblock Drive any mesh: {4D} latent diffusion for mesh deformation from
  video.
\newblock \emph{arXiv preprint arXiv:2506.07489}, 2025.

\bibitem[Shoemake and Duff(1992)]{shoemake1992matrix}
Ken Shoemake and Tom Duff.
\newblock Matrix animation and polar decomposition.
\newblock In \emph{Graphics Interface}, 1992.

\bibitem[Singer et~al.(2023)Singer, Sheynin, Polyak, Ashual, Makarov, Kokkinos,
  Goyal, Vedaldi, Parikh, Johnson, and Taigman]{singer2023mav3d}
Uriel Singer, Shelly Sheynin, Adam Polyak, Oron Ashual, Iurii Makarov, Filippos
  Kokkinos, Naman Goyal, Andrea Vedaldi, Devi Parikh, Justin Johnson, and Yaniv
  Taigman.
\newblock Text-to-{4D} dynamic scene generation.
\newblock In \emph{ICML}, 2023.

\bibitem[Song et~al.(2025{\natexlab{a}})Song, Li, Yang, Xu, Wei, Liu, Feng,
  Lin, and Zhang]{song2025puppeteer}
Chaoyue Song, Xiu Li, Fan Yang, Zhongcong Xu, Jiacheng Wei, Fayao Liu, Jiashi
  Feng, Guosheng Lin, and Jianfeng Zhang.
\newblock Puppeteer: Rig and animate your {3D} models.
\newblock In \emph{NeurIPS}, 2025{\natexlab{a}}.

\bibitem[Song et~al.(2025{\natexlab{b}})Song, Zhang, Li, Yang, Chen, Xu, Liew,
  Guo, Liu, Feng, and Lin]{song2025magicarticulate}
Chaoyue Song, Jianfeng Zhang, Xiu Li, Fan Yang, Yiwen Chen, Zhongcong Xu,
  Jun~Hao Liew, Xiaoyang Guo, Fayao Liu, Jiashi Feng, and Guosheng Lin.
\newblock {MagicArticulate}: Make your {3D} models articulation-ready.
\newblock In \emph{CVPR}, 2025{\natexlab{b}}.

\bibitem[Sumner et~al.(2007)Sumner, Schmid, and Pauly]{sumner2007embedded}
Robert~W. Sumner, Johannes Schmid, and Mark Pauly.
\newblock Embedded deformation for shape manipulation.
\newblock \emph{ACM TOG (SIGGRAPH)}, 2007.

\bibitem[Surazhsky et~al.(2005)Surazhsky, Surazhsky, Kirsanov, Gortler, and
  Hoppe]{surazhsky2005fast}
Vitaly Surazhsky, Tatiana Surazhsky, Danil Kirsanov, Steven~J. Gortler, and
  Hugues Hoppe.
\newblock Fast exact and approximate geodesics on meshes.
\newblock \emph{ACM TOG (SIGGRAPH)}, 2005.

\bibitem[Tan et~al.(2018)Tan, Gao, Lai, and Xia]{tan2018variational}
Qingyang Tan, Lin Gao, Yu-Kun Lai, and Shihong Xia.
\newblock Variational autoencoders for deforming {3D} mesh models.
\newblock In \emph{CVPR}, 2018.

\bibitem[Tancik et~al.(2020)Tancik, Srinivasan, Mildenhall, Fridovich-Keil,
  Raghavan, Singhal, Ramamoorthi, Barron, and Ng]{tancik2020fourier}
Matthew Tancik, Pratul~P. Srinivasan, Ben Mildenhall, Sara Fridovich-Keil,
  Nithin Raghavan, Utkarsh Singhal, Ravi Ramamoorthi, Jonathan~T. Barron, and
  Ren Ng.
\newblock Fourier features let networks learn high frequency functions in low
  dimensional domains.
\newblock In \emph{NeurIPS}, 2020.

\bibitem[Tang et~al.(2022)Tang, Markhasin, Wang, Thies, and
  Nie{\ss}ner]{tang2022nsdp}
Jiapeng Tang, Lev Markhasin, Bi Wang, Justus Thies, and Matthias Nie{\ss}ner.
\newblock Neural shape deformation priors.
\newblock In \emph{NeurIPS}, 2022.

\bibitem[Teed and Deng(2020)]{teed2020raft}
Zachary Teed and Jia Deng.
\newblock {RAFT}: Recurrent all-pairs field transforms for optical flow.
\newblock In \emph{ECCV}, 2020.

\bibitem[Todorov et~al.(2012)Todorov, Erez, and Tassa]{todorov2012mujoco}
Emanuel Todorov, Tom Erez, and Yuval Tassa.
\newblock {MuJoCo}: A physics engine for model-based control.
\newblock In \emph{IROS}, 2012.

\bibitem[Uzolas et~al.(2024)Uzolas, Eisemann, and
  Kellnhofer]{uzolas2024motiondreamer}
Lukas Uzolas, Elmar Eisemann, and Petr Kellnhofer.
\newblock {MotionDreamer}: Exploring semantic video diffusion features for
  zero-shot {3D} mesh animation.
\newblock \emph{arXiv preprint arXiv:2405.20155}, 2024.

\bibitem[{Wan Team}(2025)]{wan2025}
{Wan Team}.
\newblock Wan: Open and advanced large-scale video generative models.
\newblock \emph{arXiv preprint arXiv:2503.20314}, 2025.
\newblock Wan2.2 model release: \url{https://github.com/Wan-Video/Wan2.2}.

\bibitem[Wang et~al.(2026{\natexlab{a}})Wang, Yan, Cao, Li, Mac~Aodha, Corso,
  and Vaxman]{wang2026bimotion}
Miaowei Wang, Qingxuan Yan, Zhi Cao, Yayuan Li, Oisin Mac~Aodha, Jason~J.
  Corso, and Amir Vaxman.
\newblock {BiMotion}: {B}-spline motion for text-guided dynamic {3D} character
  generation.
\newblock In \emph{CVPR}, 2026{\natexlab{a}}.

\bibitem[Wang et~al.(2025)Wang, Ye, Gao, Zeng, Austin, Li, and
  Kanazawa]{wang2025shape}
Qianqian Wang, Vickie Ye, Hang Gao, Weijia Zeng, Jake Austin, Zhengqi Li, and
  Angjoo Kanazawa.
\newblock Shape of motion: {4D} reconstruction from a single video.
\newblock In \emph{ICCV}, 2025.

\bibitem[Wang et~al.(2026{\natexlab{b}})Wang, Zhou, Zhu, Chang, Zhou, Li, Chen,
  Pang, Shen, and He]{wang2026pi3}
Yifan Wang, Jianjun Zhou, Haoyi Zhu, Wenzheng Chang, Yang Zhou, Zizun Li, Junyi
  Chen, Jiangmiao Pang, Chunhua Shen, and Tong He.
\newblock $\pi^3$: Permutation-equivariant visual geometry learning.
\newblock In \emph{ICLR}, 2026{\natexlab{b}}.

\bibitem[Wu et~al.(2025{\natexlab{a}})Wu, Gao, Poole, Trevithick, Zheng,
  Barron, and Holynski]{wu2025cat4d}
Rundi Wu, Ruiqi Gao, Ben Poole, Alex Trevithick, Changxi Zheng, Jonathan~T.
  Barron, and Aleksander Holynski.
\newblock {CAT4D}: Create anything in {4D} with multi-view video diffusion
  models.
\newblock In \emph{CVPR}, 2025{\natexlab{a}}.

\bibitem[Wu et~al.(2023)Wu, Li, Jakab, Rupprecht, and Vedaldi]{wu2023magicpony}
Shangzhe Wu, Ruining Li, Tomas Jakab, Christian Rupprecht, and Andrea Vedaldi.
\newblock {MagicPony}: Learning articulated 3d animals in the wild.
\newblock In \emph{CVPR}, 2023.

\bibitem[Wu et~al.(2022)Wu, Chen, Liu, Ren, and Wang]{wu2022casa}
Yuefan Wu, Zeyuan Chen, Shaowei Liu, Zhongzheng Ren, and Shenlong Wang.
\newblock {CASA}: Category-agnostic skeletal animal reconstruction.
\newblock In \emph{NeurIPS}, 2022.

\bibitem[Wu et~al.(2025{\natexlab{b}})Wu, Yu, Wang, and
  Bai]{wu2025animateanymesh}
Zijie Wu, Chaohui Yu, Fan Wang, and Xiang Bai.
\newblock {AnimateAnyMesh}: A feed-forward {4D} foundation model for
  text-driven universal mesh animation.
\newblock In \emph{ICCV}, 2025{\natexlab{b}}.

\bibitem[Wu et~al.(2026{\natexlab{a}})Wu, Xu, Jiang, Liu, Guo, and
  Bai]{wu2026rdmesh}
Zijie Wu, Lixin Xu, Puhua Jiang, Sicong Liu, Chunchao Guo, and Xiang Bai.
\newblock {R-DMesh}: Video-guided {3D} animation via rectified dynamic mesh
  flow.
\newblock \emph{arXiv preprint arXiv:2605.13838}, 2026{\natexlab{a}}.
\newblock Released PLTA implementation:
  \url{https://github.com/Tencent-Hunyuan/R-DMesh}.

\bibitem[Wu et~al.(2026{\natexlab{b}})Wu, Yu, Wang, and
  Bai]{wu2026animateanymeshpp}
Zijie Wu, Chaohui Yu, Fan Wang, and Xiang Bai.
\newblock {AnimateAnyMesh++}: A flexible feed-forward framework for
  high-fidelity text-driven mesh animation.
\newblock \emph{arXiv preprint arXiv:2604.26917}, 2026{\natexlab{b}}.

\bibitem[Xiang et~al.(2025{\natexlab{a}})Xiang, Chen, Xu, Wang, Lv, Deng, Zhu,
  Dong, Zhao, Yuan, and Yang]{trellis2}
Jianfeng Xiang, Xiaoxue Chen, Sicheng Xu, Ruicheng Wang, Zelong Lv, Yu Deng,
  Hongyuan Zhu, Yue Dong, Hao Zhao, Nicholas~Jing Yuan, and Jiaolong Yang.
\newblock Native and compact structured latents for {3D} generation.
\newblock \emph{arXiv preprint arXiv:2512.14692}, 2025{\natexlab{a}}.

\bibitem[Xiang et~al.(2025{\natexlab{b}})Xiang, Lv, Xu, Deng, Wang, Zhang,
  Chen, Tong, and Yang]{xiang2025trellis}
Jianfeng Xiang, Zelong Lv, Sicheng Xu, Yu Deng, Ruicheng Wang, Bowen Zhang,
  Dong Chen, Xin Tong, and Jiaolong Yang.
\newblock Structured {3D} latents for scalable and versatile {3D} generation.
\newblock In \emph{CVPR}, 2025{\natexlab{b}}.

\bibitem[Xie et~al.(2025)Xie, Yao, Voleti, Jiang, and Jampani]{xie2025sv4d}
Yiming Xie, Chun-Han Yao, Vikram Voleti, Huaizu Jiang, and Varun Jampani.
\newblock {SV4D}: Dynamic {3D} content generation with multi-frame and
  multi-view consistency.
\newblock In \emph{ICLR}, 2025.

\bibitem[Xu et~al.(2020)Xu, Zhou, Kalogerakis, Landreth, and
  Singh]{xu2020rignet}
Zhan Xu, Yang Zhou, Evangelos Kalogerakis, Chris Landreth, and Karan Singh.
\newblock {RigNet}: Neural rigging for articulated characters.
\newblock \emph{ACM TOG (SIGGRAPH)}, 2020.

\bibitem[Xu et~al.(2025)Xu, Li, Dong, Zhou, Newcombe, and Lv]{xu20254dgt}
Zhen Xu, Zhengqin Li, Zhao Dong, Xiaowei Zhou, Richard Newcombe, and Zhaoyang
  Lv.
\newblock {4DGT}: Learning a {4D} {G}aussian transformer using real-world
  monocular videos.
\newblock In \emph{NeurIPS}, 2025.

\bibitem[Yang et~al.(2021)Yang, Sun, Jampani, Vlasic, Cole, Chang, Ramanan,
  Freeman, and Liu]{yang2021lasr}
Gengshan Yang, Deqing Sun, Varun Jampani, Daniel Vlasic, Forrester Cole, Huiwen
  Chang, Deva Ramanan, William~T. Freeman, and Ce Liu.
\newblock {LASR}: Learning articulated shape reconstruction from a monocular
  video.
\newblock In \emph{CVPR}, 2021.

\bibitem[Yang et~al.(2022)Yang, Vo, Neverova, Ramanan, Vedaldi, and
  Joo]{yang2022banmo}
Gengshan Yang, Minh Vo, Natalia Neverova, Deva Ramanan, Andrea Vedaldi, and
  Hanbyul Joo.
\newblock {BANMo}: Building animatable {3D} neural models from many casual
  videos.
\newblock In \emph{CVPR}, 2022.

\bibitem[Yang et~al.(2024)Yang, Chen, Pan, Yao, Chen, Ngo, and
  Mei]{yang2024hi3d}
Haibo Yang, Yang Chen, Yingwei Pan, Ting Yao, Zhineng Chen, Chong-Wah Ngo, and
  Tao Mei.
\newblock {Hi3D}: Pursuing high-resolution image-to-{3D} generation with video
  diffusion models.
\newblock In \emph{ACM Multimedia}, 2024.

\bibitem[Yao et~al.(2022)Yao, Hung, Li, Rubinstein, Yang, and
  Jampani]{yao2022lassie}
Chun-Han Yao, Wei-Chih Hung, Yuanzhen Li, Michael Rubinstein, Ming-Hsuan Yang,
  and Varun Jampani.
\newblock {LASSIE}: Learning articulated shapes from sparse image ensemble via
  3d part discovery.
\newblock In \emph{NeurIPS}, 2022.

\bibitem[Yao et~al.(2025{\natexlab{a}})Yao, Xie, Voleti, Jiang, and
  Jampani]{yao2025sv4d2}
Chun-Han Yao, Yiming Xie, Vikram Voleti, Huaizu Jiang, and Varun Jampani.
\newblock {SV4D 2.0}: Enhancing spatio-temporal consistency in multi-view video
  diffusion for high-quality {4D} generation.
\newblock \emph{arXiv preprint arXiv:2503.16396}, 2025{\natexlab{a}}.

\bibitem[Yao et~al.(2025{\natexlab{b}})Yao, Zhai, and Wang]{yao2025uni4d}
David~Yifan Yao, Albert~J. Zhai, and Shenlong Wang.
\newblock {Uni4D}: Unifying visual foundation models for {4D} modeling from a
  single video.
\newblock In \emph{CVPR}, 2025{\natexlab{b}}.

\bibitem[Yenphraphai et~al.(2025)Yenphraphai, Mirzaei, Chen, Zou, Tulyakov,
  Yeh, Wonka, and Wang]{yenphraphai2025shapegen4d}
Jiraphon Yenphraphai, Ashkan Mirzaei, Jianqi Chen, Jiaxu Zou, Sergey Tulyakov,
  Raymond~A. Yeh, Peter Wonka, and Chaoyang Wang.
\newblock {ShapeGen4D}: Towards high quality {4D} shape generation from videos.
\newblock \emph{arXiv preprint arXiv:2510.06208}, 2025.

\bibitem[Yenphraphai et~al.(2026)Yenphraphai, Chen, Wang, Qian, Tulyakov,
  Abdal, Yeh, Wonka, and Wang]{yenphraphai2026helix4d}
Jiraphon Yenphraphai, Jianqi Chen, Jian Wang, Gordon Qian, Sergey Tulyakov,
  Rameen Abdal, Raymond~A Yeh, Peter Wonka, and Chaoyang Wang.
\newblock {Helix4D}: Complex {4D} mesh generation.
\newblock \emph{arXiv preprint arXiv:2605.26109}, 2026.

\bibitem[Yifan et~al.(2020)Yifan, Aigerman, Kim, Chaudhuri, and
  Sorkine-Hornung]{yifan2020neuralcages}
Wang Yifan, Noam Aigerman, Vladimir~G. Kim, Siddhartha Chaudhuri, and Olga
  Sorkine-Hornung.
\newblock Neural cages for detail-preserving {3D} deformations.
\newblock In \emph{CVPR}, pages 75--83, 2020.

\bibitem[Ying et~al.(2021)Ying, Cai, Luo, Zheng, Ke, He, Shen, and
  Liu]{ying2021graphormer}
Chengxuan Ying, Tianle Cai, Shengjie Luo, Shuxin Zheng, Guolin Ke, Di He,
  Yanming Shen, and Tie-Yan Liu.
\newblock Do transformers really perform badly for graph representation?
\newblock In \emph{NeurIPS}, 2021.

\bibitem[Yue et~al.(2026)Yue, Hu, Chen, Zhang, Pan, Liu, Wang, Lan, Zhu, Zheng,
  and Wang]{pae2026}
Zhengrong Yue, Taihang Hu, Mengting Chen, Haiyu Zhang, Zihao Pan, Tao Liu,
  Zikang Wang, Jinsong Lan, Xiaoyong Zhu, Bo Zheng, and Yali Wang.
\newblock What matters for diffusion-friendly latent manifold? {P}rior-aligned
  autoencoders for latent diffusion.
\newblock \emph{arXiv preprint arXiv:2605.07915}, 2026.

\bibitem[Zeng et~al.(2024)Zeng, Jiang, Zhu, Lu, Lin, Zhu, Hu, Cao, and
  Yao]{zeng2024stag4d}
Yifei Zeng, Yanqin Jiang, Siyu Zhu, Yuanxun Lu, Youtian Lin, Hao Zhu, Weiming
  Hu, Xun Cao, and Yao Yao.
\newblock {STAG4D}: Spatial-temporal anchored generative {4D} {Gaussians}.
\newblock In \emph{ECCV}, 2024.

\bibitem[Zhang et~al.(2023{\natexlab{a}})Zhang, Tang, Nie{\ss}ner, and
  Wonka]{zhang20233dshape2vecset}
Biao Zhang, Jiapeng Tang, Matthias Nie{\ss}ner, and Peter Wonka.
\newblock {3DShape2VecSet}: A {3D} shape representation for neural fields and
  generative diffusion models.
\newblock \emph{ACM TOG (SIGGRAPH)}, 2023{\natexlab{a}}.

\bibitem[Zhang et~al.(2025{\natexlab{a}})Zhang, Xu, Wang, Yang, Zhao, Chen, and
  Guo]{zhang2025gvfdiffusion}
Bowen Zhang, Sicheng Xu, Chuxin Wang, Jiaolong Yang, Feng Zhao, Dong Chen, and
  Baining Guo.
\newblock Gaussian variation field diffusion for high-fidelity video-to-{4D}
  synthesis.
\newblock In \emph{ICCV}, pages 12502--12513, 2025{\natexlab{a}}.

\bibitem[Zhang et~al.(2025{\natexlab{b}})Zhang, Pu, Guo, Cao, and
  Hu]{zhang2025unirig}
Jia-Peng Zhang, Cheng-Feng Pu, Meng-Hao Guo, Yan-Pei Cao, and Shi-Min Hu.
\newblock One model to rig them all: Diverse skeleton rigging with {UniRig}.
\newblock \emph{ACM TOG (SIGGRAPH)}, 2025{\natexlab{b}}.

\bibitem[Zhang et~al.(2023{\natexlab{b}})Zhang, Rao, and
  Agrawala]{zhang2023controlnet}
Lvmin Zhang, Anyi Rao, and Maneesh Agrawala.
\newblock Adding conditional control to text-to-image diffusion models.
\newblock In \emph{ICCV}, 2023{\natexlab{b}}.

\bibitem[Zhang et~al.(2025{\natexlab{c}})Zhang, Zhang, Ma, and
  Cao]{zhang2025texverse}
Yibo Zhang, Li Zhang, Rui Ma, and Nan Cao.
\newblock {TexVerse}: A universe of {3D} objects with high-resolution textures.
\newblock \emph{arXiv preprint arXiv:2508.10868}, 2025{\natexlab{c}}.

\bibitem[Zhang et~al.(2026)Zhang, Shao, Ouyang, Lan, Liang, Wu, Xu, and
  Pan]{zhang2026clothtransformer}
Yu Zhang, Yidi Shao, Wenqi Ouyang, Yushi Lan, Zhexin Liang, Chengrui Wu, Xudong
  Xu, and Xingang Pan.
\newblock {ClothTransformer}: Unified latent-space transformers for scalable
  cloth simulation.
\newblock \emph{arXiv preprint arXiv:2605.27852}, 2026.

\bibitem[Zhao et~al.(2025)]{hunyuan3d2}
Zibo Zhao et~al.
\newblock {Hunyuan3D 2.0}: Scaling diffusion models for high resolution
  textured {3D} assets generation.
\newblock \emph{arXiv preprint arXiv:2501.12202}, 2025.

\bibitem[Zheng et~al.(2024)Zheng, Gao, Fan, Liu, Laaksonen, Ouyang, and
  Sebe]{zheng2024birefnet}
Peng Zheng, Dehong Gao, Deng-Ping Fan, Li Liu, Jorma Laaksonen, Wanli Ouyang,
  and Nicu Sebe.
\newblock Bilateral reference for high-resolution dichotomous image
  segmentation.
\newblock \emph{CAAI Artificial Intelligence Research}, 3:\penalty0 9150038,
  2024.

\bibitem[Zhou et~al.(2026)Zhou, Li, Lyu, Song, Huang, Zheng, Rupprecht,
  Vedaldi, and Wu]{zhou2026articraft}
Matt Zhou, Ruining Li, Xiaoyang Lyu, Zhaomou Song, Zhening Huang, Chuanxia
  Zheng, Christian Rupprecht, Andrea Vedaldi, and Shangzhe Wu.
\newblock Articraft: An agentic system for scalable articulated {3D} asset
  generation.
\newblock \emph{arXiv preprint arXiv:2605.15187}, 2026.

\bibitem[Zhuang et~al.(2022)Zhuang, Liu, and Zhuang]{zhuang2022ngd}
Jiafu Zhuang, Xiaofeng Liu, and Wei Zhuang.
\newblock {NGD-Transformer}: Navigation geodesic distance positional encoding
  with self-attention pooling for graph transformer on {3D} triangle mesh.
\newblock \emph{Symmetry}, 14\penalty0 (10):\penalty0 2050, 2022.

\bibitem[Zuffi et~al.(2017)Zuffi, Kanazawa, Jacobs, and Black]{zuffi2017smal}
Silvia Zuffi, Angjoo Kanazawa, David~W. Jacobs, and Michael~J. Black.
\newblock {3D} menagerie: Modeling the {3D} shape and pose of animals.
\newblock In \emph{CVPR}, 2017.

\end{thebibliography}
}

\clearpage
\appendix
\raggedbottom
\renewcommand{\topfraction}{.95}\renewcommand{\dbltopfraction}{.95}\renewcommand{\bottomfraction}{.6}\renewcommand{\textfraction}{.05}
\renewcommand{\floatpagefraction}{.8}\renewcommand{\dblfloatpagefraction}{.8}
\setcounter{topnumber}{4}\setcounter{dbltopnumber}{4}\setcounter{bottomnumber}{2}\setcounter{totalnumber}{6}

\makeatletter
\let\supp@addtocontents\addtocontents
\renewcommand{\addtocontents}[2]{%
  \def\supp@ext{#1}\def\supp@toc{toc}%
  \ifx\supp@ext\supp@toc
    \supp@addtocontents{stoc}{#2}%
  \else
    \supp@addtocontents{#1}{#2}%
  \fi
}
\setcounter{tocdepth}{2}
\twocolumn[{%
\begin{center}{\Large\bfseries Appendix\par}\end{center}
\paragraph{Summary of results.}
\begingroup\small
\begin{itemize}\setlength{\itemsep}{0pt}\setlength{\parskip}{0pt}
\item \textbf{Accuracy.} On the 500 video-to-4D clips, \paper\ has 40\% lower EPE than R-DMesh$^\dagger$, which is fine-tuned on our training data (5.00 vs.\ 8.39; 95\% paired bootstrap interval 36--45\%); it is more accurate on 90\% of the clips and has the lowest EPE on every data source (\cref{sec:supp_gen_detail}).
\item \textbf{Source of the gain.} The gain does not come from training data, camera access or model size: without camera input and tracker adapter our EPE is 5.77, and a 12-layer generator reaches 5.13 (\cref{sec:supp_baselines,sec:supp_depth}). With a camera shifted by 20\% of the object size, our EPE is 5.82 (\cref{sec:supp_camera_noise}).
\item \textbf{Official benchmarks.} On the official Mesh4D and ActionMesh benchmarks, \paper\ has 27\% lower EPE than Mesh4D (3.09 vs.\ 4.24) and 56\% lower EPE than ActionMesh (2.05 vs.\ 4.65), also on objects outside our training data (\cref{sec:supp_mesh4dbench}).
\item \textbf{Optimization and agents.} On the 92 clips of \cref{tab:agentic}, our EPE is 3.60 against 8.69 for the best agent (Fable-5.2), at 3.9\,s instead of 5--9 minutes per clip (\cref{sec:supp_agentic,sec:supp_runtime}).
\item \textbf{Real videos.} On PhysTwin and DyCheck, \paper\ has the lowest 3D error of all methods, agents included (32.0 vs.\ 34.3--44.1\,mm and 53.5 vs.\ 59.4--128.8\,mm; \cref{tab:real}). On ARCTIC, which no model is trained on, its EPE is 33\% lower than that of R-DMesh$^\dagger$ (8.53 vs.\ 12.64), and a GPT judge prefers \paper\ over every feed-forward baseline on all four real-video sets (66--100\%; \cref{sec:supp_gpt_pairwise}).
\item \textbf{Geodesic bias.} Replacing the geodesic bias with a Euclidean one raises generation EPE by 12\% (5.00 to 5.61). Against a Euclidean bias with connectivity, the geodesic bias lowers generation EPE-Max by 5\%, Normal error by 3\% and EPE by 3\%, each significant on the 500 clips ($p\le2\times10^{-4}$; \cref{sec:supp_geo_where}). For nearby points far apart along the surface, it lowers reconstruction cross-talk error by 56\%, and on meshes whose touching parts are fused, its reconstruction EPE is 32\% lower (\cref{sec:supp_anchors}).
\item \textbf{Imperfect input meshes.} Fusing touching parts of the first-frame mesh raises our EPE by 4\% (5.00 to 5.21); with meshes from an image-to-3D model it is 6.75, still below R-DMesh$^\dagger$ given the exact mesh (8.39; \cref{sec:supp_mesh_perturb}).
\item \textbf{Mesh density.} Subdividing the input mesh raises our EPE by 5.5\%, against 38.7\% for released R-DMesh; with a hop-count bias, three rounds of subdivision raise EPE by 167\%, against 9\% for ours (\cref{sec:supp_hop}).
\item \textbf{Scale and long sequences.} A 64-frame clip with 1M vertices takes 66\,s in total, while R-DMesh runs out of memory from 64K vertices (\cref{sec:supp_runtime}). On 15 sequences of 301--512 frames, our EPE is 8.67 vs.\ 12.47 for Mesh4D, with 90\% lower acceleration error (\cref{sec:supp_longseq}).
\end{itemize}
\endgroup
\section*{Contents}
\begingroup
\small
\renewcommand*\l@subsection{\@dottedtocline{2}{1.0em}{2.7em}}%
\@starttoc{stoc}
\endgroup
}]
\makeatother
\clearpage
\FloatBarrier
\section{Implementation details}
\label{sec:supp_impl}

\subsection{Motion VAE}
\label{sec:supp_vae_architecture}
\begin{figure*}[t]
\centering
\resizebox{\linewidth}{!}{\input{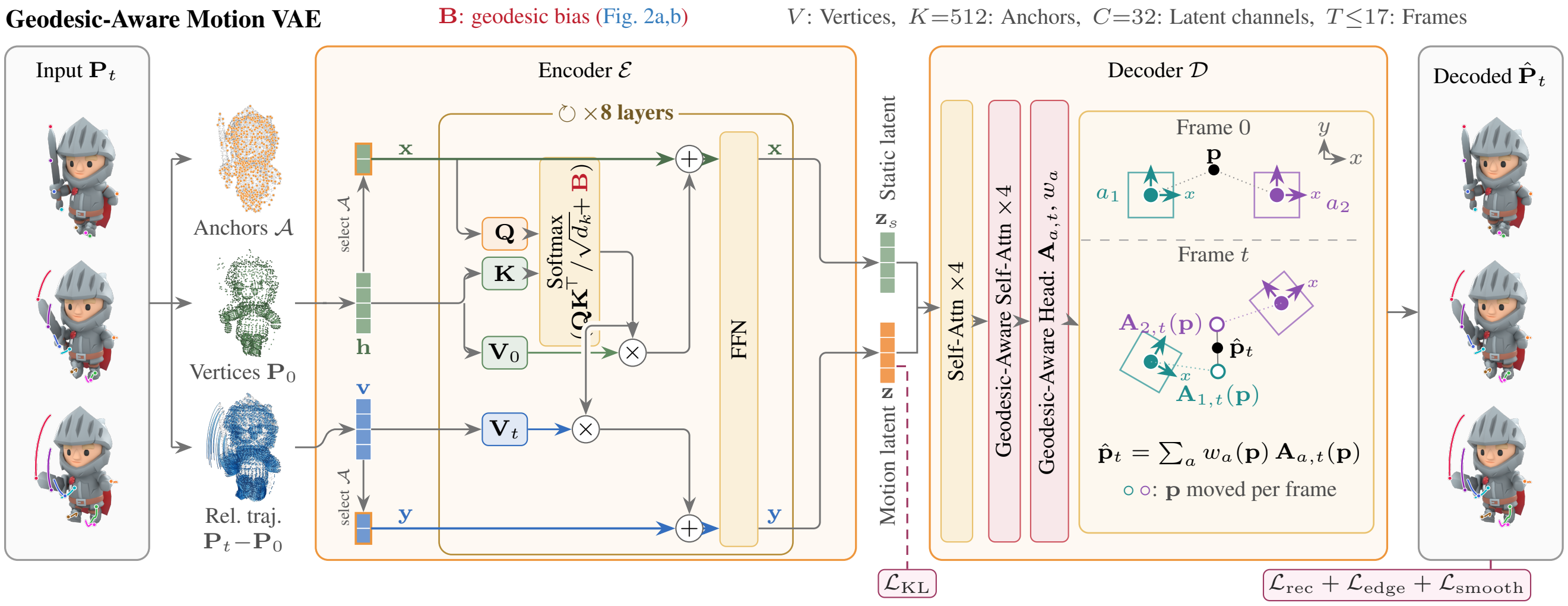}}
\caption{\textbf{Full architecture of the Geodesic-Aware Motion VAE.}
Our VAE encodes a mesh animation into a latent on $K$ surface anchors and decodes anchor-wise affine motions.
Encoder: $K$ anchor tokens attend to all vertices. Static tokens $\mathbf{h}$ (from $\mathbf{P}_0$) and the geodesic bias $\textcolor[RGB]{190,30,45}{\mathbf{B}}$ from the reference mesh (\cref{eq:geobias}; \cref{fig:tokenizer}a,b) decide where an anchor looks; motion tokens $\mathbf{v}$ (from $\mathbf{P}_t{-}\mathbf{P}_0$) decide what it reads. The anchor motion tokens form the latent $\mathbf{z}$.
Decoder: each anchor predicts a per-frame affine motion $\mathbf{A}_{a,t}$, and each vertex blends its anchors' motions with weights $w_a$.
Pink: training losses.}
\label{fig:supp_tokenizer_full}
\end{figure*}

\Cref{fig:supp_tokenizer_full} shows the full architecture, and \cref{tab:supp_hp_vae} lists its hyperparameters.
\paragraph{Encoder.}
The attention layers of the encoder and decoder follow DyMeshVAE~\cite{wu2025animateanymesh}.
The encoder embeds each reference vertex position with Fourier features followed by one layer of one-ring neighbor attention, forming a static stream $\mathbf{h}$; Fourier features of its $T\times3$ displacements form a motion stream $\mathbf{v}$.
The two anchor streams start from the features at the anchor vertices.
In each of eight cross-attention layers, queries come from the anchor static stream and keys from the vertex static stream; adding the geodesic bias to their logits gives shared attention weights for the static and motion values.
The pooled features are added to the matching anchor stream (pre-norm residual, then a per-stream feed-forward layer), while the vertex tokens stay fixed as keys and values.
Linear heads map the final static stream to $\mathbf{z}_s$ and the final motion stream to the mean and variance of the posterior of $\mathbf{z}$.

\paragraph{Decoder.}
The decoder uses eight self-attention layers over anchor tokens; the last four apply the geodesic bias of \cref{eq:geobias}.
Its per-anchor output head accumulates the translation $\mathbf{t}_{a,t}$ and linear deformation $\mathbf{M}_{a,t}$ from gated frame-to-frame increments, starting from zero.
To keep anchor motion rigid, we replace the predicted $\mathbf{I}+\mathbf{M}'$ by its nearest rotation, $\mathbf{I}+\mathbf{M}_{a,t}=\mathrm{polar}(\mathbf{I}+\mathbf{M}')$~\cite{shoemake1992matrix}.

\begin{table}[t]
\centering
\small
\setlength{\tabcolsep}{4pt}
\begin{tabular}{@{}ll@{}}
\toprule
Setting & Value \\
\midrule
\multicolumn{2}{@{}l}{\textit{Architecture}} \\
Attention width / heads & 256 / 8 \\
Encoder & 8 cross-attention layers, all biased \\
Decoder & 8 self-attention layers, last 4 biased \\
Vertex embedding & Fourier + 1 one-ring attention layer \\
Bias width $\sigma_\ell$ & $0.02+\mathrm{softplus}(\rho_\ell)$ \\
Bias offset $\beta_\ell$ (init.) & 20 \\
\midrule
\multicolumn{2}{@{}l}{\textit{Losses}} \\
$\lambda_{\mathrm{KL}}$ / $\lambda_{\mathrm{edge}}$ / $\lambda_{\mathrm{smooth}}$ & $5\times10^{-5}$ / 0.2 / 0.15 \\
Noise levels $(\alpha_1,\alpha_2)$ & (0.1, 0.3) \\
$\mathcal{L}_{\mathrm{rec}}$ points & 8192 (75\% by area, 25\% vertices) \\
$\mathcal{L}_{\mathrm{edge}}$ edges & 4096 per clip \\
\midrule
\multicolumn{2}{@{}l}{\textit{Training}} \\
Sub-clip length / stride & 16, 32, 48, 64 frames / 1--4 \\
Block & 1 reference + 16 targets \\
Optimizer & AdamW, weight decay 0.01 \\
Learning rate & $5\times10^{-5}$, then $2\times10^{-5}$ \\
Steps & 140K \\
Vertices per step & up to 1.5M \\
EMA decay & 0.99 \\
GPUs & 4 \\
\bottomrule
\end{tabular}
\caption{\textbf{Motion VAE hyperparameters.}}
\label{tab:supp_hp_vae}
\end{table}

\paragraph{Learned bias parameters.}
The learned widths $\sigma_\ell$ form a local-to-global hierarchy.
In the encoder, $\sigma_\ell$ stays near its lower bound of 0.02 (in units of the longest side of the reference bounding box) and the offsets $\beta_\ell$ remain large (10--14), so each anchor pools nearby surface and separate parts stay apart.
In the four biased decoder layers, $\sigma_\ell$ is 0.11--0.36 and $\beta_\ell$ drops to 3--6, so anchors exchange information over long surface distances and across parts.

\begin{figure}[!tbp]
\centering\footnotesize
\setlength{\tabcolsep}{0pt}
\newlength{\gew}\setlength{\gew}{.333\linewidth}
\newcommand{\geimg}[1]{\makebox[\gew]{#1}}
\begin{tabular}{ccc}
\geimg{\includegraphics[width=.95\gew,keepaspectratio]{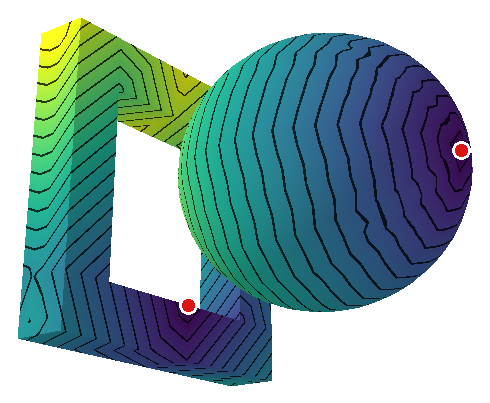}} & \geimg{\includegraphics[width=.95\gew,keepaspectratio]{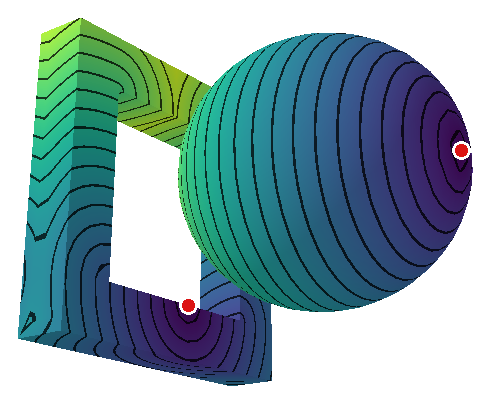}} & \geimg{\includegraphics[width=.95\gew,keepaspectratio]{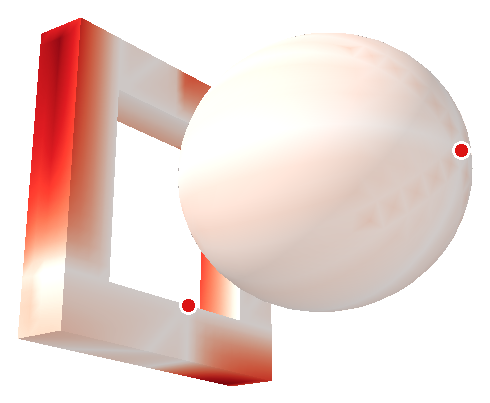}}\\[2pt]
(a) & (b) & (c)\\[2pt]
\multicolumn{3}{c}{\includegraphics[width=.36\linewidth]{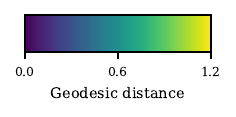}\hspace{12pt}\includegraphics[width=.36\linewidth]{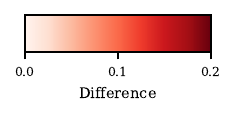}}
\end{tabular}
\caption{\textbf{Graph vs.\ exact geodesics} on the third clip of \cref{fig:recon_qual} at frame 0. (a) Our graph geodesic and (b) the exact polyhedral geodesic~\cite{mitchell1987discrete,surazhsky2005fast} from a source anchor (red dot) to every vertex of its connected part, with isolines every 0.05; parts without a source are grey. (c) Their difference is visible only on the coarse, elongated triangles of the board.}
\label{fig:supp_geo_exact}
\end{figure}

\paragraph{Graph versus exact geodesics.}
For $d_g$ we use graph geodesics, \ie shortest paths along mesh edges of the cleaned meshes (\cref{sec:supp_data_cleanup}), instead of exact polyhedral geodesics~\cite{mitchell1987discrete,surazhsky2005fast}.
They are slightly longer than exact ones (\cref{fig:supp_geo_exact}; median ratio 1.06), a near-uniform scaling that the learned widths absorb: exact geodesics at test time give an EPE of 0.412 vs.\ 0.405.
Exact geodesics also make encoding and decoding about $20\times$ slower and fail on part of the mesh in 31\% of the windows, since many assets are non-manifold, whereas Dijkstra runs on any edge graph.

\paragraph{Losses.}
\label{sec:supp_vae_training}
The edge loss in \cref{eq:tok_loss} is
\begin{equation}
\mathcal{L}_{\mathrm{edge}}=\mathbb{E}_{e,t}\bigl|\log(\hat\ell_{e,t}+\epsilon)-\log(\ell_{e,t}+\epsilon)\bigr|,
\label{eq:supp_edge_loss}
\end{equation}
where $\ell_{e,t}$ and $\hat\ell_{e,t}$ are the ground-truth and decoded lengths of sampled mesh edge $e$ at frame $t$, and $\epsilon$ is one tenth of the clip's median ground-truth edge length.
The latent smoothness penalty~\cite{pae2026} at noise level $k$ is
\begin{equation}
\mathcal{L}_{\mathrm{smooth}}^{(k)}=\|\mathcal{D}(\mathbf{z}+\alpha_k\mathbf{n})-\mathrm{sg}[\mathcal{D}(\mathbf{z}+\alpha_{k-1}\mathbf{n})]\|,
\label{eq:supp_smooth_loss}
\end{equation}
with Gaussian noise $\mathbf{n}$ scaled by the RMS of the latent means (one direction per clip), levels $0{=}\alpha_0{<}\alpha_1{<}\alpha_2$ and stop-gradient $\mathrm{sg}$; $\mathcal{L}_{\mathrm{smooth}}$ sums the penalties for $k=1,2$.
$\mathcal{L}_{\mathrm{rec}}$ is evaluated on points tracked on the surface (sampled by area and at vertices, decoded by barycentric interpolation).

\paragraph{Training.}
At every step we draw sub-clips of varying length and temporal stride and split them into 16-frame target blocks, each conditioned on the preceding reference mesh.
A 64-frame clip is processed as four chained 16-frame blocks, each using the last frame of the previous block as its reference.
We keep an EMA of the weights.

\subsection{Video-to-4D generator}
\label{sec:supp_generator}
\begin{table}[t]
\centering
\small
\setlength{\tabcolsep}{4pt}
\begin{tabular}{@{}ll@{}}
\toprule
Setting & Value \\
\midrule
\multicolumn{2}{@{}l}{\textit{Architecture}} \\
DiT width / layers / parameters & 512 / 24 / 142M \\
Anchor tokens per window $K$ & 512 \\
Video features & Wan2.2 (frozen), layer 10 \\
Video tokens per window & 256 \\
Correlation window / pyramid & $7\times7$ / 4 levels \\
\midrule
\multicolumn{2}{@{}l}{\textit{Training}} \\
Training windows & 1.17M, 16 frames, stride 8 \\
Flow time $t$ & logit-normal, 15\% at $t=0$ \\
Steps / batch size & 106K / 512 \\
Learning rate & $10^{-4}$ \\
EMA decay & 0.9995 \\
Video condition dropout & 10\% \\
Tracker stage: steps / batch size & last 4K / 128 \\
Tracker stage: EMA decay & 0.999 \\
Second-step state $t_1$ & 0.269 \\
\midrule
\multicolumn{2}{@{}l}{\textit{Inference}} \\
Sampler & 4 Euler steps, no guidance \\
\bottomrule
\end{tabular}
\caption{\textbf{Video-to-4D generator hyperparameters.}}
\label{tab:supp_hp_gen}
\end{table}

\paragraph{Architecture.}
The DiT processes $K=512$ anchor tokens per window (\cref{tab:supp_hp_gen}).
Each token concatenates its noisy motion latent, static code and Fourier features of the anchor position.
Video conditioning uses tokens from an intermediate layer of the frozen Wan2.2 model~\cite{wan2025}.
Projected video features, image coordinates and depth enter the anchor tokens through a zero-initialized layer~\cite{zhang2023controlnet}, as does tracker feedback.
Latents are normalized per channel.

\paragraph{Tracker adapter.}
The correlation of each query is computed in a local window around its predicted pixel over a feature pyramid; with the offset to the window center, a depth-order cue and visibility, it forms one token per frame.
The adapter embeds each query's 16 frame tokens into one track token, and the anchors cross-attend to the queries with a learned Gaussian bias on their reference-space distance.

\paragraph{Training and inference.}
Flow time is drawn from a logit-normal distribution~\cite{esser2024sd3}, plus a fraction of samples at $t=0$.
We train on 16-frame windows and drop the video condition for 10\% of the samples.
The tracker adapter uses a two-step objective: for half of the windows, the first sampling step is run without gradient and the loss is applied at the resulting state; the rest use the plain flow-matching objective.
All results use four Euler steps without guidance and one sample per clip.

\FloatBarrier
\section{Data}
\label{sec:supp_data}

\subsection{Sources}
\label{sec:supp_data_sources}
All sources go through one Blender-based exporter.
TexVerse-Animation~\cite{zhang2025texverse}, Objaverse~\cite{deitke2023objaverse} and Objaverse-XL~\cite{deitke2023objaversexl} assets are imported directly; we skip assets with more than $10^6$ faces or with auxiliary, largely transparent or unrenderable geometry, so that the video shows the exported surface.
Articraft10K~\cite{zhou2026articraft} provides articulated URDFs without motion; we animate them by forward kinematics, moving revolute and prismatic joints between their limits with a raised-cosine profile, either all joints together or one random joint, 64 frames at 24\,fps.
DeformingThings4D~\cite{li20214dcomplete} sequences are converted to morph-target GLBs.
ClothTransformer~\cite{zhang2026clothtransformer} cloth sequences are used for VAE training only, without physically failed or low-resolution simulations.

\begin{figure*}[!t]
\centering
\includegraphics[width=.245\linewidth]{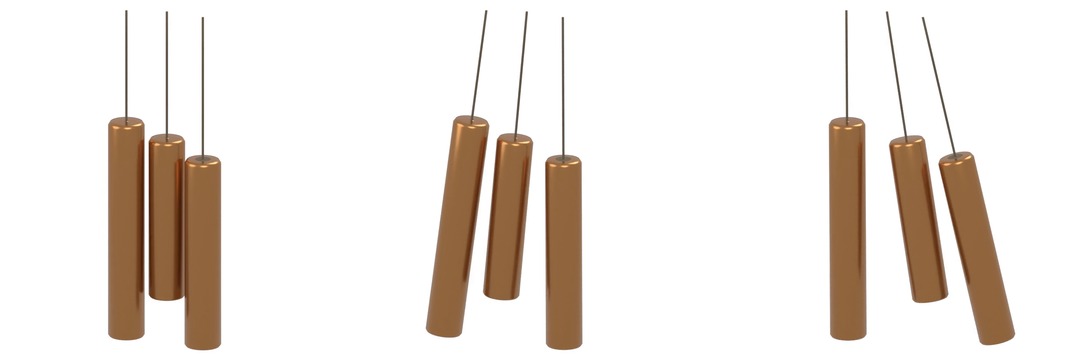}\hfill
\includegraphics[width=.245\linewidth]{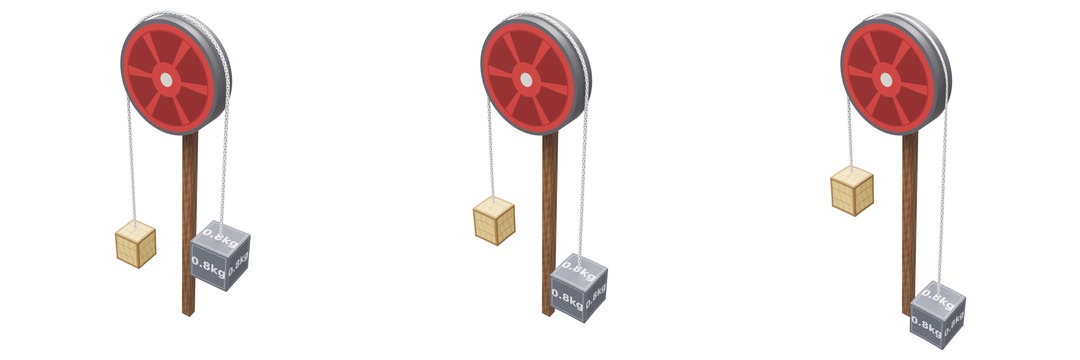}\hfill
\includegraphics[width=.245\linewidth]{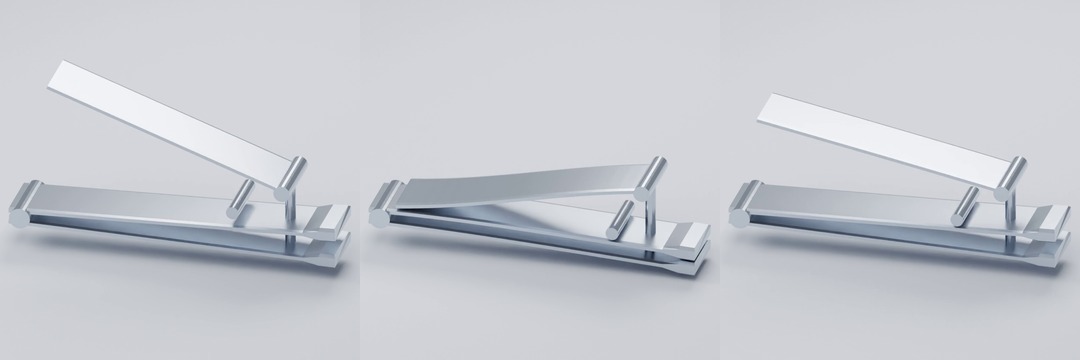}\hfill
\includegraphics[width=.245\linewidth]{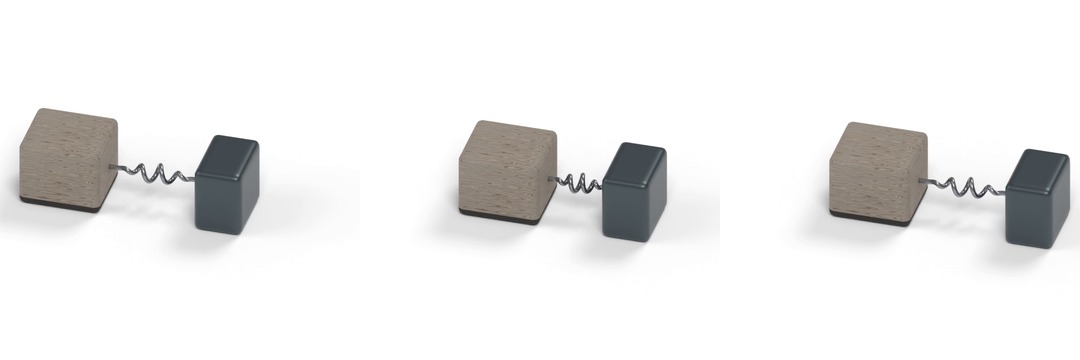}
\caption{\textbf{More examples from \synname} (see also \cref{fig:syn_examples}). Each panel shows three frames of one 128-frame sequence, from left to right.}
\label{fig:supp_syn_examples}
\end{figure*}

\paragraph{Simulated multi-object data (\synname).}
\label{sec:supp_simulated}
\synname provides mesh sequences of multiple objects moving and interacting, with rigid bodies, cloth, ropes and elastic objects, plus single-object deformable sequences.
For each scene we write a short text description, from which an LLM (GPT-6 Astra~\cite{openai2026astrapricing}) generates the configuration (object sizes and arrangement, initial poses and velocities, materials, supports or driven tools), \eg books falling from a tipping shelf or two soft balls colliding.
Scenes are simulated with Newton~\cite{newton2025}, built on Warp~\cite{macklin2022warp}, or MuJoCo~\cite{todorov2012mujoco}, and exported at 30\,fps with fixed topology (\cref{fig:supp_syn_examples}).
Training uses 730 sequences (493 multi-object, 237 single-object), for the VAE only.
\makeatletter\setlength{\@dblfptop}{0pt}\makeatother

\subsection{Processing}
\paragraph{Clips.}
\label{sec:supp_data_windows}
Each take is cut from its first frame into non-overlapping 64-frame windows at the native frame rate (a remainder of at least 32 frames gives one 32-frame window); we keep at most 4 windows per take and 8 per asset.
Each window is centered and scaled so that the longest side of the reference-frame bounding box is one, with the same transform for all frames.

\paragraph{Geometry cleanup.}
\label{sec:supp_data_cleanup}
Exported meshes are split along UV and normal seams, which disconnects the edge graph of the geodesic distance.
We merge vertices whose positions are exactly equal at every frame of the window, so no geometry moves and contacts in some frames are not merged.
We then remove unreferenced vertices, components with zero area in every frame, faces with a repeated vertex and exact duplicate faces.
\Cref{sec:supp_raw_mesh} shows that a first-frame-only version of this step works as well at test time.

\paragraph{Rendering.}
\label{sec:supp_data_render}
Generator clips are rendered with Cycles at $1024^2$ from a front camera (yaw within $\pm35^\circ$ of the source's front direction) and a side camera about $90^\circ$ away, with elevation in $[0^\circ,25^\circ]$.
The distance is set so that the object over all frames fills 85--95\% of the image.
The generator receives the front view; the side view scores IoU$_\text{nov}$.

\paragraph{Filtering.}
\label{sec:supp_data_filter}
We drop windows that barely move (motion below 5\% of the object extent), objects that cover little of the image, and broken animations.
We remove exact and near duplicates (same motion with matching geometry and appearance) and cap different models with the same motion at five clips.
A vision-language model (GPT-6 Astra) flags training clips with severe visual damage, and a render--geometry check removes clips whose video shows geometry that is not exported, or the reverse (1.1\% of training clips).

\subsection{Splits}
\label{sec:supp_data_split}
\label{sec:supp_training_data}
The VAE samples windows from 204,228 training clips; the generator uses 1,166,478 16-frame windows from the rendered sources (\cref{fig:supp_training_data}).
Each source is split by a hash of the asset id.
Training excludes every evaluation asset and its copies across sources, Articraft10K assets of the same family, DeformingThings4D sequences of the same character, and \synname scenes of the same family or sharing an object.
\begin{figure}[!ht]
\centering
\begin{tikzpicture}[x=1pt,y=1pt,font=\normalfont\rmfamily\fontsize{8.5}{10}\selectfont]
\path[use as bounding box] (0,-2) rectangle (234,211);
\definecolor{dataSource0}{HTML}{6B9DCA}
\definecolor{dataSource1}{HTML}{E8AE73}
\definecolor{dataSource2}{HTML}{81B89B}
\definecolor{dataSource3}{HTML}{B39BC8}
\definecolor{dataOther}{HTML}{C4C7CB}
\node[inner sep=0pt,font=\fontsize{9}{11}\selectfont] at (57.000,204.000) {\textbf{(a) Motion VAE}};
\filldraw[fill=dataSource0,draw=white,line width=.55pt] (57,153) -- ++(90.000000:38) arc[start angle=90.000000,end angle=-48.001058,radius=38] -- cycle;
\node[inner sep=0pt,] at (80.806,162.138) {38.3\%};
\filldraw[fill=dataSource1,draw=white,line width=.55pt] (57,153) -- ++(-48.001058:38) arc[start angle=-48.001058,end angle=-191.214525,radius=38] -- cycle;
\node[inner sep=0pt,] at (44.401,130.830) {39.8\%};
\filldraw[fill=dataSource2,draw=white,line width=.55pt] (57,153) -- ++(-191.214525:38) arc[start angle=-191.214525,end angle=-232.143487,radius=38] -- cycle;
\node[inner sep=0pt,] at (35.299,166.392) {11.4\%};
\filldraw[fill=dataSource3,draw=white,line width=.55pt] (57,153) -- ++(-232.143487:38) arc[start angle=-232.143487,end angle=-263.976732,radius=38] -- cycle;
\node[inner sep=0pt,] at (47.472,176.653) {8.8\%};
\filldraw[fill=dataOther,draw=white,line width=.55pt] (57,153) -- ++(-263.976732:38) arc[start angle=-263.976732,end angle=-270.000000,radius=38] -- cycle;
\node[inner sep=0pt,font=\fontsize{8}{10}\selectfont] at (57.000,104.000) {204,228 clips};
\node[inner sep=0pt,font=\fontsize{9}{11}\selectfont] at (177.000,204.000) {\textbf{(b) Generator}};
\filldraw[fill=dataSource0,draw=white,line width=.55pt] (177,153) -- ++(90.000000:38) arc[start angle=90.000000,end angle=-51.256295,radius=38] -- cycle;
\node[inner sep=0pt,] at (201.056,161.458) {39.2\%};
\filldraw[fill=dataSource1,draw=white,line width=.55pt] (177,153) -- ++(-51.256295:38) arc[start angle=-51.256295,end angle=-188.656983,radius=38] -- cycle;
\node[inner sep=0pt,] at (164.267,130.907) {38.2\%};
\filldraw[fill=dataSource2,draw=white,line width=.55pt] (177,153) -- ++(-188.656983:38) arc[start angle=-188.656983,end angle=-229.819971,radius=38] -- cycle;
\node[inner sep=0pt,] at (154.749,165.455) {11.4\%};
\filldraw[fill=dataSource3,draw=white,line width=.55pt] (177,153) -- ++(-229.819971:38) arc[start angle=-229.819971,end angle=-268.833411,radius=38] -- cycle;
\node[inner sep=0pt,] at (167.998,176.858) {10.8\%};
\filldraw[fill=dataOther,draw=white,line width=.55pt] (177,153) -- ++(-268.833411:38) arc[start angle=-268.833411,end angle=-270.000000,radius=38] -- cycle;
\node[inner sep=0pt,font=\fontsize{8}{10}\selectfont] at (177.000,104.000) {1,166,478 windows};
\node[inner sep=0pt,anchor=west] at (13.000,87.000) {\textbf{Training source}};
\node[inner sep=0pt,anchor=east] at (180.000,87.000) {\textbf{VAE}};
\node[inner sep=0pt,anchor=east] at (229.000,87.000) {\textbf{Gen.}};
\draw[black!30,line width=.3pt] (5,80) -- (231,80);
\fill[dataSource0] (5,69.4) rectangle (10.2,74.6);
\node[inner sep=0pt,anchor=west] at (14.000,72.000) {TexVerse-Animation};
\node[inner sep=0pt,anchor=east] at (180.000,72.000) {38.3\%};
\node[inner sep=0pt,anchor=east] at (229.000,72.000) {39.2\%};
\fill[dataSource1] (5,59.4) rectangle (10.2,64.6);
\node[inner sep=0pt,anchor=west] at (14.000,62.000) {Objaverse-XL};
\node[inner sep=0pt,anchor=east] at (180.000,62.000) {39.8\%};
\node[inner sep=0pt,anchor=east] at (229.000,62.000) {38.2\%};
\fill[dataSource2] (5,49.4) rectangle (10.2,54.6);
\node[inner sep=0pt,anchor=west] at (14.000,52.000) {Objaverse};
\node[inner sep=0pt,anchor=east] at (180.000,52.000) {11.4\%};
\node[inner sep=0pt,anchor=east] at (229.000,52.000) {11.4\%};
\fill[dataSource3] (5,39.4) rectangle (10.2,44.6);
\node[inner sep=0pt,anchor=west] at (14.000,42.000) {Articraft10K};
\node[inner sep=0pt,anchor=east] at (180.000,42.000) {8.8\%};
\node[inner sep=0pt,anchor=east] at (229.000,42.000) {10.8\%};
\fill[dataOther] (5,29.4) rectangle (10.2,34.6);
\node[inner sep=0pt,anchor=west] at (14.000,32.000) {Other};
\node[inner sep=0pt,anchor=east] at (180.000,32.000) {1.7\%};
\node[inner sep=0pt,anchor=east] at (229.000,32.000) {0.3\%};
\node[inner sep=0pt,anchor=west] at (22.000,22.000) {DeformingThings4D};
\node[inner sep=0pt,anchor=east] at (180.000,22.000) {0.4\%};
\node[inner sep=0pt,anchor=east] at (229.000,22.000) {0.3\%};
\node[inner sep=0pt,anchor=west] at (22.000,12.000) {ClothTransformer};
\node[inner sep=0pt,anchor=east] at (180.000,12.000) {0.9\%};
\node[inner sep=0pt,anchor=east] at (229.000,12.000) {---};
\node[inner sep=0pt,anchor=west] at (22.000,2.000) {Anchor4D-Syn};
\node[inner sep=0pt,anchor=east] at (180.000,2.000) {0.4\%};
\node[inner sep=0pt,anchor=east] at (229.000,2.000) {---};
\end{tikzpicture}
\caption{\textbf{Composition of the training data.}
Shares count VAE clips or generator windows before sampling weights.
Sources below 1\% are grouped as \emph{Other} in the pies; the key reports each source separately.}
\label{fig:supp_training_data}
\end{figure}

The 464 reconstruction clips are 100 \synname multi-object scenes, 100 \synname deformable clips, 100 skinned characters (DeformingThings4D 50, TexVerse 50) and 100 articulated objects (Articraft10K 85, TexVerse 8, Objaverse 7), plus 31 clips from 4DCodeBench~\cite{shen20264dcodebench} (Multi) and 33 hand--object clips from ARCTIC~\cite{fan2023arctic} (Artic.).
The 500 video-to-4D clips come from the same sources and Objaverse/Objaverse-XL (\cref{tab:supp_gen_detail}).
4DCodeBench and ARCTIC are not used for training.
In ARCTIC the hands occlude the object, so every method receives the object video completed with Wan2.1-VACE~\cite{jiang2025vace}, the ground-truth amodal mask and the object template split into its parts.

\section{Evaluation protocol}
\label{sec:supp_protocol}

\subsection{Metrics}
\label{sec:supp_metrics}
\begin{table*}[t]
\centering
\small
\setlength{\tabcolsep}{4pt}
\renewcommand{\arraystretch}{1.15}
\begin{tabular}{@{}lllll@{}}
\toprule
Metric & Unit & Reconstruction (VAEs) & Video-to-4D & Frames \\
\midrule
EPE & $10^{-2}L$ & Vertex position error & Surface-point position error & all / excl.\ frame 0 \\
Last & $10^{-2}L$ & EPE at the last frame & -- & last \\
EPE-Max & $10^{-2}L$ & Largest per-vertex time-mean error & Same & non-ref. \\
EPE-2D & px & -- & Point error in the input view & excl.\ frame 0 \\
Accel & $10^{-2}L/\mathrm{frame}^2$ & -- & Second temporal difference of the error & all \\
Normal & deg & Area-weighted face-normal angle & Same & non-ref. \\
Edge & $10^{-2}$ & Log edge-length error & Same & non-ref. \\
CD & $10^{-2}L$ & Point-to-triangle CD-L1 & Point-set Chamfer distance & all / non-ref. \\
IoU$_\text{nov}$ & \% & Silhouette IoU in a novel view & Same & non-ref. \\
CTE & $10^{-2}L$ & Relative-motion error of nearby vertex pairs & Same & non-ref. \\
Time & s/clip & \multicolumn{3}{l}{Seconds per evaluated clip (\cref{sec:supp_runtime})} \\
\bottomrule
\end{tabular}
\caption{\textbf{Evaluation metrics.} $L$: longest side of the ground-truth frame-0 bounding box. Frames: frames averaged over (reconstruction / video-to-4D when they differ); non-ref.: non-reference frames.}
\label{tab:supp_metrics}
\end{table*}

\Cref{tab:supp_metrics} defines all metrics.
Video-to-4D EPE, EPE-2D and Accel use 8192 area-sampled ground-truth surface points carried by barycentric coordinates; EPE-2D is measured in the $512{\times}512$ input view.
Reconstruction CD-L1 sums the two directional mean point-to-triangle distances with 16{,}384 samples per surface; generation CD uses nearest neighbors between point sets.
All methods share the IoU$_\text{nov}$ camera, without per-method alignment.
All tables average per-clip metrics with equal weight per clip.
The nominal bitrate counts 16 bits per latent scalar per frame and excludes the frame-0 mesh for every method; our static code is computed from the frame-0 mesh alone and is not counted.

\subsection{Baselines}
\label{sec:supp_baselines}
\paragraph{Fine-tuned VAEs.}
AnimateAnyMesh$^\dagger$ is fine-tuned from its released weights on our training clips for 20K steps, with our 16-frame windows and normalization.
R-DMesh$^\dagger$ is fine-tuned from its released weights for two epochs (global batch 256) on our 64-frame clips with its own losses and PLTA (four hop bands, decay 0.5); its validation EPE stops improving within the first half epoch.
For reconstruction, both R-DMesh checkpoints use 512 latent tokens.

\paragraph{R-DMesh adaptation for video-to-4D.}
\label{sec:supp_rdmesh_adaptation_protocol}
\label{sec:supp_rdmesh_finetune}
We freeze the R-DMesh$^\dagger$ VAE and fine-tune the released 12-layer generator with its rectified-flow objective (AdamW, learning rate $2\!\times\!10^{-5}$, global batch 192) on our generator's training sequences, re-cut into 64-frame clips.
We train it for 45K steps; its video-to-4D EPE has converged by then (8.38, 8.35 and 8.39 at 30K, 40K and 45K steps), and ours remains 40\% lower.
Inference uses the original R-DMesh code and settings, including guidance scale 1.5, which helps R-DMesh$^\dagger$.
\Cref{tab:supp_rdmesh_finetune} compares the released and adapted systems.
\begin{table}[t]
\centering
\footnotesize%
\setlength{\tabcolsep}{3pt}
\begin{tabular}{lccccc}
\toprule
Method & EPE$\downarrow$ & EPE-2D$\downarrow$ & Normal$\downarrow$ & CD$\downarrow$ & IoU$_\text{nov}$ (\%)$\uparrow$ \\
\midrule
R-DMesh (released) & \third 11.37 & \third 23.1 & \third 19.4 & \third 5.23 & \third 63.5 \\
R-DMesh$^\dagger$ & \second 8.39 & \second 16.4 & \second 15.7 & \second 3.92 & \second 70.0 \\
\textbf{Ours} & \best 5.00 & \best 9.3 & \best 12.1 & \best 2.19 & \best 76.4 \\
\bottomrule
\end{tabular}
\caption{\textbf{R-DMesh adaptation on our training data.} All rows use the same 500-clip, ground-truth frame-0 mesh protocol as \cref{tab:video}. $^\dagger$Both VAE and generator are fine-tuned.}
\label{tab:supp_rdmesh_finetune}
\end{table}

\paragraph{Camera access.}
Motion324, R-DMesh, Mesh4D and ActionMesh receive the video and the frame-0 mesh in the orientation of the input camera, but no intrinsics or camera position.
\paper\ uses the camera to project anchors and tracker queries into the video; without both, it receives the same inputs (\cref{tab:abl_gen}, last row).
Per-instance optimization methods and agents receive the exact camera.

\paragraph{Gaussian-based methods.}
L4GM and SS4D output per-frame 3D Gaussians without correspondence.
For CD they are aligned to the ground-truth frame 0 by one similarity transform per clip (best of 24 starts), which favors them; for IoU, L4GM is placed on the input-view ray at the ground-truth depth and scale.

\paragraph{Per-instance optimization and agents.}
Puppeteer runs 300 iterations with the same camera and masks as the agents.
The GPT-Astra agent (high reasoning) chooses a per-clip motion parameterization (\eg rigid translations or a hinge angle) with a nominal 600\,s budget per attempt; failed cases are continued or retried, so 600\,s is not a cap on total time.
Opus-5.5 and Fable-5.2 receive the same inputs, prompt, tools and budget through Claude Code at maximum effort; when they stop early, the session is resumed with a fixed message.

\paragraph{Dense tracking.}
For Track4World~\cite{lu2026track4world}, each visible vertex takes the 3D track of its pixel, one similarity transform aligns the tracks with the mesh, and motion is spread to other vertices by inverse-distance weighting.

\subsection{Ablation settings}
\label{sec:supp_ablation}
Every VAE variant shares the data and initialization lineage of the full model and gets at least its training budget; variants with another anchor count keep the latent size per window.
AnimateAnyMesh$^\dagger$ shares our latent layout, so the generator runs unchanged on it.

\paragraph{Raw-vertex interpolation.}
\label{sec:supp_raw_interpolation}
The raw-vertex baseline in \cref{tab:abl_latent} represents motion by 512 anchor trajectories without a learned decoder.
For each anchor $a$, a Kabsch fit~\cite{kabsch1976solution} between its reference and target neighborhoods (the anchor and its eight nearest anchors) gives a rotation $\mathbf{R}_{a,t}$, and each vertex $i$ blends the transforms of its four nearest anchors $\mathcal{N}_4(i)$:
\begin{equation}
\hat{\mathbf{x}}_{i,t}=\sum_{a\in\mathcal{N}_4(i)}w_{ia}\bigl[\mathbf{R}_{a,t}(\mathbf{x}_{i,0}-\mathbf{x}_{a,0})+\mathbf{x}_{a,t}\bigr],
\end{equation}
with normalized inverse graph-geodesic weights $w_{ia}$.

\subsection{Timing and cost}
\label{sec:supp_timing}
\label{sec:supp_vae_timing}
\label{sec:supp_cost_protocol}
We use one NVIDIA RTX PRO 6000 Blackwell GPU (96\,GB) per clip and process one clip at a time.
Times are mean wall time per clip, excluding model loading, and include mesh preprocessing, all chained windows and video feature extraction; agent times cover the run that produced the reported result.
VAE times in \cref{tab:recon} use 48 clips, each timed three times after a warm-up.
Model-query costs use published standard rates~\cite{openai2026astrapricing,anthropic2026pricing}.

\FloatBarrier
\section{Additional results}
\label{sec:supp_results}

\subsection{Motion VAE}
\label{sec:supp_vae_results}
\label{sec:supp_recon}
\label{sec:supp_channel_rate}
\begin{table*}[t]
\centering
\small
\setlength{\tabcolsep}{4.5pt}
\textbf{(a) Overall accuracy and efficiency}\\[2pt]
\begin{tabular}{lccccccccrr}
\toprule
Method & EPE$\downarrow$ & Last$\downarrow$ & EPE-Max$\downarrow$ & Normal$\downarrow$ & Edge$\downarrow$ & CD-L1$\downarrow$ & IoU$_\text{nov}\uparrow$ & CTE$\downarrow$ & Bits/f & Time (s)$\downarrow$ \\
\midrule
Motion2VecSets & 8.600 & 14.227 & 26.67 & 18.16 & 13.29 & 7.914 & 80.0 & 2.269 & 258{,}048 & \best 0.565 \\
BiMotion & 1.223 & 1.656 & 11.38 & 9.75 & 16.11 & 0.683 & 92.9 & 1.287 & 16{,}384 & 1.621 \\
R-DMesh & 0.500 & \second 0.657 & 4.30 & 4.36 & 5.04 & 0.368 & 95.0 & \third 0.444 & 10{,}240 & 1.846 \\
R-DMesh$^\dagger$ & \second 0.452 & \best 0.594 & \third 4.14 & \third 4.30 & \third 5.02 & \second 0.342 & \second 95.3 & 0.448 & 10{,}240 & 1.850 \\
AnimateAnyMesh & 0.730 & 0.939 & 10.61 & 13.35 & 13.41 & 0.679 & 93.5 & 0.751 & 16{,}384 & 4.280 \\
AnimateAnyMesh$^\dagger$ & 0.603 & 0.770 & 8.03 & 12.18 & 12.77 & 0.535 & 94.0 & 0.725 & 16{,}384 & 4.282 \\
\midrule
\textbf{Ours} ($C{=}16$) & \third 0.467 & 0.727 & \second 2.08 & \second 3.87 & \second 2.38 & \third 0.344 & \third 95.1 & \second 0.308 & 8{,}192 & \second 1.172 \\
\textbf{Ours} ($C{=}32$) & \best 0.405 & \third 0.659 & \best 1.96 & \best 3.73 & \best 2.36 & \best 0.285 & \best 95.9 & \best 0.286 & 16{,}384 & \third 1.177 \\
\bottomrule
\end{tabular}

\vspace{6pt}
\textbf{(b) EPE per category}\\[2pt]
\begin{tabular}{lccccc}
\toprule
Method & Multi & Deform. & Skinned & Artic. & All \\
\midrule
Motion2VecSets & 7.303 & 6.373 & 15.652 & 6.251 & 8.600 \\
BiMotion & 1.121 & 1.141 & 0.953 & 1.588 & 1.223 \\
R-DMesh & 0.430 & 0.534 & \third 0.590 & 0.474 & 0.500 \\
R-DMesh$^\dagger$ & \third 0.383 & \second 0.516 & \second 0.576 & \third 0.378 & \second 0.452 \\
AnimateAnyMesh & 0.647 & 0.566 & 0.827 & 0.863 & 0.730 \\
AnimateAnyMesh$^\dagger$ & 0.541 & \best 0.472 & 0.716 & 0.676 & 0.603 \\
\midrule
\textbf{Ours} ($C{=}16$) & \second 0.344 & 0.612 & 0.638 & \best 0.350 & \third 0.467 \\
\textbf{Ours} ($C{=}32$) & \best 0.281 & \third 0.519 & \best 0.517 & \second 0.356 & \best 0.405 \\
\bottomrule
\end{tabular}
\caption{\textbf{Motion reconstruction} on the 464 reconstruction clips: Multi (131), Deform.\ (100), Skinned (100) and Artic.\ (133). All metrics average clips with equal weight. EPE, Last, EPE-Max, CD-L1 and CTE are in $10^{-2}L$, Edge in $10^{-2}$ and Normal in degrees (\cref{tab:supp_metrics}). CTE: cross-talk error, the error in the relative motion of vertex pairs that are close in space (\cref{sec:supp_geo_where}). Bits/f: nominal rate at 16 bits per latent value. Time: encoding plus independent decoding per clip on a fixed 48-clip subset (\cref{sec:supp_vae_timing}). $^\dagger$Fine-tuned on our training clips. Both R-DMesh rows use its multi-hop topology-aware attention (PLTA) at inference; R-DMesh$^\dagger$ is fine-tuned with its official recipe until convergence (\cref{sec:supp_baselines}).}
\label{tab:recon}
\end{table*}

\begin{figure*}[!tp]
\centering
\includegraphics[width=.9\linewidth]{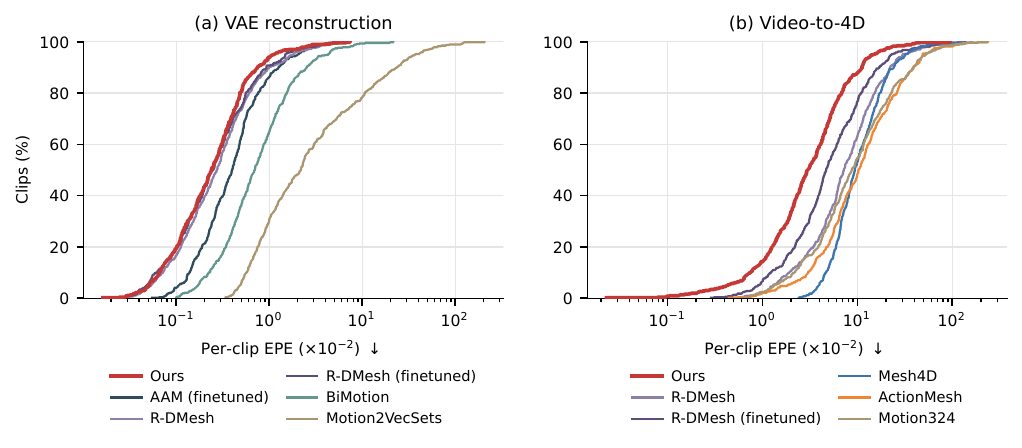}
\caption{\textbf{Per-clip error distribution}: the fraction of clips whose EPE is below a threshold (higher and further left is better). (a) VAE reconstruction on the 464 reconstruction clips (64 frames from the ground-truth frame 0), (b) video-to-4D generation on the 500 generation clips.}
\label{fig:supp_epe_cdf}
\end{figure*}

\providecommand{\ablhead}[1]{\toprule
& \multicolumn{4}{c|}{Reconstruction} & \multicolumn{6}{c}{Generation} \\
#1 & EPE$\downarrow$ & EPE-Max$\downarrow$ & Normal$\downarrow$ & Edge$\downarrow$ & EPE$\downarrow$ & EPE-Max$\downarrow$ & EPE-2D$\downarrow$ & Normal$\downarrow$ & Edge$\downarrow$ & CD$\downarrow$ \\
\midrule}
\begin{table*}[t]
\centering
\small
\setlength{\tabcolsep}{3pt}
\begin{tabular}{lcccc|cccccc}
\ablhead{$K{\times}C$}
$512{\times}32$ (Full) & \best 0.405 & \second 1.96 & \second 3.73 & \second 2.36 & \best 5.00 & \best 17.1 & \best 9.3 & \best 12.1 & \best 4.58 & \best 2.19 \\
$1024{\times}16$ & \third 0.439 & \best 1.86 & \best 3.46 & \best 2.22 & 5.45 & \third 17.9 & 10.4 & \third 12.7 & \second 4.70 & 2.39 \\
$256{\times}64$ & \second 0.429 & 2.32 & 4.24 & 2.57 & \second 5.36 & \second 17.7 & \second 9.9 & 12.8 & 4.80 & \second 2.36 \\
\midrule
$512{\times}16$ (half rate) & 0.467 & \third 2.08 & \third 3.87 & \third 2.38 & \third 5.40 & 18.1 & \third 10.1 & \second 12.6 & \third 4.73 & \third 2.37 \\
\bottomrule
\end{tabular}
\caption{\textbf{Ablation: anchors vs.\ channels.} At a fixed latent rate, more anchors improve surface accuracy, while $512{\times}32$ gives the lowest EPE and the best generation. $K$ anchors of $C$ channels; the top three have the same rate.}
\label{tab:abl_rate}
\end{table*}

\Cref{tab:recon} gives the numbers behind \cref{fig:rd}, with EPE per category and the CTE over all close vertex pairs.
Our VAE has 36.7M parameters, against 54.5M for R-DMesh, 36.5M for AnimateAnyMesh, 42.2M for BiMotion and 105.9M for Motion2VecSets.
At $C{=}32$, our Edge is lower than that of released R-DMesh on 85\% of the clips.
Our median per-clip EPE is 0.24, against 0.25 for R-DMesh$^\dagger$ and 0.40 for AnimateAnyMesh$^\dagger$ (\cref{fig:supp_epe_cdf}a).

\paragraph{Rate.}
Fine-tuned R-DMesh encodes 64 frames with one $512{\times}80$ latent, \ie 10{,}240 bits/frame, against 16{,}384 for our default ($512{\times}32$ per 16 frames).
At exactly its rate ($C{=}20$), our VAE has 9\% lower EPE (0.411 vs.\ 0.452), 53\% lower EPE-Max (1.94 vs.\ 4.14) and 54\% lower Edge (2.32 vs.\ 5.02), and a generator trained on this latent reaches a generation EPE of 5.25 against 8.39 for R-DMesh$^\dagger$.
With the anchor count fixed, $C{=}16$ halves the rate and keeps Edge close to the default (2.38 vs.\ 2.36).
At a fixed rate, more and thinner anchors give better surfaces than fewer and wider ones, and $512{\times}32$ is best for both reconstruction and generation (\cref{tab:abl_rate}).

\paragraph{Per-frame shape VAEs.}
\begin{figure*}[!tp]
\centering
\includegraphics[width=.42\linewidth]{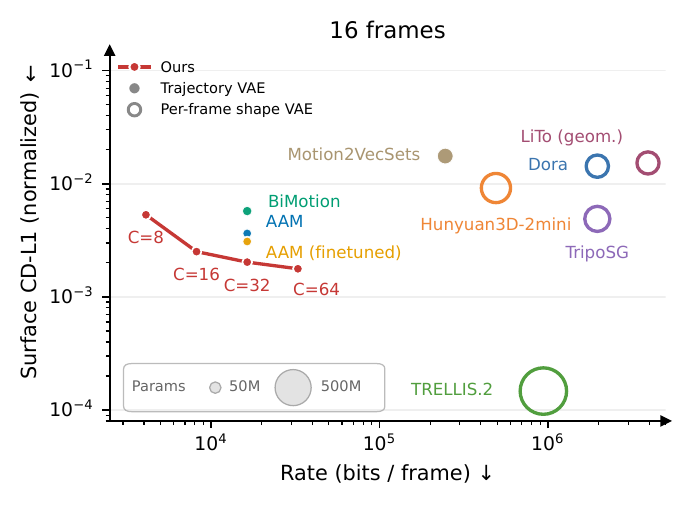}\hspace{.04\linewidth}
\includegraphics[width=.42\linewidth]{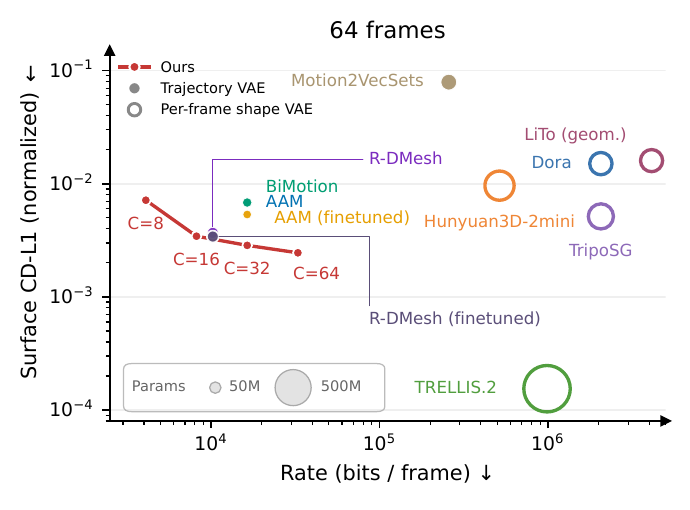}
\caption{\textbf{Rate--distortion including per-frame shape VAEs.} Surface CD-L1 against the nominal rate; left: four 16-frame windows (ground truth at frames 0/16/32/48 given), right: 64 frames. Hollow circles: per-frame shape VAEs, which encode every frame independently and have no vertex correspondence. LiTo (geom.) uses geometry-only adapted inputs. R-DMesh is a fixed 64-frame model and appears only on the right. Marker area is proportional to the number of parameters in the encoder and decoders used for geometry (ours: 37M).
Per-frame shape VAEs use the same 20-clip subset; trajectory VAEs use all 464 reconstruction clips.}
\label{fig:supp_rd_surface}
\end{figure*}

\Cref{fig:supp_rd_surface} adds five per-frame shape VAEs (Dora~\cite{chen2025dora}, Hunyuan3D-2mini~\cite{hunyuan3d2}, TripoSG~\cite{li2025triposg}, TRELLIS.2~\cite{trellis2} and LiTo~\cite{chang2026lito}) on 20 clips, scored by surface Chamfer distance since they lack vertex correspondence; their rate includes sparse voxel coordinates.
TRELLIS.2 reaches a lower surface error at $61\times$ our rate, without vertex correspondence.

\paragraph{Anchor sampling and bias variants.}
\label{sec:supp_anchors}
\label{sec:supp_geo_where}
\label{sec:supp_geo_onepiece}
\providecommand{\ablhead}[1]{\toprule
& \multicolumn{4}{c|}{Reconstruction} & \multicolumn{6}{c}{Generation} \\
#1 & EPE$\downarrow$ & EPE-Max$\downarrow$ & Normal$\downarrow$ & Edge$\downarrow$ & EPE$\downarrow$ & EPE-Max$\downarrow$ & EPE-2D$\downarrow$ & Normal$\downarrow$ & Edge$\downarrow$ & CD$\downarrow$ \\
\midrule}
\begin{table*}[t]
\centering
\small
\setlength{\tabcolsep}{5pt}
\begin{tabular}{lcccc|cccccc}
\ablhead{Anchor sampling}
component-aware FPS & \best 0.405 & \best 1.96 & \best 3.73 & \best 2.36 & \best 5.00 & \best 17.1 & \best 9.3 & \best 12.1 & \best 4.58 & \best 2.19 \\
plain FPS & \second 0.439 & \second 2.51 & \second 3.83 & \second 2.59 & \second 5.02 & \second 17.5 & \best 9.3 & \second 12.3 & \second 4.78 & \best 2.19 \\
random anchors & \third 0.446 & \third 7.91 & \third 6.00 & \third 2.65 & \third 5.66 & \third 19.3 & \second 11.0 & \third 13.8 & \third 4.92 & \second 2.40 \\
\bottomrule
\end{tabular}
\caption{\textbf{Ablation: anchor sampling.} Our component-aware FPS gives lower reconstruction and generation EPE than plain FPS or random anchors. All variants share model weights; only test-time anchor sampling changes.}
\label{tab:abl_anchors}
\end{table*}

\begin{figure}[tbp]
\centering
\centering
\setlength{\tabcolsep}{0pt}
\begin{tabular}{ccc}
\footnotesize Ground truth & \footnotesize Plain FPS & \footnotesize Component-aware \\
\includegraphics[width=.333\linewidth]{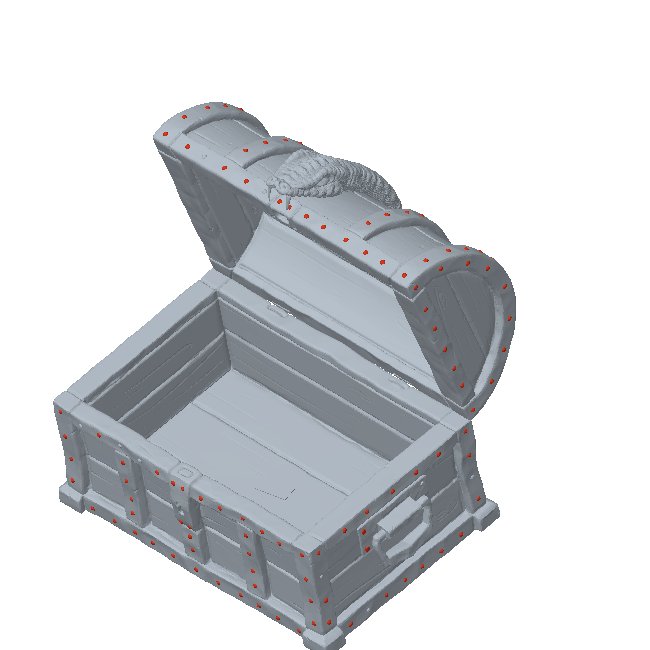} &
\includegraphics[width=.333\linewidth]{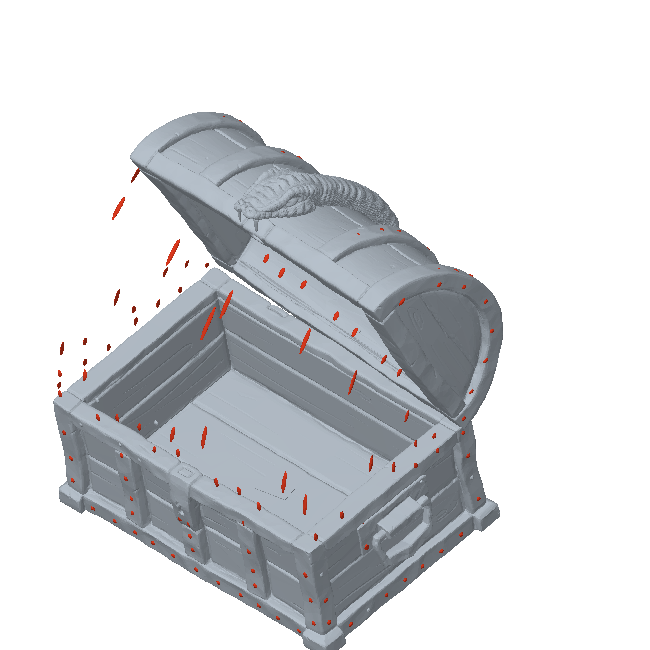} &
\includegraphics[width=.333\linewidth]{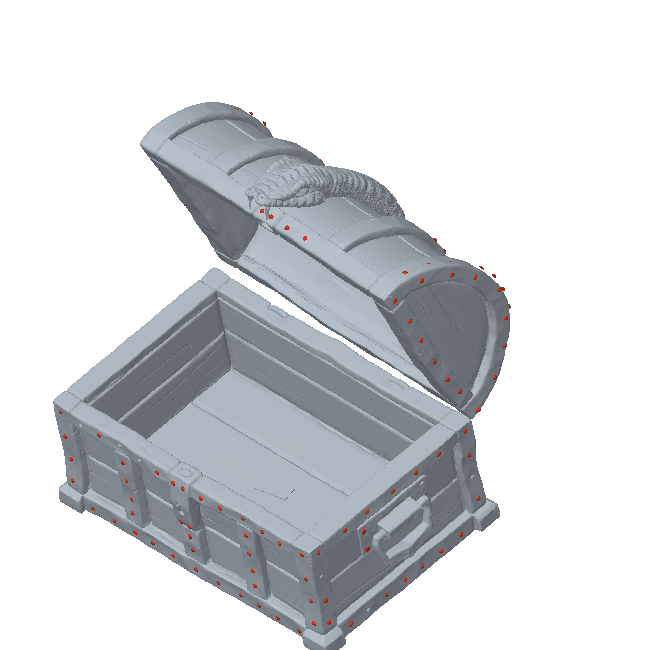} \\
\includegraphics[width=.333\linewidth]{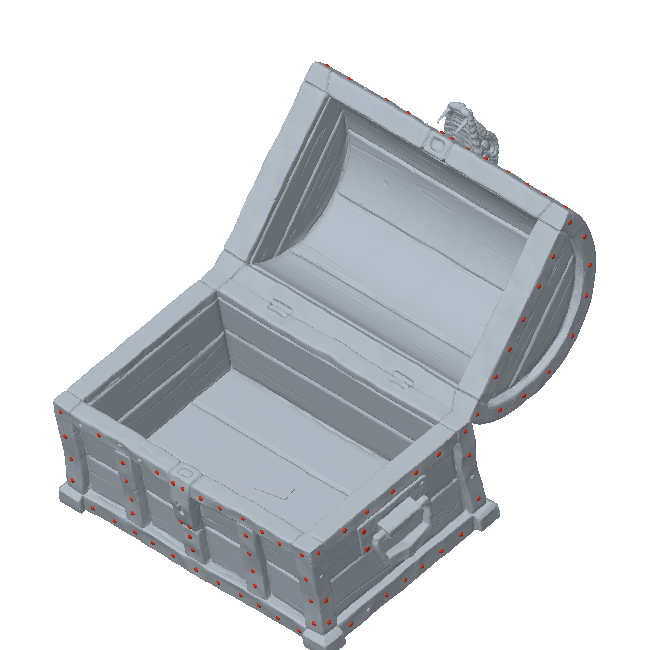} &
\includegraphics[width=.333\linewidth]{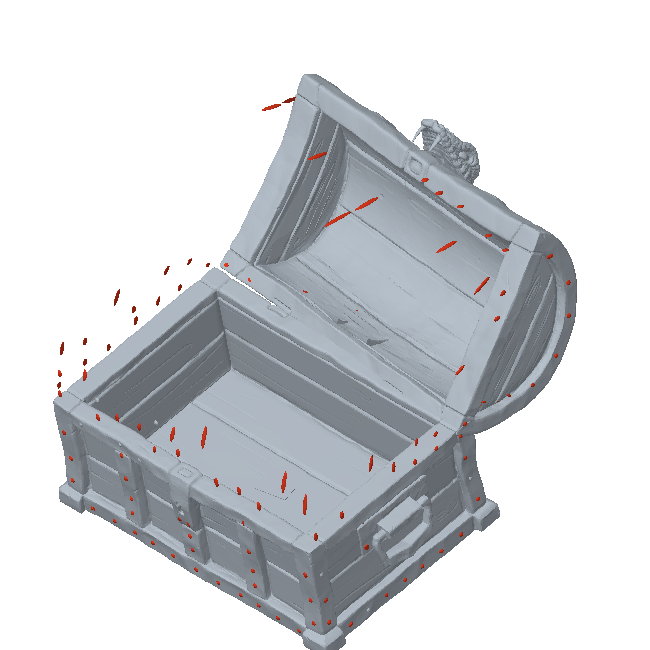} &
\includegraphics[width=.333\linewidth]{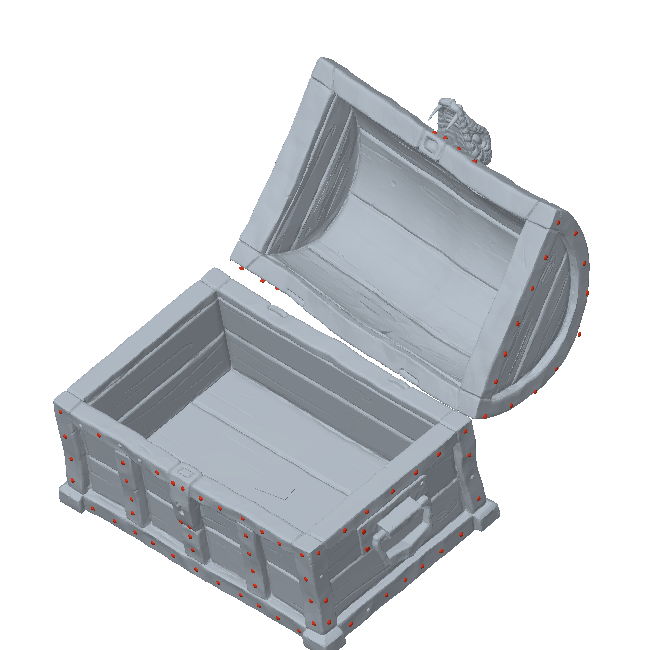}
\end{tabular}

\caption{\textbf{Effect of component-aware FPS.}
Small parts without plain-FPS anchors are highlighted in red.
These parts drift away from the chest with plain FPS; component-aware FPS reduces this drift.
Both outputs use the same model weights and differ only in test-time anchor sampling.}
\label{fig:anchors}
\end{figure}

\input{fig/supp_geo_crosstalk}
\begin{table*}[t]
\centering
\small%
\setlength{\tabcolsep}{5pt}
\begin{tabular}{lrcc}
\toprule
Clips (by share of close-but-far pairs) & $n$ & EPE gain (\%) & EPE-Max gain (\%) \\
\midrule
Lowest quarter  & 125 & $+2.9$ {\scriptsize[$-1.5$, $6.5$]} & $-0.4$ {\scriptsize[$-6.9$, $4.2$]} \\
Second quarter  & 125 & $+0.4$ {\scriptsize[$-3.5$, $4.4$]} & $+3.2$ {\scriptsize[$-1.8$, $8.3$]} \\
Third quarter   & 125 & $+4.4$ {\scriptsize[$1.1$, $7.7$]} & $+7.4$ {\scriptsize[$3.3$, $11.8$]} \\
Highest quarter & 125 & $+4.8$ {\scriptsize[$0.9$, $8.4$]} & $+9.1$ {\scriptsize[$0.8$, $16.6$]} \\
\midrule
All             & 500 & $+3.4$ {\scriptsize[$1.5$, $5.3$]} & $+5.0$ {\scriptsize[$1.8$, $7.9$]} \\
\bottomrule
\end{tabular}
\caption{\textbf{The geodesic bias mainly lowers the worst-case error where space and surface disagree.} Generation gain of the geodesic bias over Euclidean + connectivity (\cref{tab:abl_geo_full}); brackets give 95\% bootstrap intervals.}
\label{tab:supp_geo_where}
\end{table*}

\begin{table*}[t]
\centering
\small%
\setlength{\tabcolsep}{3pt}
\begin{tabular}{l|ccc|ccc}
\toprule
 & \multicolumn{3}{c|}{Reconstruction} & \multicolumn{3}{c}{Generation} \\
 & Diff. & \multicolumn{2}{c|}{Same component} & Diff. & \multicolumn{2}{c}{Same component} \\
Bias distance & comp. & near & far & comp. & near & far \\
\midrule
Euclidean & 1.98 & 0.545 & 1.08 & 5.02 & 1.35 & 2.05 \\
Euclidean + connectivity & 0.397 & 0.267 & 0.863 & 3.94 & 1.14 & 1.75 \\
Geodesic-aware (ours) & \best 0.355 & \best 0.209 & \best 0.383 & \best 3.88 & \best 1.11 & \best 1.65 \\
\midrule
Geodesic-aware vs.\ + connectivity & $-11\%$ & $-22\%$ & $\mathbf{-56\%}$ & $-2\%$ & $-3\%$ & $\mathbf{-6\%}$ \\
\bottomrule
\end{tabular}
\caption{\textbf{Cross-talk between nearby points.} Near and far refer to the distance along the surface. Other metrics of these models are in \cref{tab:abl_geo_full}. Connectivity removes most of the error between components; the geodesic distance mainly lowers the error for same-component pairs that are far along the surface.}
\label{tab:supp_crosstalk}
\end{table*}

Component-aware sampling first gives one anchor to each connected component, in decreasing area order, then places the rest by farthest point sampling.
Plain FPS leaves components uncovered in 174 of the 464 clips, against 16 for ours; with the same weights ours lowers reconstruction EPE by 8\% (0.439 to 0.405), and random anchors raise generation EPE by 13\%.
Of the 464 reconstruction clips, 373 have several connected components (457 of the 500 generation clips).
Plain FPS leaves on average 4.5\% of the vertices on uncovered components, against 1.2\% for component-aware sampling (\cref{tab:abl_anchors}); \cref{fig:anchors} shows the reduced drift of a small part.
\Cref{fig:supp_geo_crosstalk} extends \cref{fig:geo_crosstalk}: with any of the other three biases the skirt is pulled toward the hands, with generation EPE-Max of 28.5--36.8 against 8.4 for the geodesic bias.

\paragraph{Bias variants.}
\begin{table*}[t]
\centering
\small
\setlength{\tabcolsep}{3.6pt}
\begin{tabular}{l|cccc|cccccc}
\toprule
 & \multicolumn{4}{c|}{Reconstruction} & \multicolumn{6}{c}{Generation} \\
Bias distance & EPE$\downarrow$ & EPE-Max$\downarrow$ & Normal$\downarrow$ & Edge$\downarrow$ & EPE$\downarrow$ & EPE-Max$\downarrow$ & EPE-2D$\downarrow$ & Normal$\downarrow$ & Edge$\downarrow$ & CD$\downarrow$ \\
\midrule
Geodesic-aware (ours) & \best 0.405 & \best 1.96 & \best 3.73 & \best 2.36 & \best 5.00 & \best 17.1 & \best 9.3 & \best 12.1 & \best 4.58 & \best 2.19 \\
Euclidean + connectivity & \third 0.486 & \second 3.50 & \second 4.54 & \second 2.96 & \third 5.18 & \third 18.0 & \second 9.5 & \second 12.5 & \second 4.72 & \third 2.27 \\
Connectivity only & \second 0.478 & \third 3.53 & \third 4.57 & \third 2.99 & \second 5.14 & \second 17.7 & \third 9.6 & \second 12.5 & \second 4.72 & \second 2.23 \\
Geodesic, Euclidean across comp. & 0.792 & 8.52 & 6.43 & 5.84 & 5.59 & 22.0 & 10.8 & \third 14.2 & \third 7.34 & 2.35 \\
Euclidean & 0.803 & 8.11 & 6.76 & 5.98 & 5.61 & 21.6 & 10.8 & 14.3 & 7.39 & 2.39 \\
No bias & 0.860 & 8.48 & 7.17 & 6.54 & 5.59 & 21.6 & 10.7 & 14.4 & 7.47 & 2.39 \\
\midrule
Geodesic-aware vs.\ + connectivity & $-17\%$ & $-44\%$ & $-18\%$ & $-20\%$ & $-3\%$ & $-5\%$ & $-2\%$ & $-3\%$ & $-3\%$ & $-3\%$ \\
\bottomrule
\end{tabular}
\caption{\textbf{Attention bias: variants between Euclidean and geodesic distance.} \emph{Connectivity} keeps only whether two points share a component, i.e., whether their geodesic distance is infinite. \emph{Geodesic, Euclidean across comp.} replaces this infinite distance with the Euclidean one. All rows keep component-aware anchors and both losses. These variants are ablations of our bias, not prior methods.}
\label{tab:abl_geo_full}
\end{table*}

In \cref{tab:abl_geo_full}, keeping the surface distance but replacing the infinite distance between components with the Euclidean one performs like the Euclidean bias (reconstruction EPE 0.792 vs.\ 0.803), as most clips have several components.
Over Euclidean + connectivity, the geodesic bias lowers generation EPE-Max by 5\% (95\% interval 1.8--7.9\%, $p=2\times10^{-4}$), Normal by 3\% ($p<10^{-5}$) and EPE by 3\% ($p<10^{-4}$), paired Wilcoxon on 500 clips.
For \cref{tab:supp_geo_where}, a vertex pair is \emph{close but far} when it is within 10\% of the object size but its surface path is more than three times longer; clips are split into quarters by their share of such pairs.
The cross-talk error (CTE, \cref{tab:supp_crosstalk}) averages $\|(\hat{\mathbf{x}}_i-\hat{\mathbf{x}}_j)-(\mathbf{x}_i-\mathbf{x}_j)\|$ over vertex pairs closer than 5\% of the bounding-box diagonal.
Connectivity lowers reconstruction CTE between components by 80\% over Euclidean distance; for same-component pairs far along the surface, the geodesic distance lowers it by a further 56\% in reconstruction and 6\% in generation.
When touching parts are merged into one piece without retraining, the EPE of Euclidean + connectivity rises by 64\% (0.486 to 0.797), the Euclidean bias barely changes (0.812), and the geodesic bias keeps 0.541.

\paragraph{Failure cases.}
\label{sec:supp_failure}
\begin{figure}[!tbp]
\centering
\begin{tabular}{@{}c@{\hspace{2pt}}c@{}}
\rotatebox[origin=c]{90}{\scriptsize GT} & \raisebox{-.5\height}{\includegraphics[width=.80\linewidth]{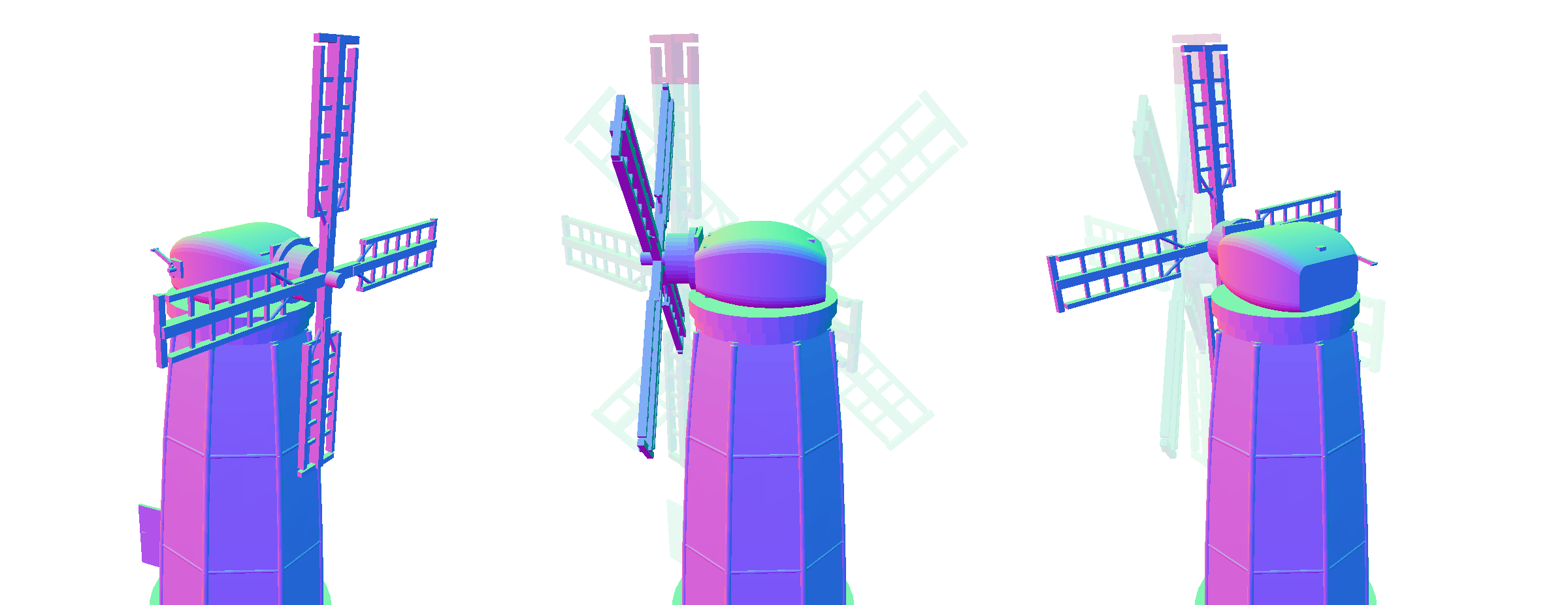}}\\[-1pt]
\rotatebox[origin=c]{90}{\scriptsize Ours VAE} & \raisebox{-.5\height}{\includegraphics[width=.80\linewidth]{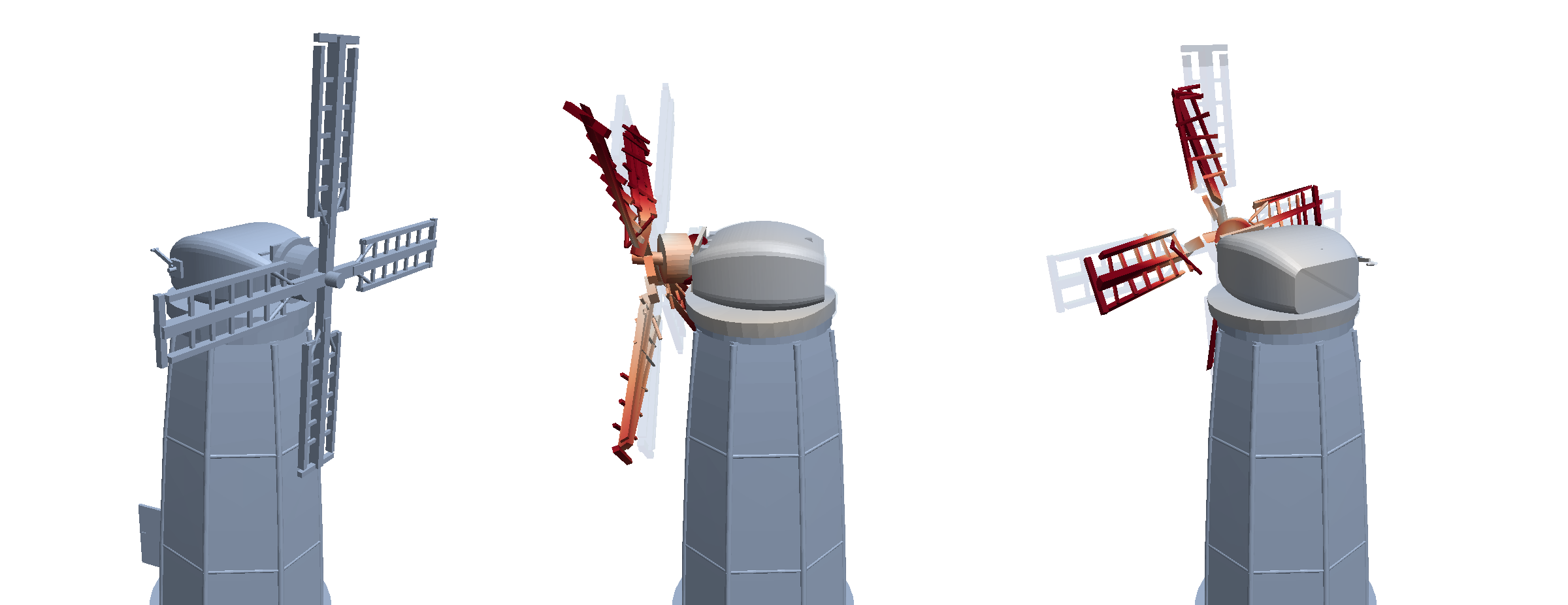}}
\end{tabular}\\
{\footnotesize (a) Windmill spun 8$\times$ faster (46$^\circ$ per frame), frames 0 / 3 / 4}\\[3pt]
\begin{tabular}{@{}c@{\hspace{2pt}}c@{}}
\rotatebox[origin=c]{90}{\scriptsize GT} & \raisebox{-.5\height}{\includegraphics[width=.70\linewidth]{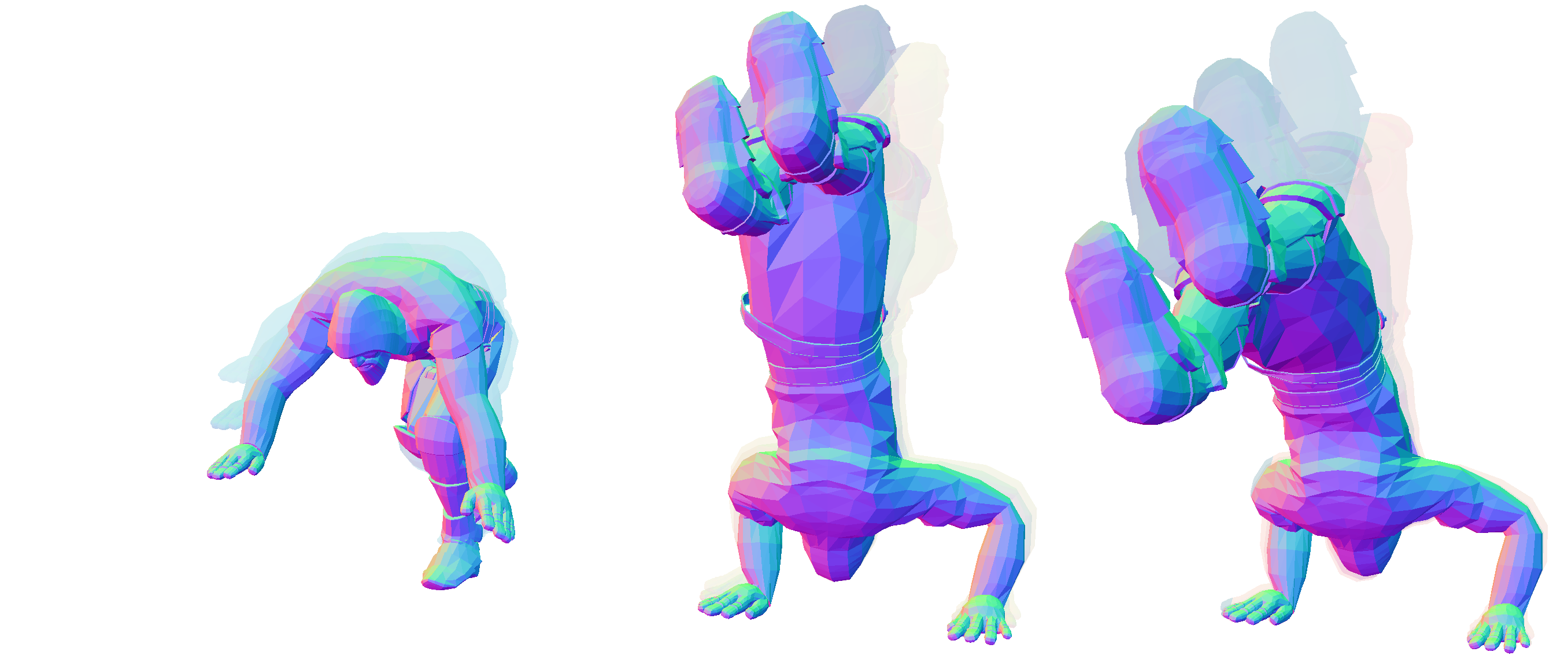}}\\[-1pt]
\rotatebox[origin=c]{90}{\scriptsize Ours VAE} & \raisebox{-.5\height}{\includegraphics[width=.70\linewidth]{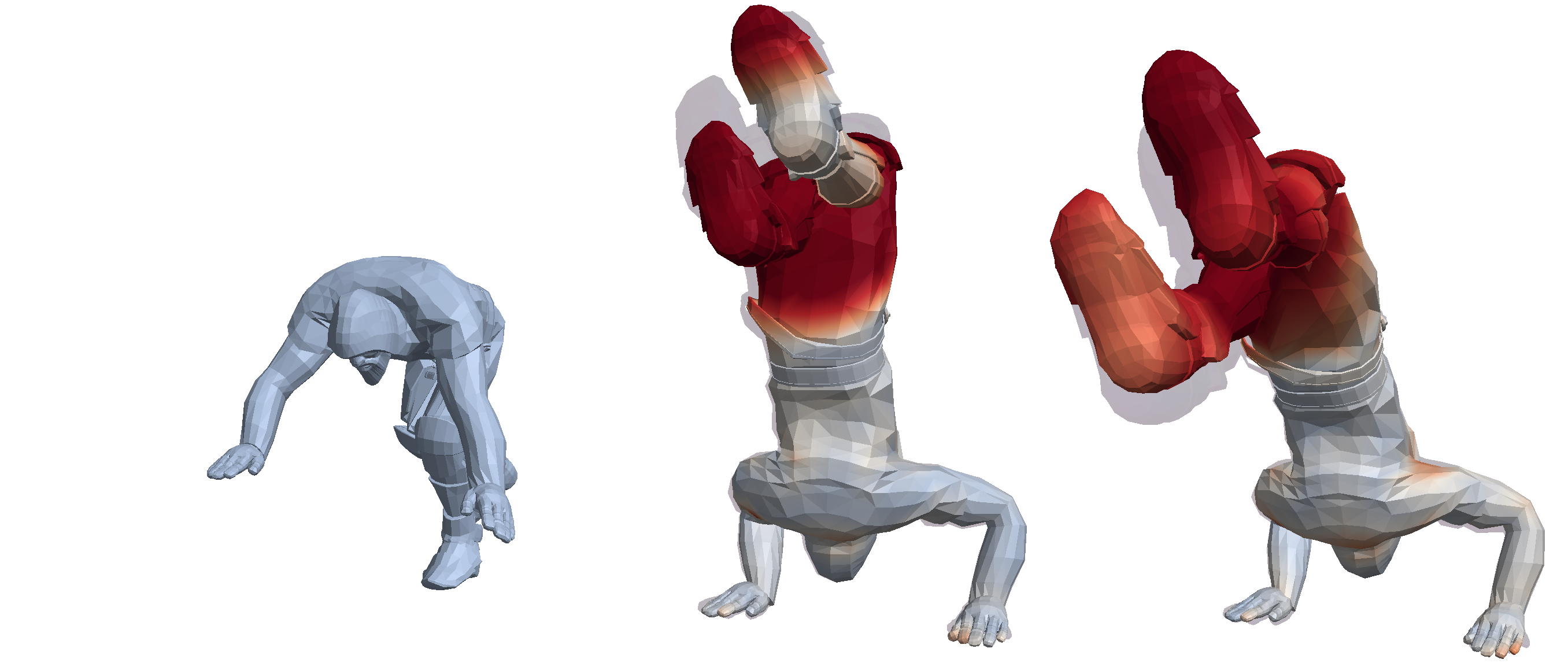}}
\end{tabular}\\
{\footnotesize (b) Knight kicking up from a handstand, frames 16 / 28 / 30}\\[3pt]
\begin{tabular}{@{}c@{\hspace{2pt}}c@{}}
\rotatebox[origin=c]{90}{\scriptsize GT} & \raisebox{-.5\height}{\includegraphics[width=.86\linewidth]{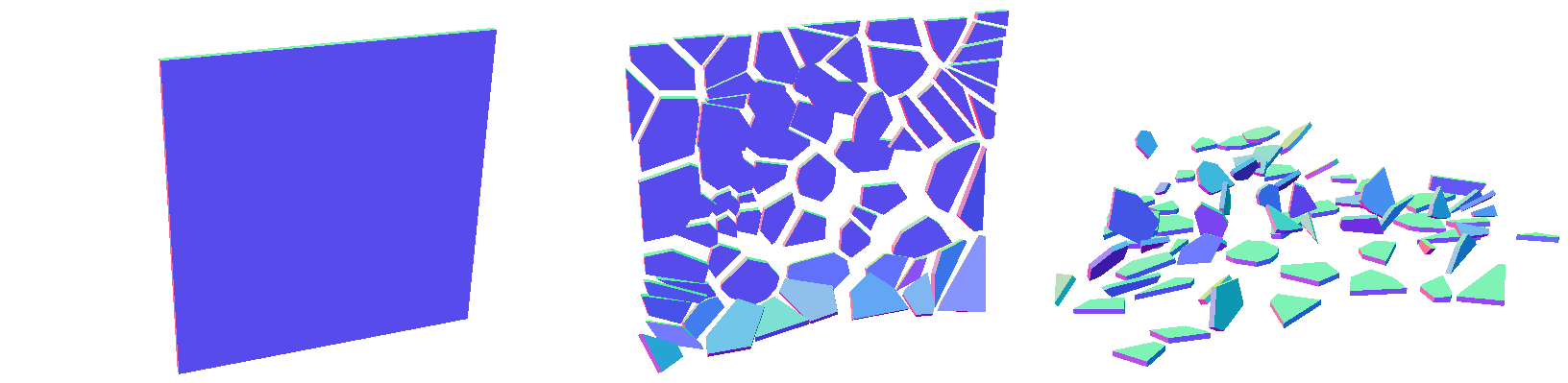}}\\[-1pt]
\rotatebox[origin=c]{90}{\scriptsize Ours VAE} & \raisebox{-.5\height}{\includegraphics[width=.86\linewidth]{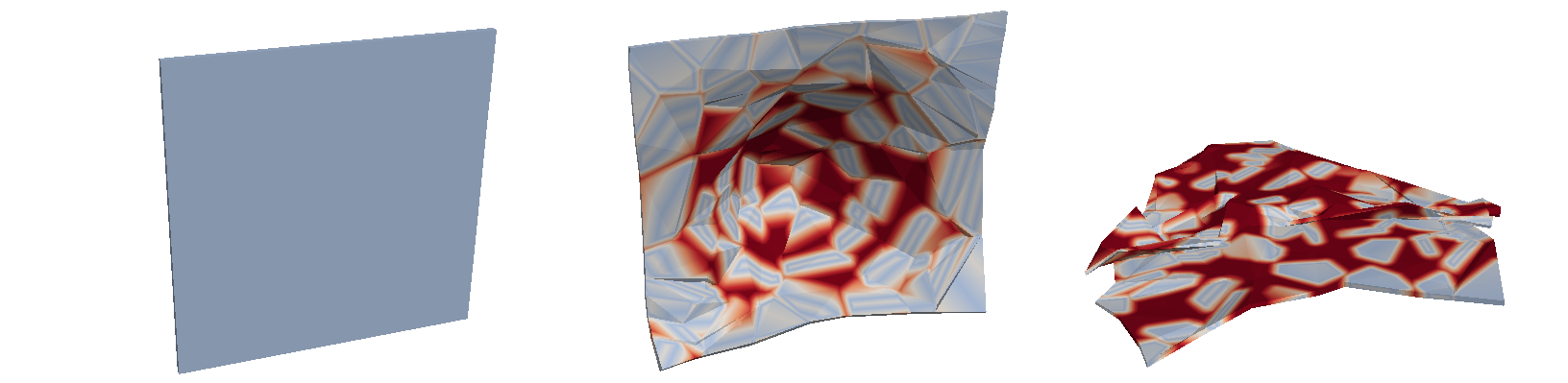}}
\end{tabular}\\
{\footnotesize (c) Glass panel shattering, frames 0 / 20 / 45}\\[3pt]
\includegraphics[width=.5\linewidth]{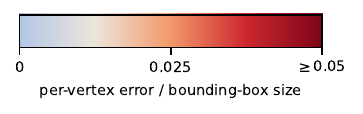}
\caption{\textbf{Limitations of our VAE.}
GT: ground truth, colored by surface normal; in (a, b) frames $t-1$ and $t-2$ are drawn faintly to show the motion per frame.
Ours VAE: our reconstruction, colored by error (in (c), the distance to the ground-truth surface), over a faint blue ground truth in (a, b).
(a)~Fast rotation: an evaluation clip of a windmill replayed 8$\times$ faster; near half a turn from the first frame of the window the sails bend and lag behind the ground truth.
(b)~Fast motion: the knight's legs trail behind the ground truth while keeping their shape; slow parts are accurate.
(c)~Topology change: our input is the intact first-frame panel, whose faces stay connected, so it crumples as one sheet instead of splitting into shards.}
\label{fig:supp_vae_failure}
\end{figure}

\Cref{fig:supp_vae_failure} shows motions outside the regime of our VAE: rotation by tens of degrees per frame (a windmill replayed $8\times$ faster, error 0.05 to 0.55), parts that move 10--20\% of the object size per frame, which trail but keep their shape, and topology change, where a shattering glass panel crumples as one sheet.

\subsection{Mesh density and hop-based attention}
\label{sec:supp_plta_density}
\label{sec:supp_hop}
\begin{figure*}[t]
\centering
\includegraphics[width=.85\linewidth]{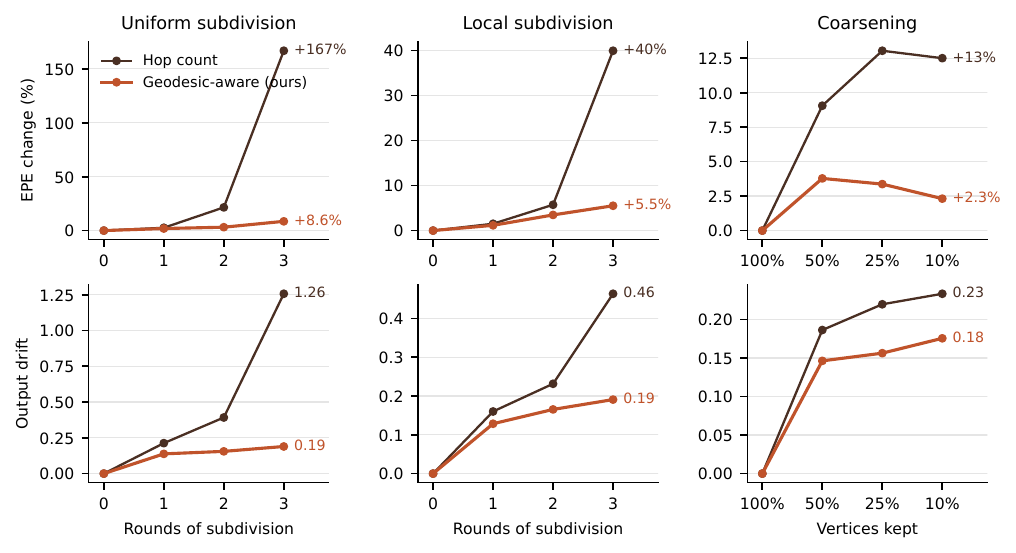}
\caption{\textbf{A hop-count bias fails as mesh density moves away from training.} Frozen VAEs on 50 random evaluation clips. Top: change in EPE relative to the same model on the original mesh. Bottom: output drift. Each panel has its own vertical scale.}
\label{fig:supp_hop_density}
\end{figure*}

\begin{figure*}[t]
\centering
\includegraphics[width=.78\textwidth]{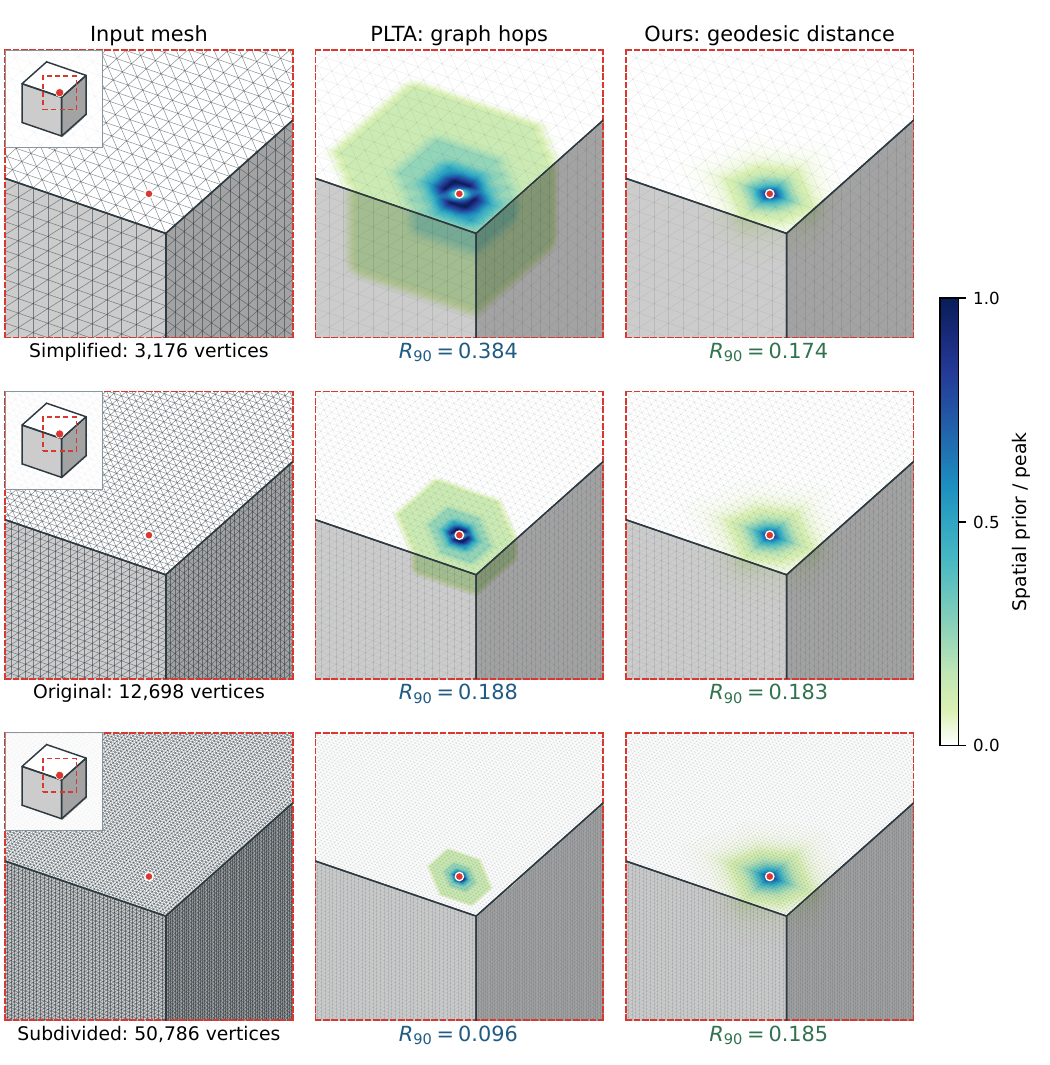}
\caption{\textbf{Mesh density changes the physical scale of a hop-based prior.}
The same unit cube is shown after uniform coarsening (top), at its original resolution (middle), and after uniform subdivision (bottom); red dots mark the same query vertex on the top face, near an edge.
All panels zoom into the dashed box shown in the insets. The middle and right columns show the spatial prior divided by its maximum, with darker blue indicating greater weight.
The original resolution is chosen so that both priors cover the same region.
PLTA uses its released setting; the geodesic kernel uses the first-layer width of our full VAE.
$R_{90}$: radius containing 90\% of the prior mass, relative to the cube's side.
Coarsening doubles PLTA's physical radius and refinement halves it, while the geodesic kernel retains its scale.}
\label{fig:supp_plta_density}
\end{figure*}

\begin{figure}[t]
\centering
\includegraphics[width=.9\linewidth]{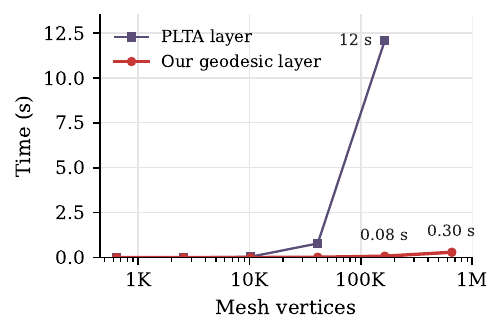}
\caption{\textbf{Hop-based vertex attention scales quadratically with vertex count.} Forward and backward time of one PLTA layer and one of our geodesic-biased layers, with the same width, on icosphere meshes and one GPU.}
\label{fig:supp_hop_cost}
\end{figure}

\begin{table}[t]
\centering
\small
\setlength{\tabcolsep}{4pt}
\begin{tabular}{lcccc}
\toprule
Bias distance & EPE$\downarrow$ & EPE-Max$\downarrow$ & Normal$\downarrow$ & Edge$\downarrow$ \\
\midrule
Geodesic-aware (ours) & \best 0.405 & \best 1.96 & \best 3.73 & \best 2.36 \\
Hop count & \second 0.420 & \second 2.33 & \second 3.99 & \second 2.85 \\
\bottomrule
\end{tabular}
\caption{\textbf{Geodesic vs.\ hop-count bias.} The two models differ only in the bias distance.}
\label{tab:supp_hop_recon}
\end{table}

\begin{table}[t]
\centering
\small
\setlength{\tabcolsep}{4pt}
\begin{tabular}{lcccc}
\toprule
& \multicolumn{2}{c}{Geodesic-aware (ours)} & \multicolumn{2}{c}{Euclidean bias} \\
\cmidrule(lr){2-3}\cmidrule(lr){4-5}
Mesh & EPE$\downarrow$ & Last$\downarrow$ & EPE$\downarrow$ & Last$\downarrow$ \\
\midrule
Original & 0.405 & 0.659 & 0.803 & 1.214 \\
Synthetic seams & 0.438 & 0.696 & 0.830 & 1.261 \\
Coarser ($50\%$ faces) & 0.416 & 0.663 & -- & -- \\
Finer (subdivided)$^*$ & 0.402 & 0.673 & -- & -- \\
\bottomrule
\end{tabular}
\caption{\textbf{Robustness to mesh connectivity.} The full model of \cref{tab:abl_geo} and its Euclidean-bias counterpart, without retraining, with the reference mesh re-tessellated. Synthetic seams: the dataset-cleaned mesh is cut along three random planes and the vertices on the cuts are duplicated. $^*$Meshes of up to 30K vertices (435 clips); the original mesh scores 0.397 / 0.661 on the same clips.}
\label{tab:supp_robust}
\end{table}

On a fixed cube surface (\cref{fig:supp_plta_density}), PLTA and our geodesic kernel cover nearly the same area at the original resolution (90\%-mass radius 0.188 vs.\ 0.183); coarsening doubles PLTA's radius and subdivision halves it, while ours stays within 0.174--0.185.
On 20 clips under uniform and local subdivision, the EPE of released R-DMesh rises by 38.7\% and 35.2\%, against 5.5\% for ours, and R-DMesh drifts by 0.676 between the original and subdivided meshes, against 0.070 for ours.
PLTA also attends between all vertex pairs: at 164K vertices one layer takes 12\,s for a forward and backward pass, against 0.08\,s for ours, which grows linearly (\cref{fig:supp_hop_cost}).
The hop-count VAE of \cref{tab:supp_hop_recon} uses one learned scalar per hop count in each biased layer and one for different components, with our anchors and budget.
Its EPE gap to ours is largest on coarse meshes (11\% on the quarter with the longest edges), where one hop spans a long distance.
In \cref{fig:supp_hop_density}, 50 clips are uniformly or locally subdivided up to three times, or coarsened to 50\%, 25\% or 10\% of the vertices, and scored on the original vertices they contain; three rounds of uniform subdivision raise the hop model's EPE by 167\% and ours by 9\%, and local subdivision by 40\% and 6\%.
\Cref{tab:supp_robust} re-tessellates the reconstruction meshes; cutting the mesh at coincident vertices, as at unmerged seams, gives 0.438, still far below the Euclidean variant (0.830).

\subsection{Imperfect first-frame meshes}
\label{sec:supp_mesh_perturb}
\label{sec:robustness}
\begin{table}[t]
\centering
\footnotesize
\setlength{\tabcolsep}{2.4pt}
\begin{tabular}{l|c|cc|cc|cc}
\toprule
\multirow{2}{*}{Input mesh} & Mesh & \multicolumn{2}{c|}{EPE$\downarrow$} & \multicolumn{2}{c|}{EPE-2D$\downarrow$} & \multicolumn{2}{c}{IoU$_\text{nov}\uparrow$} \\
 & IoU & Ours & R-DM$^\dagger$ & Ours & R-DM$^\dagger$ & Ours & R-DM$^\dagger$ \\
\midrule
Exact & 100 & 5.00 & 8.39 & 9.29 & 16.35 & 76.4 & 70.0 \\
\midrule
Scale $\pm$20\% & 56.9 & 6.05 & 8.99 & 12.71 & 18.47 & 52.8 & 50.4 \\
Smoothing 4\% & 71.7 & 5.35 & 8.69 & 10.41 & 17.20 & 61.1 & 57.4 \\
Noise 2\% & 77.1 & 5.17 & 8.39 & 10.19 & 16.48 & 68.2 & 63.8 \\
Fewer faces 25\% & 93.8 & 5.65 & 8.66 & 11.17 & 16.96 & 71.7 & 66.3 \\
More faces 4$\times$ & 100 & 5.00 & 8.45 & 9.24 & 16.55 & 76.3 & 69.9 \\
Fused contacts & 99.9 & 5.21 & 8.48 & 9.89 & 16.69 & 76.0 & 70.0 \\
\midrule
Image-to-3D & 73.3 & 6.75 & 9.39 & 14.29 & 19.52 & 61.3 & 57.7 \\
\bottomrule
\end{tabular}
\caption{\textbf{Errors in the first-frame mesh.} \paper\ stays more accurate than R-DMesh$^\dagger$ under every perturbation, even when R-DMesh$^\dagger$ receives the exact mesh. Rows include touching parts fused into one piece and meshes from an image-to-3D model (SAM 3D Objects).}
\label{tab:supp_mesh_perturb}
\end{table}

All other video-to-4D results use the ground-truth first-frame mesh. Here we change only the input mesh on the 500 video-to-4D clips (\cref{tab:supp_mesh_perturb}): each axis is scaled by $\pm$20\%, the surface is smoothed or its vertices are moved along the normals (4\% and 2\% of the object size), the mesh is simplified to 25\% of its faces or subdivided to four times as many, touching parts closer than 0.5\% of the object size are fused, or the mesh is replaced by a SAM 3D Objects~\cite{sam3d2025} reconstruction from the first frame, aligned to the true mesh.
Mesh IoU is the silhouette overlap of the input with the true first-frame mesh. EPE compares the motion of each input vertex with the true motion of the same point, so it measures motion apart from the shape error.
\paper\ is more accurate than R-DMesh$^\dagger$ under every change: even with a 20\% scale error (mesh IoU 57\%), its EPE of 6.05 is below that of R-DMesh$^\dagger$ with the exact mesh (8.39).
Fusing touching parts raises our EPE by 4\% (5.00 to 5.21), smoothing and noise by at most 7\%, and a denser mesh leaves it unchanged.
With image-to-3D meshes our EPE is 6.75, against 9.39 for R-DMesh$^\dagger$.

\subsection{Raw and first-frame-only meshes}
\label{sec:supp_raw_mesh}
\begin{table*}[t]
\centering
\small
\setlength{\tabcolsep}{9pt}
\renewcommand{\arraystretch}{0.9}
\begin{tabular}{@{}lrcccccc@{}}
\toprule
& & \multicolumn{2}{c}{Curated} & \multicolumn{2}{c}{Raw} & \multicolumn{2}{c}{Frame-0 stitching} \\
\cmidrule(lr){3-4}\cmidrule(lr){5-6}\cmidrule(lr){7-8}
Clips & $N$ & EPE$\downarrow$ & Last$\downarrow$ & EPE$\downarrow$ & Last$\downarrow$ & EPE$\downarrow$ & Last$\downarrow$ \\
\midrule
Articulated & 100 & 0.378 & 0.632 & 0.686 & 1.070 & 0.392 & 0.647 \\
Skinned & 100 & 0.518 & 0.751 & 0.560 & 0.837 & 0.527 & 0.764 \\
All & 200 & 0.448 & 0.691 & 0.623 & 0.953 & 0.460 & 0.705 \\
\midrule
Merged subset & 142 & 0.457 & 0.714 & 0.704 & 1.083 & 0.474 & 0.734 \\
\bottomrule
\end{tabular}
\caption{\textbf{VAE reconstruction with raw and frame-0-stitched meshes.} Frozen full VAE, 64-frame chained reconstruction. Curated uses seam merging and cleanup; Raw and Frame-0 stitching use only the supplied first-frame mesh. $N$: clip count; the merged subset contains the 142 clips affected by seam merging.}
\label{tab:supp_raw_mesh}
\vspace{8pt}
\begin{tabular}{@{}llrrrrr@{}}
\toprule
Clips ($N$) & Reference mesh & EPE$\downarrow$ & EPE-2D$\downarrow$ & Normal$\downarrow$ & CD$\downarrow$ & Accel$\downarrow$ \\
& & $(10^{-2})$ & (px) & (${}^\circ$) & $(10^{-2})$ & $(10^{-2})$ \\
\midrule
Articulated (100) & Curated & 2.951 & 7.22 & 7.46 & 0.951 & 0.1643 \\
 & Raw & 3.479 & 8.65 & 8.48 & 1.032 & 0.1718 \\
 & Frame-0 stitching & 3.004 & 7.20 & 7.35 & 0.975 & 0.1650 \\
\midrule
Skinned (100) & Curated & 5.286 & 9.38 & 15.55 & 2.408 & 0.4575 \\
 & Raw & 5.327 & 9.56 & 15.85 & 2.393 & 0.4599 \\
 & Frame-0 stitching & 5.269 & 9.44 & 15.60 & 2.375 & 0.4568 \\
\midrule
All (200) & Curated & 4.119 & 8.30 & 11.50 & 1.679 & 0.3109 \\
 & Raw & 4.403 & 9.10 & 12.16 & 1.713 & 0.3159 \\
 & Frame-0 stitching & 4.137 & 8.32 & 11.48 & 1.675 & 0.3109 \\
\bottomrule
\end{tabular}
\caption{\textbf{Video-to-4D generation on the same 200 clips.} Frozen generator and VAE; only the input mesh changes.}
\label{tab:supp_raw_generator}
\end{table*}

We test 200 public-asset clips (100 articulated, 100 skinned) with their raw exported faces, including UV and normal seams, with the frozen VAE and generator.
First-frame stitching joins boundary edges whose frame-0 endpoints coincide, under manifold and dihedral-angle checks, using no later frames; predictions are scored on all raw vertices, so wrong joins count.
Raw connectivity raises reconstruction EPE from 0.448 (cleaned) to 0.623; stitching brings it to 0.460 (\cref{tab:supp_raw_mesh}).
For generation, EPE is 4.119 / 4.403 / 4.137 for cleaned / raw / stitched meshes (\cref{tab:supp_raw_generator}).

\subsection{Video-to-4D}
\label{sec:supp_gen_results}
\label{sec:supp_gen_detail}
\label{sec:supp_agentic}
\begin{figure}[!tbp]
\centering
\includegraphics[width=\linewidth]{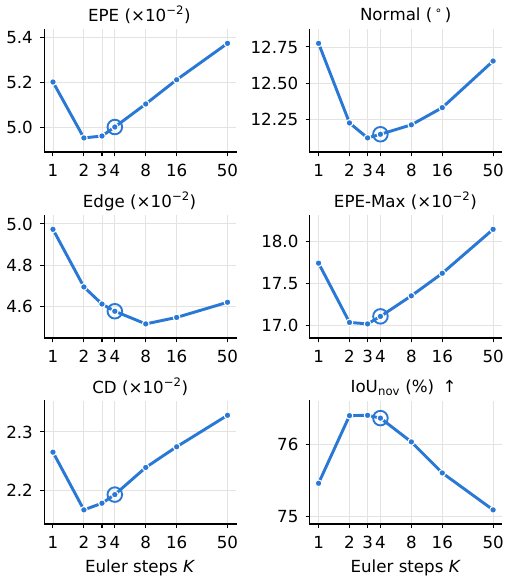}
\caption{\textbf{Number of sampling steps.} Generation error of the full model against the number of Euler steps $K$ (log scale): EPE, Normal, Edge, EPE-Max, CD and IoU$_\text{nov}$ (higher is better); we use $K{=}4$ (circled).}
\label{fig:euler_steps}
\end{figure}

\begin{table*}[t]
\centering
\footnotesize%
\setlength{\tabcolsep}{1.6pt}%
\begin{tabular}{lcccccccccccccccc}
\toprule
& \multicolumn{9}{c}{EPE$\downarrow$} & EPE-2D$\downarrow$ & Normal$\downarrow$ & Accel$\downarrow$ & CD$\downarrow$ & CTE$\downarrow$ & IoU$_\text{nov}\uparrow$ & Time$\downarrow$ \\
\cmidrule(lr){2-10}\cmidrule(lr){11-17}
Method & Syn-Multi & Syn-Def. & Objav. & TexVerse & DT4D & Articraft & 4DCB & ARCTIC & Overall & (px) & (deg) & & & & (\%) & (s) \\
\midrule
Motion324 & 8.03 & 16.45 & 18.92 & 26.26 & 29.87 & 9.56 & \third 7.56 & 19.20 & 16.17 & 35.8 & 26.8 & 0.629 & 8.63 & 3.39 & 59.2 & \best 1.1 \\
R-DMesh & \third 6.55 & \third 13.31 & 13.23 & 13.33 & 18.22 & \third 8.95 & 7.98 & \third 13.94 & \third 11.37 & \third 23.1 & \third 19.4 & \third 0.438 & \third 5.23 & \third 2.84 & \third 63.5 & \third 9.0 \\
R-DMesh$^\dagger$ & \second 4.63 & \second 11.39 & \second 9.86 & \second 9.55 & \second 13.61 & \second 5.19 & \second 6.07 & \second 12.64 & \second 8.39 & \second 16.4 & \second 15.7 & \second 0.401 & \second 3.92 & \second 2.42 & \second 70.0 & 9.1 \\
Mesh4D & 11.14 & 16.38 & \third 13.05 & \third 11.92 & \third 14.26 & 13.40 & 13.04 & 14.38 & 13.04 & 29.2 & 33.5 & 1.506 & 5.75 & 4.28 & 55.3 & 86 \\
ActionMesh & 10.38 & 18.85 & 18.99 & 23.59 & 28.49 & 13.29 & 9.78 & 21.47 & 17.31 & 38.2 & 25.2 & 0.509 & 9.13 & 3.42 & 55.5 & 373 \\
\midrule
\textbf{Ours} & \best 3.29 & \best 7.77 & \best 6.38 & \best 4.67 & \best 5.82 & \best 2.72 & \best 4.66 & \best 8.53 & \best 5.00 & \best 9.3 & \best 12.1 & \best 0.334 & \best 2.19 & \best 2.06 & \best 76.4 & \second 4.4 \\
\bottomrule
\end{tabular}
\caption{\textbf{Video-to-4D generation, trajectory-based methods.} Detailed results on the same 500 clips and checkpoints as \cref{tab:video}, given the ground-truth frame-0 mesh. EPE is split by data source: Syn-Multi and Syn-Def.\ (103 multi-object and 36 single-object deformable clips of \synname, \cref{sec:supp_simulated}), Objaverse/Objaverse-XL (104), TexVerse (58), DeformingThings4D (50), Articraft10K (85), 4DCodeBench (31), and ARCTIC (33). Metrics and units are defined in \cref{tab:supp_metrics}. $^\dagger$Both VAE and generator are fine-tuned on our training data.}
\label{tab:supp_gen_detail}
\end{table*}

\begin{figure*}[!t]%
\centering
\includegraphics[width=.92\linewidth]{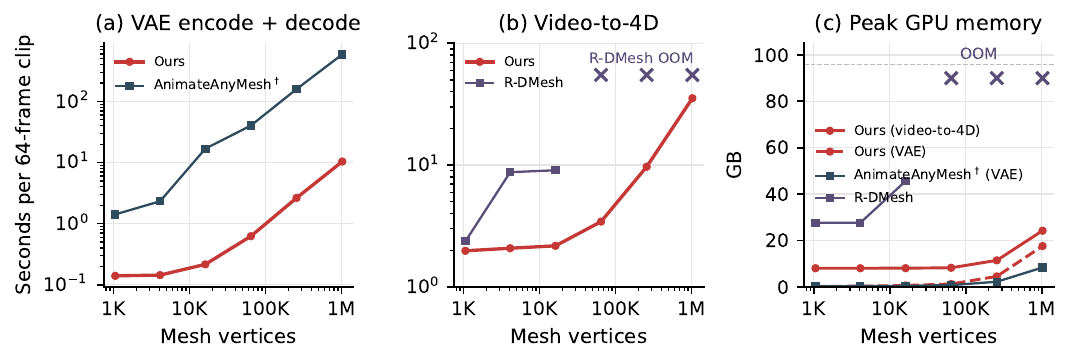}
\caption{\textbf{Scalability with mesh resolution} on one 64-frame clip, re-tessellated from 1K to 1M vertices. Times exclude CPU mesh preprocessing (\cref{sec:supp_codec_scheduling}). R-DMesh builds a dense vertex adjacency and runs out of memory from 64K vertices on (crosses). Memory includes model weights.}
\label{fig:supp_scaling}
\end{figure*}

\begin{figure*}[!tp]
\centering
\includegraphics[width=\linewidth]{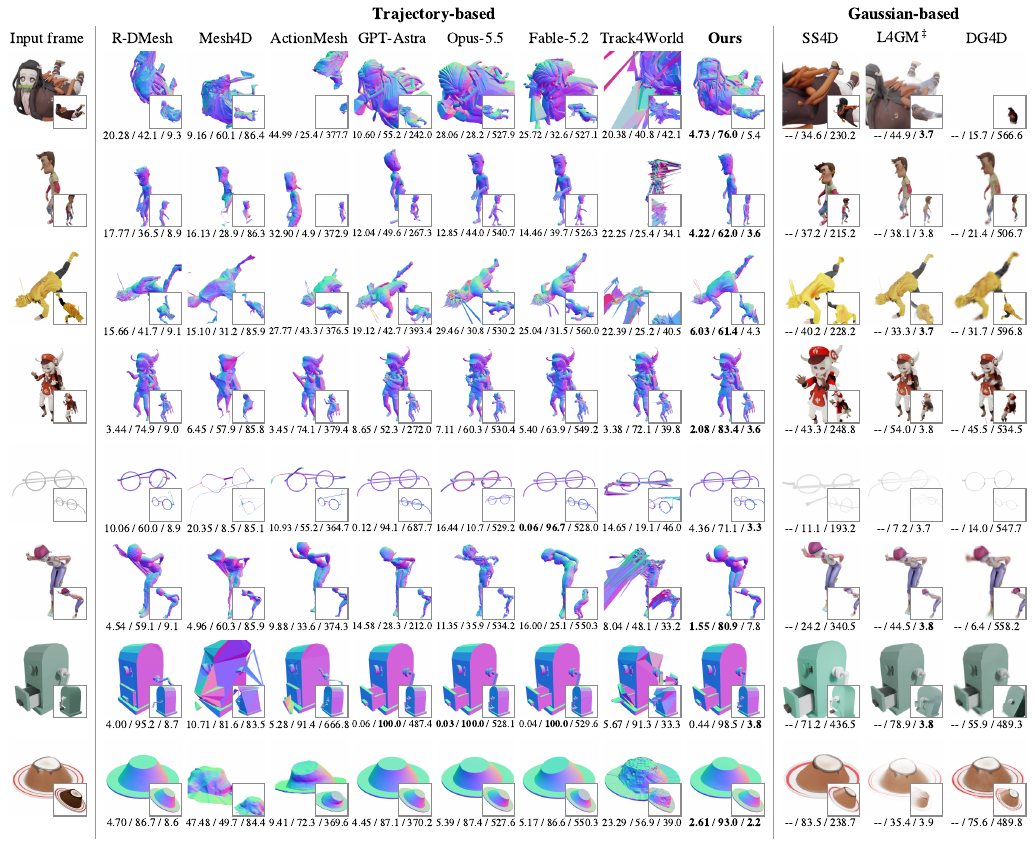}
\caption{\textbf{Video-to-4D} on more character and articulated clips, plus a deforming pudding (last row), laid out as \cref{fig:video_qual}. The last row uses the fine-tuned R-DMesh VAE and generator as in \cref{fig:video_qual}; other rows use the original R-DMesh checkpoints.}
\label{fig:supp_video_qual2}
\end{figure*}

\begin{figure*}[!tp]
\centering
\includegraphics[width=\linewidth]{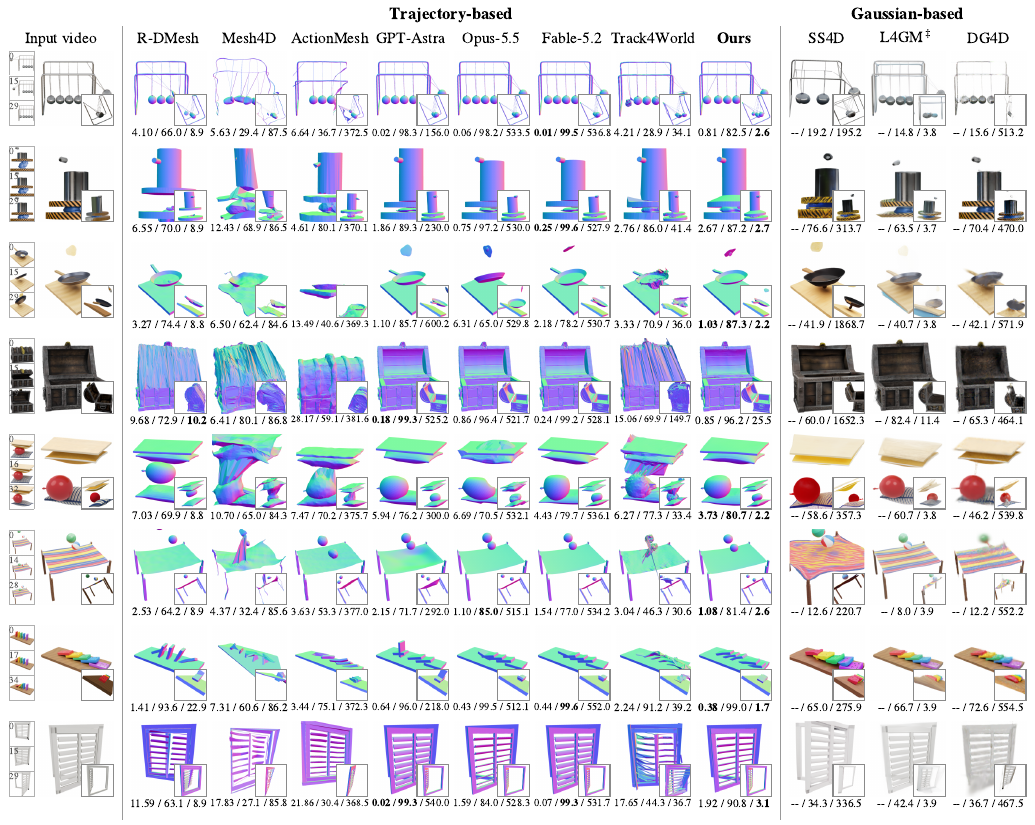}
\caption{\textbf{Video-to-4D} on more clips (Newton's cradle, a hydraulic press crushing a soft object, a pan flipping an egg, an opening chest, a balloon squeezed between pillows, balls dropped onto a hammock, falling dominoes, a louvered shutter), laid out as \cref{fig:video_qual}.}
\label{fig:supp_video_qual}
\end{figure*}

\begin{table*}[t]
\centering
\small%
\setlength{\tabcolsep}{3pt}
\begin{tabular}{lcccccc}
\toprule
& \multicolumn{6}{c}{EPE$\downarrow$} \\
\cmidrule(lr){2-7}
Method & Art.\,(15) & Multi\,(34) & Deform.\,(8) & Objav.\,(15) & 4DCB\,(12) & ARCTIC\,(8) \\
\midrule
\multicolumn{7}{l}{\textit{Feed-forward}} \\
R-DMesh & 7.47 & 6.52 & 25.89 & 26.73 & 7.30 & \third 8.77 \\
Mesh4D & 13.12 & 10.13 & \second 15.95 & \second 21.30 & 11.99 & 9.06 \\
Motion324 & 9.28 & 8.11 & 46.11 & 42.30 & 4.81 & 13.04 \\
ActionMesh & 11.80 & 11.09 & 41.30 & 43.03 & 8.21 & 15.47 \\
\textbf{Ours} & \third 1.78 & \second 2.75 & \best 4.56 & \best 7.64 & \best 2.77 & \best 3.36 \\
\midrule
\multicolumn{7}{l}{\textit{Per-instance optimisation}} \\
Puppeteer & 12.38 & 12.40 & 41.20 & 36.28 & 9.73 & 18.83 \\
GPT-Astra & \second 1.40 & \third 2.79 & \third 25.36 & 27.54 & \third 3.90 & \second 6.56 \\
Opus-5.5 & 9.34 & 4.15 & 33.38 & 29.73 & 7.12 & 25.51 \\
Fable-5.2 & \best 0.75 & \best 2.45 & 25.52 & \third 25.75 & \second 3.20 & 9.48 \\
\bottomrule
\end{tabular}
\caption{\textbf{EPE by data source} on the clips of \cref{tab:agentic}. Clip counts are in parentheses; Objav.\ includes two TexVerse clips.}
\label{tab:supp_agentic}
\end{table*}

\Cref{tab:supp_gen_detail} expands \cref{tab:video} by data source.
Against the strongest baseline in each source, our EPE is 23--57\% lower; against every baseline the paired Wilcoxon test gives $p<10^{-50}$ for EPE, EPE-2D, Normal and CD.
\paper\ is more accurate than each released baseline on 96--98\% of the clips, and its 90th-percentile error (11.2) is half that of R-DMesh (22.1; \cref{fig:supp_epe_cdf}b).
\Cref{tab:supp_agentic} splits the 92 clips of \cref{tab:agentic} (84 synthetic, 8 ARCTIC) by source.

\paragraph{Official Mesh4D and ActionMesh benchmarks.}
\label{sec:supp_mesh4dbench}
\label{sec:supp_actionbench}
\begin{table*}[t]
\centering
\small
\setlength{\tabcolsep}{3pt}

\begin{tabular}{lcccccccccccc}
\toprule
& \multicolumn{6}{c}{All clips (48)} & \multicolumn{6}{c}{Held-out objects (17)} \\
\cmidrule(lr){2-7}\cmidrule(lr){8-13}
Method & EPE$\downarrow$ & EPE-2D$\downarrow$ & Normal$\downarrow$ & Accel$\downarrow$ & CD$\downarrow$ & IoU$_\text{nov}\uparrow$ & EPE$\downarrow$ & EPE-2D$\downarrow$ & Normal$\downarrow$ & Accel$\downarrow$ & CD$\downarrow$ & IoU$_\text{nov}\uparrow$ \\
\midrule
Motion324 & 7.16 & 13.8 & 15.9 & \third 0.730 & 3.75 & 67.8 & 8.90 & 12.4 & 15.5 & \third 0.819 & 5.18 & 65.8 \\
R-DMesh$^\dagger$ & \third 5.77 & \third 11.0 & \third 14.3 & 1.086 & \third 2.74 & \third 70.4 & \third 5.93 & \second 8.8 & \second 12.6 & 1.059 & \third 3.28 & \third 70.5 \\
Mesh4D & \second 4.24 & \second 9.6 & 17.4 & 1.718 & \second 1.92 & \second 72.3 & \second 4.71 & \third 10.6 & 18.0 & 1.825 & \second 2.12 & \second 71.9 \\
ActionMesh & 6.74 & 13.7 & \second 13.0 & \second 0.660 & 3.27 & 70.1 & 8.14 & 14.5 & \third 13.2 & \best 0.690 & 4.62 & 66.3 \\
\midrule
\textbf{Ours} & \best 3.09 & \best 5.4 & \best 8.7 & \best 0.613 & \best 1.59 & \best 78.0 & \best 3.79 & \best 6.3 & \best 8.1 & \second 0.739 & \best 2.07 & \best 75.4 \\
\bottomrule
\end{tabular}
\caption{\textbf{Video-to-4D on the official Mesh4D benchmark~\cite{jiang2026mesh4d}.} Held-out objects: clips whose object is not in our training data. $^\dagger$Fine-tuned on our training data.}
\label{tab:supp_mesh4dbench}
\end{table*}

\begin{table*}[t]
\centering
\small
\setlength{\tabcolsep}{3pt}

\begin{tabular}{lcccccccccccc}
\toprule
& \multicolumn{6}{c}{All clips (128)} & \multicolumn{6}{c}{Held-out objects (28)} \\
\cmidrule(lr){2-7}\cmidrule(lr){8-13}
Method & EPE$\downarrow$ & EPE-2D$\downarrow$ & Normal$\downarrow$ & Accel$\downarrow$ & CD$\downarrow$ & IoU$_\text{nov}\uparrow$ & EPE$\downarrow$ & EPE-2D$\downarrow$ & Normal$\downarrow$ & Accel$\downarrow$ & CD$\downarrow$ & IoU$_\text{nov}\uparrow$ \\
\midrule
Motion324 & 6.07 & 12.1 & 16.6 & \third 0.657 & 3.16 & 70.7 & 7.68 & 13.8 & 19.4 & \third 0.809 & 4.06 & 72.4 \\
R-DMesh$^\dagger$ & \third 4.45 & 8.5 & \third 12.3 & 0.925 & \third 2.23 & 74.3 & \third 5.64 & 10.7 & \third 13.9 & 1.218 & \third 2.68 & \second 75.6 \\
Mesh4D & \second 3.47 & \second 6.1 & 14.5 & 1.367 & \second 1.72 & \second 75.5 & \second 3.97 & \second 6.9 & 15.7 & 1.505 & \second 1.98 & \third 74.9 \\
ActionMesh & 4.65 & \third 8.2 & \second 11.5 & \second 0.586 & 2.38 & \third 74.7 & 5.79 & \third 10.6 & \second 12.7 & \second 0.787 & 2.89 & 74.0 \\
\midrule
\textbf{Ours} & \best 2.05 & \best 3.8 & \best 8.1 & \best 0.489 & \best 1.08 & \best 83.7 & \best 2.59 & \best 4.5 & \best 8.5 & \best 0.574 & \best 1.31 & \best 83.3 \\
\bottomrule
\end{tabular}
\caption{\textbf{Video-to-4D on the official ActionMesh benchmark (ActionBench)~\cite{sabathier2026actionmesh}.} Held-out objects: clips whose object is not in our training data. $^\dagger$Fine-tuned on our training data.}
\label{tab:supp_actionbench}
\end{table*}

We use the official clips, cameras and input frames of Mesh4D~\cite{jiang2026mesh4d} (48 clips of 37 objects) and ActionBench~\cite{sabathier2026actionmesh} (128 videos), without tuning.
Mesh4D releases the animated assets, which give per-vertex ground truth; ActionBench provides tracked surface points, so we build the frame-0 mesh from them and move each vertex with its nearest tracked points.
\Cref{tab:supp_mesh4dbench,tab:supp_actionbench} give all metrics behind \cref{tab:official_bench}; \paper\ is the most accurate method on every metric except held-out Accel on the Mesh4D benchmark.

\paragraph{Long sequences.}
\label{sec:supp_longseq}
\begin{figure*}[p]
\centering
\includegraphics[width=0.92\linewidth]{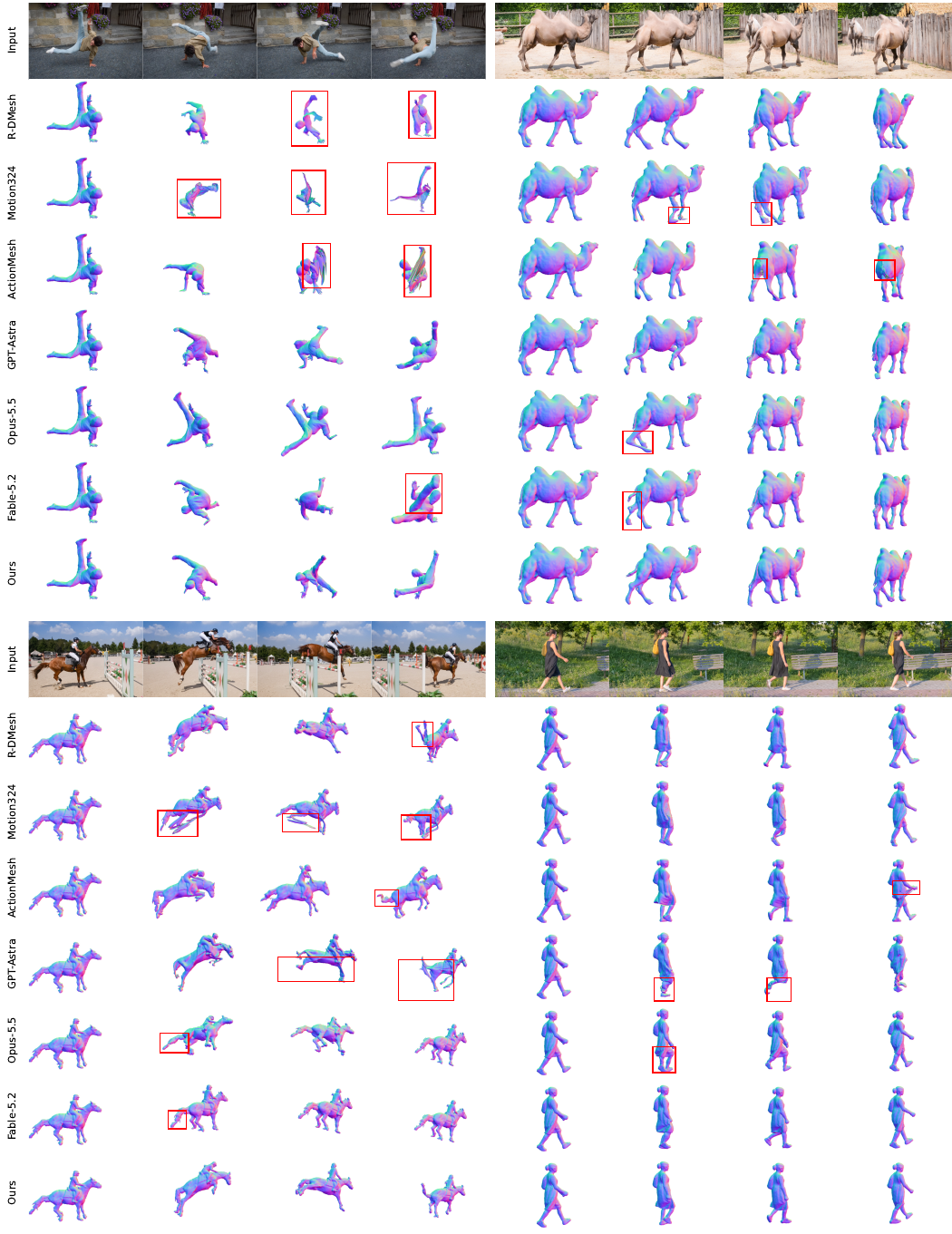} %
\caption{\textbf{Real-world videos: comparison} on the clips of \cref{fig:realworld}. All methods animate the same mesh reconstructed from the completed first frame. All agents (GPT-Astra, Opus-5.5, Fable-5.2) use the completed video. Results show camera-space normals at four evenly spaced frames. Red boxes mark artifacts.}
\label{fig:supp_realworld_c}
\end{figure*}

\newcommand{\appdivcell}[2]{\begin{tabular}[c]{@{}c@{}}#2\\[-1pt]\scriptsize #1\end{tabular}}
\begin{figure*}[tp]
\centering
\setlength{\tabcolsep}{2pt}
\begin{tabular}{@{}ccc@{}}
\begin{tabular}[c]{@{}c@{}}\includegraphics[height=1.3cm]{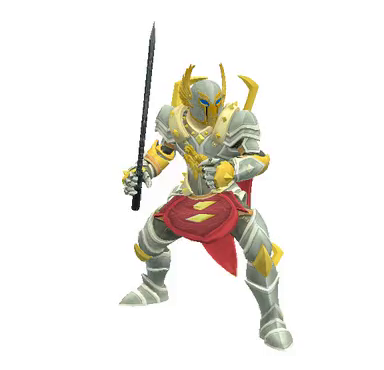}\\[-1pt]\scriptsize 3D + text\end{tabular} &
\appdivcell{``\dots strikes down diagonally''}{\includegraphics[width=.435\linewidth]{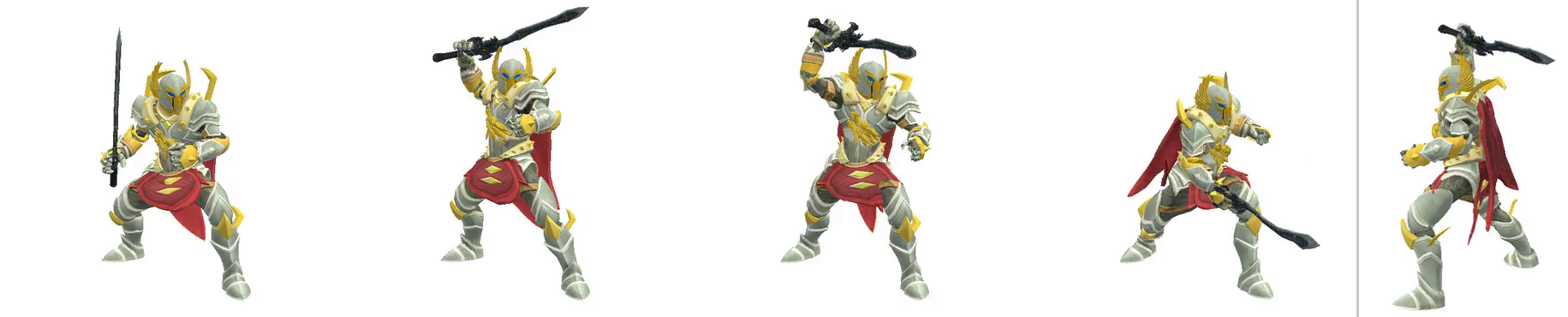}} &
\appdivcell{``\dots turns around''}{\includegraphics[width=.435\linewidth]{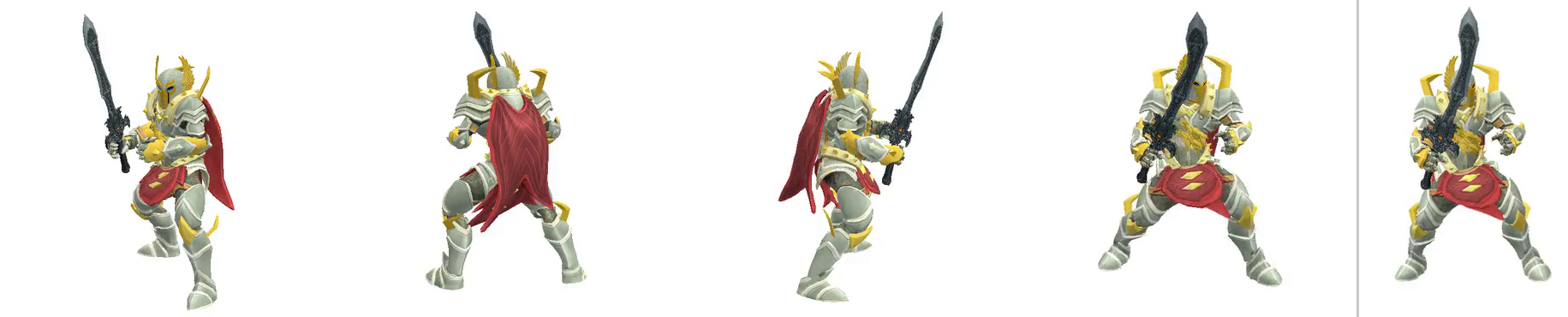}} \\[2pt]
\begin{tabular}[c]{@{}c@{}}\includegraphics[height=1.3cm]{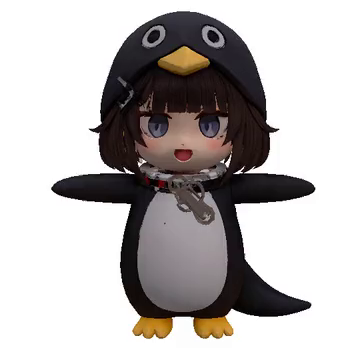}\\[-1pt]\scriptsize Image + text\end{tabular} &
\appdivcell{``\dots takes a deep bow''}{\includegraphics[width=.435\linewidth]{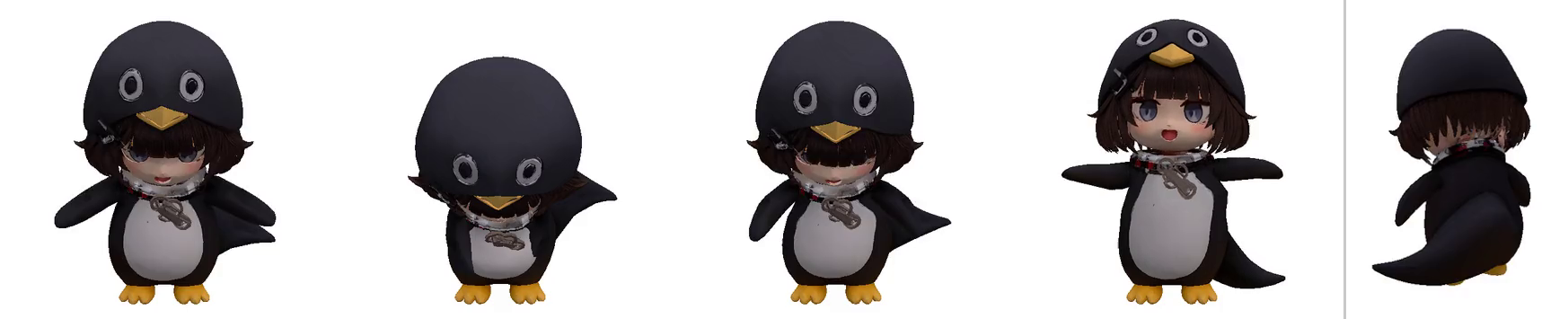}} &
\appdivcell{``\dots dances'' (128 frames)}{\includegraphics[width=.435\linewidth]{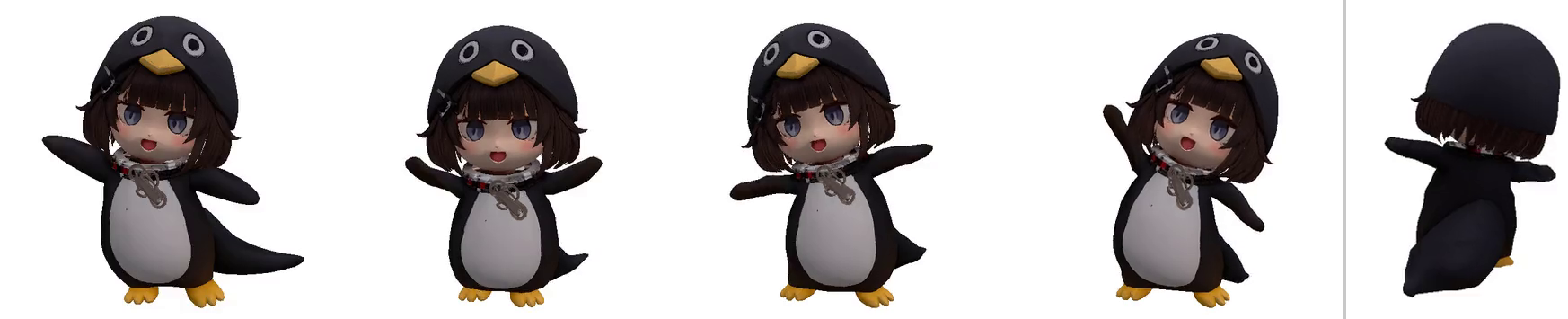}}
\end{tabular}
\caption{\textbf{One asset, many motions.} Each row animates the same input asset (left) with different prompts. Each result shows four frames in the input view, then one side view. The mesh, topology and texture stay those of the input. More results are on the project page.}
\label{fig:supp_app_diversity}
\par\vspace{10pt}
\input{fig/supp_gen_failure}
\end{figure*}

\begin{figure*}[!tp]
\centering\scriptsize
\newcommand{\lsrow}[2]{#1 & \raisebox{-.5\height}{#2}\\}
\setlength{\tabcolsep}{2pt}\renewcommand{\arraystretch}{0}
\begin{tabular}{@{}r@{\hspace{4pt}}c@{}}
\lsrow{Input}{\includegraphics[width=.62\linewidth]{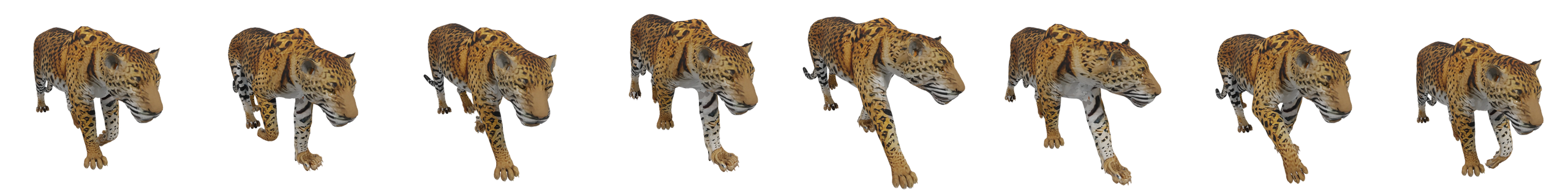}}
\lsrow{R-DMesh}{\includegraphics[width=.62\linewidth]{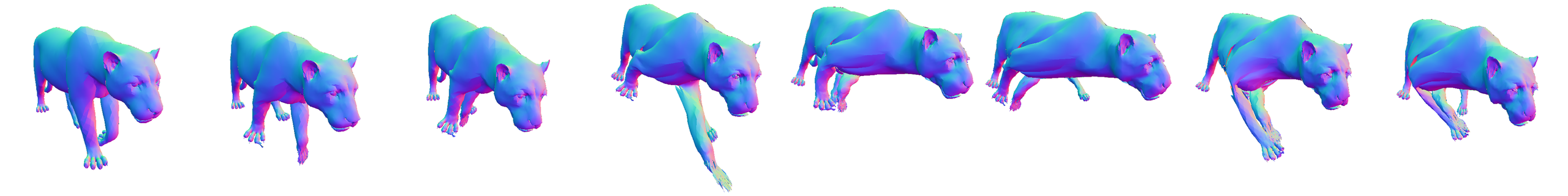}}
\lsrow{Ours}{\includegraphics[width=.62\linewidth]{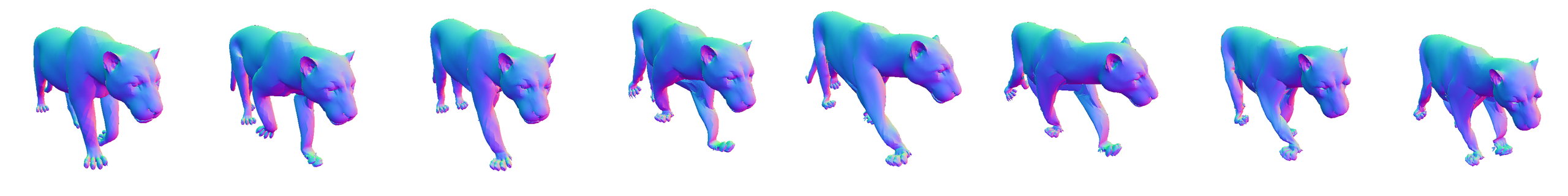}}
\noalign{\vspace{2pt}}
& (a) DeformingThings4D, 383 frames; frames 0, 55, \ldots, 382.\\
\noalign{\vspace{6pt}}
\lsrow{Input}{\includegraphics[width=.62\linewidth]{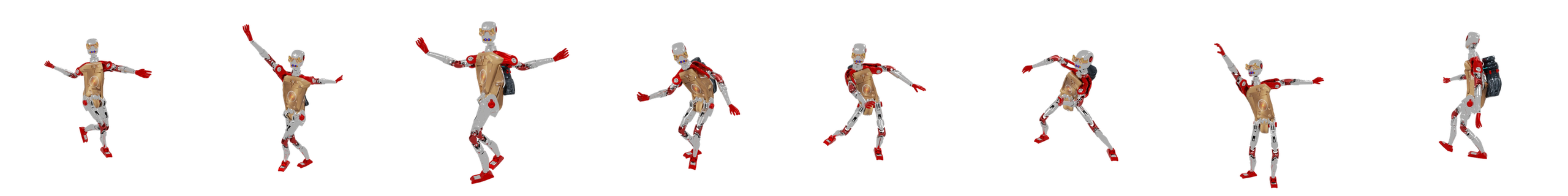}}
\lsrow{R-DMesh}{\includegraphics[width=.62\linewidth]{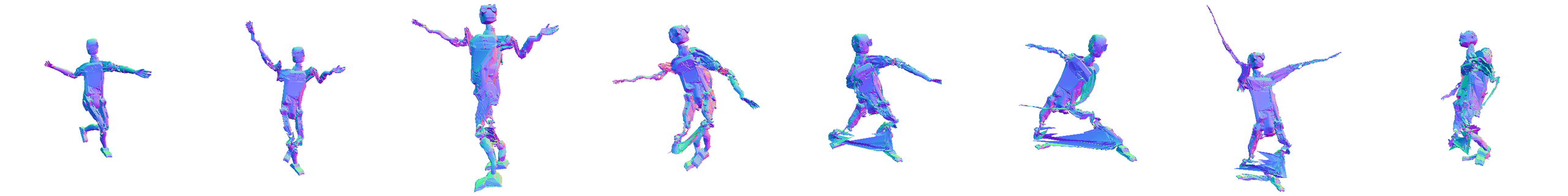}}
\lsrow{Ours}{\includegraphics[width=.62\linewidth]{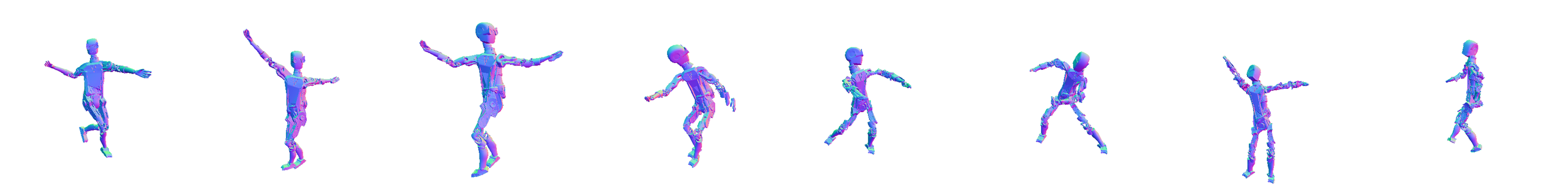}}
\noalign{\vspace{2pt}}
& (b) Objaverse, 480 frames; frames 0, 68, \ldots, 479.\\
\end{tabular}
\caption{\textbf{Long sequences.} Two examples of window-by-window generation (\cref{sec:generator}), with ground-truth geometry given only at frame~0; mesh results use surface-normal colors. Error curves over all 15 test sequences (eight from TexVerse, six from Objaverse, one from Objaverse-XL) are in \cref{fig:longseq}.}
\label{fig:supp_longseq}
\end{figure*}

Chaining 16-frame windows extends \paper\ to long sequences (\cref{fig:supp_longseq}).
On 15 test sequences of 301--512 frames, given only the frame-0 mesh, our mean EPE is 8.67 against 12.47 for Mesh4D, and our motion is much smoother (Accel 0.41 vs.\ 4.27).

\paragraph{Camera error.}
\label{sec:supp_camera_noise}
\begin{table}[t]
\centering
\footnotesize%
\setlength{\tabcolsep}{3.5pt}
\begin{tabular}{ll|ccccc}
\toprule
\multicolumn{2}{l|}{Input camera} & EPE$\downarrow$ & EPE-2D$\downarrow$ & CD$\downarrow$ & Normal$\downarrow$ & Mask hit \\
\midrule
\multicolumn{2}{l|}{Exact camera} & 5.00 & 9.29 & 2.19 & 12.15 & 86 \\
\midrule
\multirow{3}{*}{Rotation} & 2$^\circ$ & 5.00 & 9.31 & 2.19 & 12.11 & 83 \\
 & 5$^\circ$ & 5.05 & 9.58 & 2.21 & 12.18 & 79 \\
 & 10$^\circ$ & 5.16 & 10.09 & 2.25 & 12.28 & 72 \\
\midrule
\multirow{3}{*}{Translation} & 5\% & 5.15 & 9.95 & 2.26 & 12.31 & 68 \\
 & 10\% & 5.39 & 10.99 & 2.35 & 12.64 & 55 \\
 & 20\% & 5.82 & 12.80 & 2.52 & 13.05 & 39 \\
\midrule
\multirow{3}{*}{Focal length} & $\pm$5\% & 5.04 & 9.40 & 2.21 & 12.15 & 80 \\
 & $\pm$10\% & 5.12 & 9.67 & 2.25 & 12.20 & 75 \\
 & $\pm$20\% & 5.30 & 10.32 & 2.34 & 12.37 & 67 \\
\midrule
\multicolumn{2}{l|}{No camera, no adapter} & 5.77 & 11.80 & 2.48 & 13.79 & -- \\
\bottomrule
\end{tabular}
\caption{\textbf{Sensitivity to camera error.} Accuracy degrades gradually with camera error and stays far above R-DMesh$^\dagger$ at every tested error.}
\label{tab:supp_camera_noise}
\end{table}

We perturb only the camera given to the generator (\cref{tab:supp_camera_noise}).
A 10$^\circ$ rotation or a 20\% focal-length error raises EPE by 3\% and 6\%; a shift of 20\% of the object size raises it by 16\%, to 5.82, still far below R-DMesh$^\dagger$ (8.39).

\paragraph{Generator variants.}
\label{sec:supp_gen_geo}
\label{sec:supp_depth}
\label{sec:supp_steps}
\label{sec:supp_seeds}
\label{sec:supp_guidance}
\begin{table}[t]
\centering
\footnotesize%
\setlength{\tabcolsep}{2pt}
\resizebox{\linewidth}{!}{%
\begin{tabular}{lc|cccccc}
\toprule
Latent & \shortstack{Gen.\\bias} & EPE$\downarrow$ & EPE-Max$\downarrow$ & EPE-2D$\downarrow$ & Normal$\downarrow$ & Edge$\downarrow$ & CD$\downarrow$ \\
\midrule
Our VAE & -- & \best 5.00 & \best 17.1 & \best 9.3 & \best 12.1 & \second 4.58 & \second 2.19 \\
Our VAE & \textcolor{green!50!black}{$\checkmark$} & \second 5.06 & \second 17.4 & \second 9.4 & \second 12.2 & \best 4.56 & \best 2.18 \\
Our VAE, 12 layers & -- & \third 5.13 & \third 18.1 & \third 9.6 & \third 12.3 & \second 4.58 & \third 2.21 \\
\midrule
Raw traj. & -- & 5.57 & 20.3 & 10.6 & 15.0 & 9.60 & 2.42 \\
Raw traj. & \textcolor{green!50!black}{$\checkmark$} & 5.44 & 18.4 & 10.2 & 14.6 & 9.16 & 2.40 \\
\bottomrule
\end{tabular}}
\caption{\textbf{Generator variants.} The geodesic prior needs to enter only once: on our VAE latents, which already carry it, adding it to the generator leaves accuracy essentially unchanged; on raw trajectories, it helps. A 12-layer generator with the same VAE and training budget is only slightly less accurate than our 24-layer one.}
\label{tab:supp_gen_geo}\label{tab:abl_depth}
\end{table}

\begin{table}[t]
\centering
\footnotesize%
\setlength{\tabcolsep}{2.5pt}
\resizebox{\linewidth}{!}{%
\begin{tabular}{ll|cccc}
\toprule
Method & Guidance & EPE$\downarrow$ & EPE-2D$\downarrow$ & CD$\downarrow$ & Normal$\downarrow$ \\
\midrule
\paper & none & 5.00 & 9.29 & 2.19 & 12.15 \\
 & 1.25 & 5.06 & 9.73 & 2.21 & 12.31 \\
 & 1.5 & 5.26 & 10.52 & 2.30 & 12.63 \\
 & 2 & 5.98 & 13.28 & 2.60 & 13.64 \\
 & 3 & 8.21 & 22.16 & 3.52 & 16.66 \\
\midrule
\paper, 4 seeds & none & 5.01{\scriptsize$\pm$.01} & 9.28{\scriptsize$\pm$.03} & 2.20{\scriptsize$\pm$.00} & 12.14{\scriptsize$\pm$.01} \\
\midrule
R-DMesh$^\dagger$ & 1.5 (default) & 8.39 & 16.35 & 3.92 & 15.73 \\
 & none & 9.83 & 19.76 & 4.70 & 16.45 \\
\bottomrule
\end{tabular}}
\caption{\textbf{Seeds and guidance.} Results are stable across seeds. Our model needs no guidance; R-DMesh$^\dagger$ uses its default setting, which is better for it.}
\label{tab:supp_sampling}
\end{table}

With the same generator, our latent lowers Edge error by 74\% (17.66 to 4.58) and Normal error by 41\% (20.4 to 12.1) relative to AnimateAnyMesh$^\dagger$ latents (\cref{tab:abl_latent}).
Adding the geodesic bias to the generator leaves accuracy unchanged on our latents (EPE 5.00 vs.\ 5.06) but helps on raw anchor trajectories (5.57 to 5.44; \cref{tab:supp_gen_geo}).
The generator bias is a learned per-head table over geodesic distance bins, with one bin for different components; it adds 2.7\% inference time.
The 12-layer generator has 2.6\% higher EPE than the 24-layer one, most visibly in EPE-Max, and is 39\% more accurate than R-DMesh$^\dagger$.
In \cref{tab:supp_sampling}, samples from different seeds differ by less than one sixth of their error, and averaging four samples lowers EPE by only 0.6\%.
Two to eight Euler steps keep every metric within 4\% of its best (\cref{fig:euler_steps}); we use four.
Over four seeds the standard deviation of every metric is at most 0.03. Guidance raises all our errors, most of all EPE-2D, as video features and tracker feedback already align the prediction with the video.

\paragraph{Runtime and scaling.}
\label{sec:supp_runtime}
\label{sec:supp_cost}
\label{sec:supp_codec_scheduling}
\label{sec:supp_scaling}
Our VAE cost is linear in the vertex count, and preprocessing (one Dijkstra search per anchor) is $O(V\log V)$; R-DMesh stores dense vertex-pair hop bands and runs out of memory from 64K vertices.
\paper\ takes 3.9\,s per clip on the 92 clips of \cref{tab:agentic} and 4.4\,s on all 500 clips.
At 1M vertices, preprocessing takes 31\,s and encoding plus decoding 10\,s (18\,GB, $57\times$ faster than AnimateAnyMesh$^\dagger$); generation takes 35\,s (24\,GB).
R-DMesh decimated to 12K vertices takes 75\,s, and its output no longer moves the full-resolution surface.
On the 92 clips, the agents cost US\$2.16 (GPT-Astra), \$1.14 (Opus-5.5) and \$2.34 (Fable-5.2) per clip on average.

\paragraph{Error by direction and visibility.}
\label{sec:supp_error_decomp}
\begin{table*}[t]
\centering
\small%
\setlength{\tabcolsep}{3pt}
\begin{tabular}{l|c|ccc|cc|cc}
\toprule
 & & \multicolumn{3}{c|}{Error direction} & \multicolumn{2}{c|}{Point at frame $t$} & \multicolumn{2}{c}{Part} \\
Method & EPE & Depth & Image & Ratio & Visible & Occluded & Visible & Hidden \\
\midrule
R-DMesh & 11.37 & 11.13 & 6.98 & 1.59 & 59.4 & 59.9 & 57.1 & 53.5 \\
Mesh4D & 13.04 & 12.04 & 7.55 & 1.60 & 66.9 & 69.1 & 63.9 & 58.3 \\
R-DMesh$^\dagger$ & 8.39 & 8.53 & 5.08 & 1.68 & 43.4 & 44.2 & 40.1 & 38.9 \\
Ours w/o adapter, camera & 5.77 & 6.11 & 3.43 & 1.78 & 29.6 & 30.5 & 27.7 & 26.8 \\
\textbf{Ours} & 5.00 & 5.54 & 2.83 & 1.96 & 25.4 & 26.5 & 23.4 & 22.5 \\
\bottomrule
\end{tabular}
\caption{\textbf{Where the video-to-4D error lies.} Most error is along the camera ray; occluded points and fully hidden parts are about as accurate as visible ones.}
\label{tab:supp_error_decomp}
\end{table*}

We split the error into its component along the camera ray (Depth) and the per-axis error in the image plane (Image; \cref{tab:supp_error_decomp}).
A single view constrains depth less, so the depth error is 1.6--2.0$\times$ larger for every method; \paper\ lowers image-plane error by 44\% and depth error by 35\% relative to R-DMesh$^\dagger$.
Camera conditioning and the tracker adapter mostly improve the image plane (3.43 to 2.83).
Relative to their displacement, occluded points are only slightly less accurate than visible ones (26.5\% vs.\ 25.4\%), and parts that are never visible are as accurate as visible ones (22.5\% vs.\ 23.4\%), because they mostly move with the visible surface.
A part that moves on its own while hidden is not covered: the video holds no information about it.

\paragraph{Qualitative results.}
\label{sec:supp_video_qual}
\Cref{fig:supp_video_qual2,fig:supp_video_qual} add sixteen clips to \cref{fig:video_qual}.
On the Newton's cradle, SS4D drops the base and merges the balls, and the mesh baselines lose the swinging ball and tear the thin frame, while \paper\ keeps the frame rigid and moves the outer balls.

\subsection{Real-world videos}
\label{sec:supp_realworld_detail}
\label{sec:supp_realworld}
\label{sec:supp_gpt_pairwise}
\paragraph{Preprocessing.}
Wan2.1-VACE-1.3B~\cite{jiang2025vace} completes the object behind occluders, guided by the object masks and the visible first-frame cutout; BiRefNet~\cite{zheng2024birefnet} extracts the foreground, and original pixels are copied back into all visible regions.
An image-to-3D model (Pixal3D~\cite{li2026pixal3d} with Hi3D~\cite{yang2024hi3d} refinement, SAM 3D Objects~\cite{sam3d2025} or TripoSG~\cite{li2025triposg}) reconstructs the first-frame mesh from the completed frame.
Pi3X~\cite{wang2026pi3} estimates depth and camera poses; we align the mesh to the first camera by a similarity transform fitted to the first-frame silhouette and depth.
All methods use the same completed video and mesh; the agents also receive masks and the camera.

\paragraph{Comparison.}
In \cref{fig:supp_realworld_c}, R-DMesh, Motion324 and ActionMesh break up on fast or thin parts, such as the dancer's limbs and the legs of the camel and the horse.
The agents follow the global motion in several clips but distort articulated surfaces.
\paper\ follows both the global motion and the articulation and keeps the surface of the first-frame mesh.

\paragraph{Measured errors.}
PhysTwin~\cite{jiang2025phystwin} provides 3D tracks from three calibrated RGB-D cameras (22 clips, camera~0); DyCheck~\cite{gao2022dycheck} provides LiDAR depth, to which we lift dense video tracks of visible points (six clips).
We align the first-frame mesh to the first-frame points once, attach each point to its closest surface point, and measure the error of its displacement.
\paper\ has the lowest error on both (\cref{tab:real}): 32.0\,mm on PhysTwin, against 34.3--44.1\,mm for the other methods, and 53.5\,mm on DyCheck, against 59.4--128.8\,mm.
On the eight ARCTIC clips, which provide ground-truth meshes, the EPE of GPT-Astra is $2.0\times$ ours (\cref{tab:supp_agentic}).
DAVIS has no 3D ground truth; with dense 2D tracks from a tracker different from ours, \paper\ and GPT-Astra are on par (3.9\% and 3.8\% of the object diagonal), ahead of Fable-5.2 (5.1\%), Opus-5.5 (5.7\%) and the feed-forward methods (11.0--21.7\%).

\paragraph{GPT-based preference.}
\begin{table*}[p]
\centering\footnotesize
\begin{minipage}[t]{.60\linewidth}\centering
\setlength{\tabcolsep}{4pt}
\renewcommand{\arraystretch}{1.0}
\begin{tabular}{lrrrc}
\toprule
Baseline & Clips $n$ & Segments $J$ & Coverage (s) & Preference (\%) [95\% CI] \\
\midrule
\multicolumn{5}{l}{\textit{DAVIS}} \\
R-DMesh & 20 & 28 & 39.71 & 97.5 [92.5, 100.0] \\
Motion324 & 20 & 28 & 39.71 & 98.8 [96.2, 100.0] \\
ActionMesh & 20 & 28 & 39.71 & 87.5 [75.0, 97.5] \\
GPT-Astra & 20 & 28 & 39.71 & 63.9 [46.1, 80.0] \\
Opus-5.5 & 20 & 28 & 39.71 & 77.6 [60.9, 92.5] \\
Fable-5.2 & 20 & 28 & 39.71 & 77.6 [61.3, 91.9] \\
\midrule
\multicolumn{5}{l}{\textit{DyCheck}} \\
R-DMesh$^\dagger$ & 6 & 12 & 12.80 & 82.8 [50.5, 100.0] \\
Motion324 & 6 & 12 & 12.80 & 100.0 [100.0, 100.0] \\
ActionMesh & 6 & 12 & 12.80 & 100.0 [100.0, 100.0] \\
GPT-Astra & 6 & 12 & 12.80 & 64.6 [34.4, 89.1] \\
Opus-5.5 & 6 & 12 & 12.80 & 71.9 [54.7, 89.6] \\
Fable-5.2 & 6 & 12 & 12.80 & 80.2 [47.9, 97.4] \\
\midrule
\multicolumn{5}{l}{\textit{PhysTwin}} \\
R-DMesh$^\dagger$ & 22 & 39 & 43.73 & 66.1 [50.8, 80.1] \\
Motion324 & 22 & 39 & 43.73 & 90.6 [77.1, 99.9] \\
ActionMesh & 22 & 39 & 43.73 & 91.2 [78.1, 100.0] \\
GPT-Astra & 22 & 39 & 43.73 & 34.4 [22.7, 47.9] \\
Opus-5.5 & 22 & 39 & 43.73 & 52.1 [36.2, 68.0] \\
Fable-5.2 & 22 & 39 & 43.73 & 54.4 [36.2, 70.5] \\
\midrule
\multicolumn{5}{l}{\textit{ARCTIC}} \\
R-DMesh & 8 & 9 & 14.40 & 100.0 [100.0, 100.0] \\
Motion324 & 8 & 9 & 14.40 & 100.0 [100.0, 100.0] \\
ActionMesh & 8 & 9 & 14.40 & 93.8 [81.2, 100.0] \\
GPT-Astra & 8 & 9 & 14.40 & 41.4 [20.3, 62.5] \\
Opus-5.5 & 8 & 9 & 14.40 & 60.2 [28.9, 87.6] \\
Fable-5.2 & 8 & 9 & 14.40 & 50.0 [24.8, 81.2] \\
\bottomrule
\end{tabular}
\caption{\textbf{GPT-based paired assessment on real videos.} Preference for \paper\ in following the reference video, with ties counting half. Segments are weighted by duration within clips, and clips are averaged equally. Brackets give 95\% clip-bootstrap confidence intervals; $n$, $J$ and coverage specify each comparison. DAVIS combines the twelve figure clips and eight further clips. PhysTwin and ARCTIC cover 22 and eight clips, the same for all methods. $^\dagger$ denotes R-DMesh fine-tuned on our training data, used for DyCheck and PhysTwin. Other R-DMesh rows use released weights.}
\label{tab:supp_gpt_preference}
\end{minipage}\hfill
\begin{minipage}[t]{.37\linewidth}
\centering\footnotesize
\setlength{\tabcolsep}{5pt}
\renewcommand{\arraystretch}{1.0}
\begin{tabular}{lcc}
\toprule
Baseline & W/T/L & Order disagreement (\%) \\
\midrule
\multicolumn{3}{l}{\textit{DAVIS}} \\
R-DMesh & 27/1/0 & 0.0 \\
Motion324 & 27/0/1 & 0.0 \\
ActionMesh & 23/3/2 & 10.0 \\
GPT-Astra & 15/8/5 & 13.8 \\
Opus-5.5 & 20/5/3 & 6.2 \\
Fable-5.2 & 20/5/3 & 12.7 \\
\midrule
\multicolumn{3}{l}{\textit{DyCheck}} \\
R-DMesh$^\dagger$ & 9/1/2 & 1.0 \\
Motion324 & 12/0/0 & 0.0 \\
ActionMesh & 12/0/0 & 0.0 \\
GPT-Astra & 4/4/4 & 16.7 \\
Opus-5.5 & 4/4/4 & 32.3 \\
Fable-5.2 & 6/2/4 & 2.1 \\
\midrule
\multicolumn{3}{l}{\textit{PhysTwin}} \\
R-DMesh$^\dagger$ & 20/13/6 & 13.4 \\
Motion324 & 33/2/4 & 0.3 \\
ActionMesh & 35/2/2 & 4.3 \\
GPT-Astra & 5/18/16 & 18.8 \\
Opus-5.5 & 13/15/11 & 14.5 \\
Fable-5.2 & 16/9/14 & 4.8 \\
\midrule
\multicolumn{3}{l}{\textit{ARCTIC}} \\
R-DMesh & 9/0/0 & 0.0 \\
Motion324 & 9/0/0 & 0.0 \\
ActionMesh & 8/1/0 & 12.5 \\
GPT-Astra & 1/5/3 & 32.8 \\
Opus-5.5 & 4/2/3 & 12.5 \\
Fable-5.2 & 3/3/3 & 12.5 \\
\bottomrule
\end{tabular}
\caption{\textbf{Paired assessment outcomes.} W/T/L counts segment wins, ties and losses for \paper\ on the coverage of \cref{tab:supp_gpt_preference}. Order disagreement is the duration-weighted fraction of different identity-mapped verdicts, averaged equally over clips.}
\label{tab:supp_gpt_diagnostics}

\end{minipage}
\par\vspace{5pt}
\begingroup
\centering
\includegraphics[width=\linewidth]{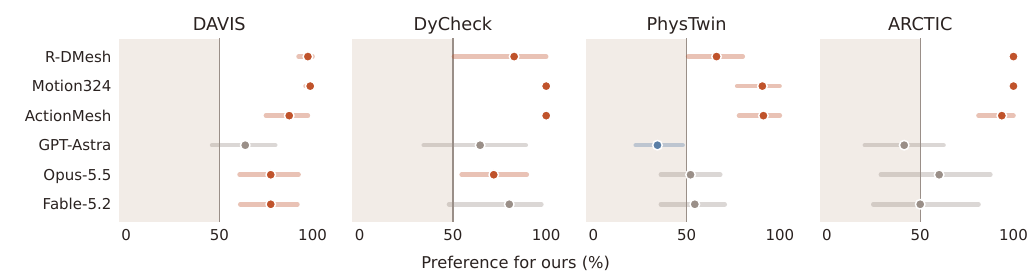}
\captionof{figure}{\textbf{GPT-based preference for \paper\ on real videos.} Points show the mean preference for following the reference video and bars the 95\% clip-bootstrap confidence interval. Orange marks intervals above 50\%, blue below 50\%, and grey intervals that include 50\%. Coverage is specified in \cref{tab:supp_gpt_preference}. DyCheck and PhysTwin use fine-tuned R-DMesh weights.}
\label{fig:supp_gpt_preference}
\endgroup

\end{table*}

Each comparison shows GPT-6 Astra (high reasoning) the reference video and two anonymous outputs of the same mesh in the input view and a side view, in segments of at most two seconds.
Each A/B order is judged three times in independent contexts with a majority vote, and a segment counts as a win or loss only if both orders agree; otherwise it is a tie.
Wins, ties and losses score 1, 0.5 and 0, weighted by segment length and averaged over clips, with 95\% clip-bootstrap intervals (\cref{tab:supp_gpt_preference,tab:supp_gpt_diagnostics}).
We use 20 DAVIS clips, the DyCheck and PhysTwin clips and eight ARCTIC clips; the judge prefers \paper\ over every feed-forward baseline on all four (66--100\%).

\paragraph{Failure case.}
\label{sec:supp_gen_failure}
In \cref{fig:supp_gen_failure}, the reconstructed first-frame mesh joins the dancer's forearm to the head; later the arm moves away, but every method keeps the two connected.
The error comes from the input mesh, not from the animation.

\subsection{Text-, image- and 3D-to-4D generation}
\label{sec:supp_app_detail}
\label{sec:supp_app}
We pair \paper\ with the video generator MiniMax-H3~\cite{minimax2026h3}.
The three settings differ only in where the mesh and the first frame come from.
For \textbf{3D + text}, the mesh is the given asset and the first frame its render.
For \textbf{image + text}, the mesh comes from an image-to-3D model and the first frame is the input image.
For \textbf{text}, a text-to-video pass generates the first frame, which then goes through the image + text pipeline.
Every prompt asks for a static camera and a plain white background, so the camera of the first frame holds and the object can be cut out by thresholding; \paper\ then animates the mesh with the same model and sampler.
Since the motion comes from the video generator, one asset can be animated in many ways (\cref{fig:supp_app_diversity}), and each output animates the same mesh, so it can be textured, rigged or edited once and reused across all motions.

\end{document}